\documentclass[10pt,letterpaper]{article}

\usepackage{arxiv}

\AtBeginDocument{%
  \newgeometry{
    textheight=9in,
    textwidth=516pt,
    top=1in,
    headheight=14pt,
    headsep=25pt,
    footskip=30pt
  }%
}

\usepackage[utf8]{inputenc}
\usepackage[T1]{fontenc}
\usepackage[english]{babel}

\usepackage{amsmath,amssymb,amsfonts}
\usepackage{array}
\usepackage{textcomp}
\usepackage{url}
\usepackage{graphicx}
\graphicspath{{media/}}

\usepackage{pgf}
\usepackage{tikz}
\usetikzlibrary{arrows.meta}
\usepackage{xcolor}

\usepackage{booktabs}
\usepackage{tabularx}
\newcolumntype{L}{>{\raggedright\arraybackslash}X}
\newcolumntype{C}{>{\centering\arraybackslash}X}
\usepackage{nicefrac}
\usepackage{microtype}
\usepackage[switch]{lineno}

\usepackage[hidelinks]{hyperref}
\usepackage{csquotes}

\usepackage[style=ieee,backend=biber]{biblatex}
\makeatletter
\newcommand{\ds@appendixseccntformat}[1]{%
  \csname ds@appendixprefix@#1\endcsname\csname the#1\endcsname\quad
}
\expandafter\newcommand\csname ds@appendixprefix@section\endcsname{\appendixname~}
\makeatother

\makeatletter
\long\def\@makecaption#1#2{%
  \vskip\abovecaptionskip
  \footnotesize
  \sbox\@tempboxa{#1: #2}%
  \ifdim\wd\@tempboxa>\hsize
    #1: #2\par
  \else
    \global\@minipagefalse
    \hb@xt@\hsize{\hfil\box\@tempboxa\hfil}%
  \fi
  \vskip\belowcaptionskip}
\makeatother

\newcommand{\figcolumngap}{\hspace{\dimexpr(\linewidth-2.339964in*3)/2\relax}}

\newcommand{\dsTableWidth}{0.8\textwidth}
\newcommand{\dsFigureWidth}{0.6\textwidth}
\makeatletter
\renewenvironment{table}[1][\fps@table]
  {\setlength{\abovecaptionskip}{\@belowcaptionskip}%
   \setlength{\belowcaptionskip}{\@abovecaptionskip}%
   \def\@floatboxreset{\reset@font\footnotesize\@setminipage}%
   \@float{table}[#1]%
   \setlength{\columnwidth}{\dsTableWidth}}
  {\end@float}

\makeatother

\newcommand{\papertitle}{A Balanced Cross-Family Benchmark for Algorithm Selection in Continuous Optimization}
\newcommand{\papershorttitle}{A Balanced Cross-Family Benchmark for Algorithm Selection}

\title{\papertitle}
\renewcommand{\shorttitle}{\papershorttitle}

\author{%
  Martin van der Schelling\\
  \normalfont Mechanical Engineering\\
  \normalfont Delft University of Technology, Delft, the Netherlands\\
  \normalfont \texttt{M.P.vanderSchelling@tudelft.nl}%
  \And
  Deepesh Toshniwal\\
  \normalfont Institute of Applied Mathematics\\
  \normalfont Delft University of Technology, Delft, the Netherlands\\
  \normalfont \texttt{D.Toshniwal@tudelft.nl}%
  \And
  Miguel A. Bessa\\
  \normalfont School of Engineering\\
  \normalfont Brown University, Providence, RI, USA\\
  \normalfont \texttt{miguel\_bessa@brown.edu}%
}

\hypersetup{
  pdftitle={\papertitle},
  pdfauthor={Martin van der Schelling, Deepesh Toshniwal, Miguel A. Bessa},
  pdfkeywords={Algorithm selection, Benchmarking, Continuous optimization, Benchmark construction, Performance assessment},
}

\begin{document}

\maketitle


\begin{abstract}
Algorithm selection maps each optimization problem to the optimizer expected to perform best on it. For this mapping to generalize, a selector must be trained on a diverse set of landscape characteristics, but standard benchmark suites are not suited for this task: on many problems the optimizers perform alike, wins are concentrated among a few methods, and none of the suites matches the dimensionality of the design and model-training problems that originally motivate algorithm selection. To address these issues, we present training and test sets for algorithm selection. We jointly choose both the problems and an optimizer portfolio by formulating a mixed-integer linear program that maximizes the gap between the per-problem best portfolio member and the single best solver, while a balance constraint keeps any one optimizer from dominating. We release the two sets, their performance data, and the code for this joint selection.
\end{abstract}


\section{Introduction}
\label{sec:introduction}

Optimization is central to simulation-driven design and model training. The ``No Free Lunch'' theorem implies that optimizers must be chosen case by case~\autocite{Wolpert1997}, but this argument weakens when the problem domain is narrowed. Problems drawn from a shared distribution violate the premise of the theorem; given a specified distribution, an optimal optimizer for it can be sought~\autocite{Auger2010}. However, evaluating many optimizers on expensive simulation problems is often infeasible. Instead, one can study performance on well-characterized problem classes and transfer the results. Algorithm selection maps each problem to the optimizer expected to perform best~\autocite{Rice1976,Bischl2012,Kerschke2018}. Training such a model maps input features, estimated from samples of the landscape~\autocite{Mersmann2011}, to empirical performance metrics. Because the selector can only act on features seen during training, generalization depends on the diversity of the training set, which calls for a dataset with a variety of landscape features.

Collections of this kind exist as benchmark suites from optimizer competitions~\autocite{Hansen2016,Hansen2016a}. They are designed to represent different landscape properties, such as multimodality, conditioning, and separability. They are well established for benchmarking optimizers, but they introduce challenges when used as training data for algorithm selection. If the goal is to compare optimizers, then a problem that all methods solve stays useful, and one for which all optimizers fail is a result on its own. But for training an algorithm selector, a problem is only informative when the portfolio members diverge on it. If all optimizers perform similarly, a per-problem selector offers no advantage. The training set should also be balanced, in the sense that no single optimizer dominates. If one does, then simply selecting it will already be near the single best solver, the one optimizer with the best average performance, leaving a selector little room for improvement upon this strategy.

\textit{Contributions}: This work presents a benchmark for training and evaluating algorithm selection approaches: a training set, a test set, an optimizer portfolio, and their performance data. The sets are built from established benchmark suites, chosen and modified so that a diverse set of candidate optimizers shows clear performance differences across problems. A suitable optimizer portfolio and a collection of problems are jointly selected to exclude cases where the portfolio does not separate meaningfully. The resulting sets consist of problems where the per-problem optimizer choice can make a difference and where no single optimizer can be treated as dominant. The code, data, and documentation are available according to FAIR principles (Findable, Accessible, Interoperable, and Reusable)\footnote{\url{https://github.com/bessagroup/l2co_experiments}, \url{https://github.com/bessagroup/l2co-tasks} and \url{https://github.com/bessagroup/l2co-optimizers}}.

\section{Related Work}
\label{sec:relatedwork}


\paragraph{Terminology}
We consider single-objective optimization problems in which an objective function $f(\boldsymbol{x})$ is minimized over a continuous parameters $\boldsymbol{x} = (x_1, x_2, \dots, x_d)$. The number of parameters $d$ is the \emph{dimension}, and $f^{*}$ denotes the global minimum of $f$. Problems may or may not have equality or inequality constraints. A benchmark \emph{suite} is a collection of test \emph{functions}, such as the sphere function ($f(\mathbf{x}) = \sum_{i=1}^{d} x_i^2$). A \emph{problem} $p$ is one function at one dimension $d$, and its \emph{instances} are versions of $p$ that differ in random transformations (shift, rotation, offset) drawn from a pseudo-random number generator seed. An \emph{optimizer} minimizes $f$ by an iterative procedure. Starting from an initial point $\boldsymbol{x}^0$, each \emph{iteration} applies an update rule $g(\boldsymbol{x}, f(\boldsymbol{x}), \boldsymbol{\psi})$ with hyperparameters $\boldsymbol{\psi}$, until a stopping criterion is met. One such execution is a \emph{run}. Each call to the objective is a \emph{function evaluation}; the number of evaluations a run spends is its \emph{cost}, and the cost available to it is its \emph{budget}. A \emph{target} $\tau = f^{*} + \varepsilon$ is an objective value to reach, set by a \emph{precision} $\varepsilon \ge 0$. A run reaches $\tau$ once the best objective value it has found is at most $\tau$, and the cost it has spent by then is its \emph{runtime} for $\tau$. Figure~\ref{fig:symbols_optimization} shows the optimization procedure in these symbols.

\emph{Algorithm selection} chooses, for each problem $p$ in a set $\mathcal{P}$, an optimizer from a set of \emph{candidates} $\mathcal{O}$. It relies on a \emph{score} $u_{p,o}$ that summarizes how well candidate $o \in \mathcal{O}$ performs on $p$, with higher values being better. A \emph{portfolio} $S \subseteq \mathcal{O}$ is a small set of $K$ candidates, its \emph{members}, from which an algorithm selector chooses. Two references frame what selection can gain. The \emph{virtual best solver} (VBS) is an oracle that takes the best-scoring candidate on each problem, and the \emph{single best solver} (SBS) is the one candidate with the highest average score over all problems. Section~\ref{subsec:assessment} discusses how cost and quality are measured, and Section~\ref{subsec:audit} defines the targets, the score, and both references as used in this work.

%
%

\definecolor{symbolsaccent}{HTML}{1F6FB2}
\definecolor{symbolsink}{HTML}{1A1A1A}
\definecolor{symbolsmuted}{HTML}{8C8C8C}
\definecolor{symbolsfill}{HTML}{F5F5F5}

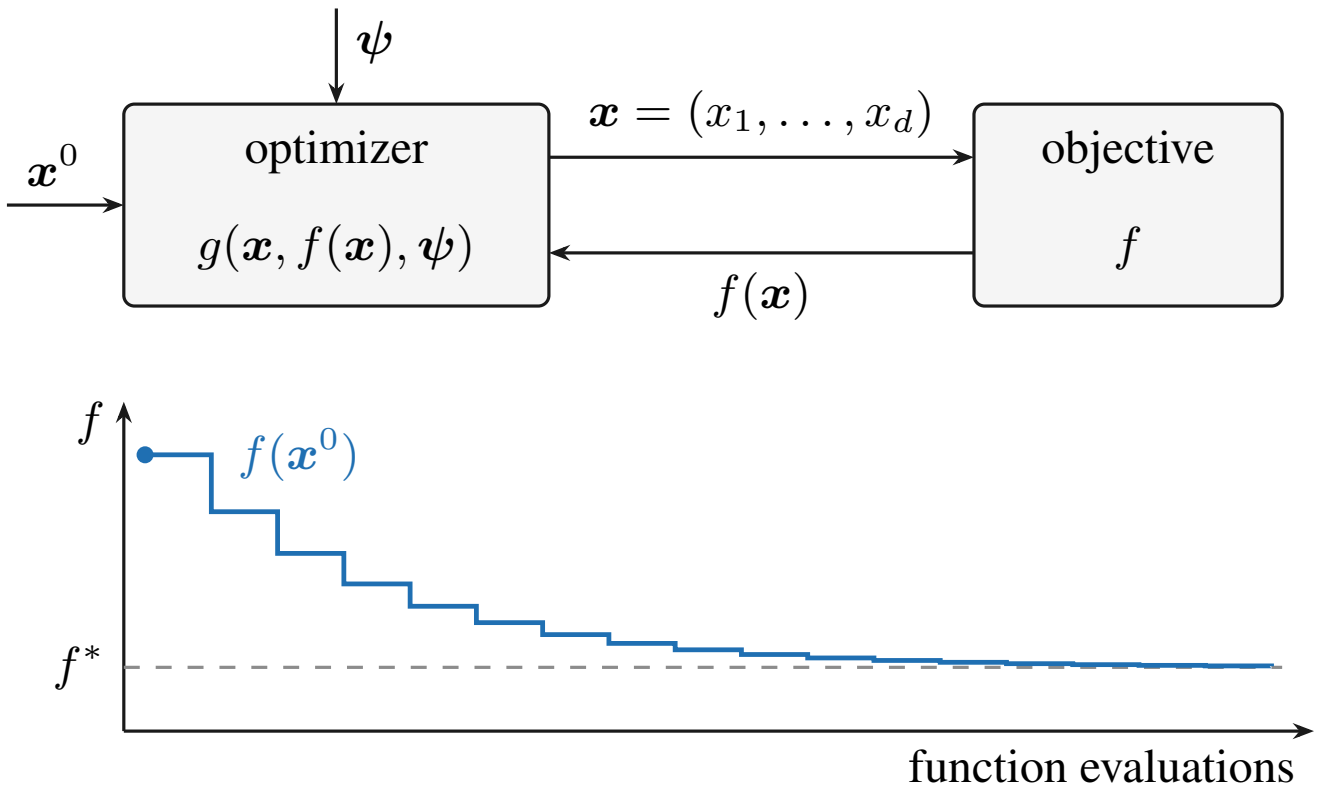
\begin{figure*}[!t]
  \centering
  \begin{minipage}[t]{3.539946in}%
    \begin{tikzpicture}[x=1pt, y=1pt, font=\footnotesize,
        flow/.style={-{Stealth[length=4pt, width=3pt]}, line width=0.6pt, draw=symbolsink},
        box/.style={draw=symbolsink, line width=0.6pt, fill=symbolsfill, rounded corners=2pt}]
      \draw[box] (22,92) rectangle (102,130);
      \node at (62,121) {optimizer};
      \node at (62,103) {$g(\boldsymbol{x}, f(\boldsymbol{x}), \boldsymbol{\psi})$};
      \draw[box] (182,92) rectangle (240,130);
      \node at (211,121) {objective};
      \node at (211,103) {$f$};
      \draw[flow] (102,120) -- (182,120)
        node[midway, above] {$\boldsymbol{x} = (x_1, \dots, x_d)$};
      \draw[flow] (182,102) -- (102,102)
        node[midway, below] {$f(\boldsymbol{x})$};
      \draw[flow] (0,111) -- (22,111) node[pos=0.4, above] {$\boldsymbol{x}^0$};
      \draw[flow] (62,148) -- (62,130) node[pos=0.35, right] {$\boldsymbol{\psi}$};
      \draw[line width=0.6pt, draw=symbolsink, -{Stealth[length=4pt, width=3pt]}]
        (22,12) -- (22,74);
      \draw[line width=0.6pt, draw=symbolsink, -{Stealth[length=4pt, width=3pt]}]
        (22,12) -- (246,12);
      \node[left] at (22,70) {$f$};
      \node[below left] at (246,12) {function evaluations};
      \draw[dashed, line width=0.6pt, draw=symbolsmuted] (22,24) -- (240,24);
      \node[left] at (22,24) {$f^{*}$};
      \draw[line width=0.9pt, draw=symbolsaccent]
        plot[const plot, domain=0:212, samples=18]
          ({26 + \x}, {24 + 40*exp(-\x/40)});
      \fill[symbolsaccent] (26,64) circle (1.6pt);
      \node[right, text=symbolsaccent] at (40,64) {$f(\boldsymbol{x}^0)$};
    \end{tikzpicture}\par
    \centering
    \begin{minipage}[t]{\dimexpr3.539946in-8pt\relax}%
      \caption{The optimization procedure. Starting from $\boldsymbol{x}^0$, the optimizer applies its update rule $g$ with hyperparameters $\boldsymbol{\psi}$ to propose parameters $\boldsymbol{x}$ in $d$ dimensions. Each function evaluation returns $f(\boldsymbol{x})$ to the optimizer. Over the run, the best objective value found (solid) moves toward the global minimum $f^{*}$ (dashed).}\label{fig:symbols_optimization}%
    \end{minipage}%
  \end{minipage}%
\end{figure*}

\paragraph{Optimizer families}
Optimization problems are often classified according to the information the optimizer can use. If the gradient of the objective with respect to $\boldsymbol{x}$ can be computed, for instance by automatic differentiation, gradient-based methods apply. First-order (gradient-based) methods update $\boldsymbol{x}$ from the gradient, and they vary in how they turn it into a step: adaptive methods rescale updates per parameter using accumulated statistics (e.g., Adam's running first and second moments~\autocite{Kingma2015}), non-adaptive methods use a fixed or scheduled step size (e.g., gradient descent with momentum~\autocite{Polyak1964}), and sign-based methods discard the gradient magnitude and step by its signs (e.g., Rprop~\autocite{Riedmiller1993}). Quasi-Newton methods request first-order information but approximate second-order structure: L-BFGS~\autocite{Liu1989} builds an implicit curvature (Hessian) approximation from successive gradients and chooses step sizes via a line search.

If the optimizer can only query objective function values, as in black-box optimization, derivative-free methods are used. These optimizers fall into three families based on how adaptive information is stored. Distribution-based approaches keep an explicit sampling distribution and adjust its parameters according to the results of the sampled points. The covariance matrix adaptation evolution strategy (CMA-ES)~\autocite{Hansen2016b} updates a covariance matrix, providing invariance under affine transformations of the search space, but with an overhead per iteration that scales quadratically with the dimension. Large-scale extensions constrain this representation to reach linear complexity, as in separable CMA-ES~\autocite{Ros2008} and covariance-restricted fast-moving natural evolution strategy (CR-FM-NES)~\autocite{Nomura2022}. Population-based methods encode adaptive information in a population of points rather than in distribution parameters. Two well-known examples are differential evolution (DE)~\autocite{Storn1997} and particle swarm optimization (PSO)~\autocite{Eberhart1995}. Surrogate-based methods learn a model of the objective and optimize it, either globally, as Bayesian optimization (BO) does with a Gaussian-process posterior, or within a trust region around the best point found, as TuRBO~\autocite{Eriksson2020} does.

\paragraph{Hyperparameters}
The performance of an optimizer can strongly depend on its hyperparameter settings $\boldsymbol{\psi}$, and the application of a hyperparameter optimization routine can drastically improve optimization performance~\autocite{Bengio2000,Akiba2019}. However, the choice of optimizer itself can matter even more: in deep-learning tasks, evaluating multiple optimizers using their default configurations performs roughly as well as tuning the hyperparameters of a single optimizer~\autocite{Schmidt2020}. Figure~\ref{fig:hyper_lr} illustrates this on an analytical benchmarking problem: varying Adam's learning rate alters its final objective function value by almost two orders of magnitude, yet CMA-ES finishes more than seven orders of magnitude lower than Adam even at the best learning rate. For this reason, all candidates in this work run with fixed settings, with no tuning per candidate or per suite (Appendix~\ref{app:dataset-optimizers}), and algorithm selection is framed as learning which optimizer to use rather than how to tune it.

\begin{figure*}[!t]
  \centering
  \begingroup%
\makeatletter%
\begin{pgfpicture}%
\pgfpathrectangle{\pgfpointorigin}{\pgfqpoint{7.139892in}{0.200000in}}%
\pgfusepath{use as bounding box, clip}%
\begin{pgfscope}%
\pgfsetbuttcap%
\pgfsetmiterjoin%
\definecolor{currentfill}{rgb}{1.000000,1.000000,1.000000}%
\pgfsetfillcolor{currentfill}%
\pgfsetlinewidth{0.000000pt}%
\definecolor{currentstroke}{rgb}{1.000000,1.000000,1.000000}%
\pgfsetstrokecolor{currentstroke}%
\pgfsetdash{}{0pt}%
\pgfpathmoveto{\pgfqpoint{0.000000in}{0.000000in}}%
\pgfpathlineto{\pgfqpoint{7.139892in}{0.000000in}}%
\pgfpathlineto{\pgfqpoint{7.139892in}{0.200000in}}%
\pgfpathlineto{\pgfqpoint{0.000000in}{0.200000in}}%
\pgfpathlineto{\pgfqpoint{0.000000in}{0.000000in}}%
\pgfpathclose%
\pgfusepath{fill}%
\end{pgfscope}%
\begin{pgfscope}%
\pgfsetrectcap%
\pgfsetroundjoin%
\pgfsetlinewidth{1.405250pt}%
\definecolor{currentstroke}{rgb}{0.749020,0.262745,0.023529}%
\pgfsetstrokecolor{currentstroke}%
\pgfsetdash{}{0pt}%
\pgfpathmoveto{\pgfqpoint{1.783499in}{0.108236in}}%
\pgfpathlineto{\pgfqpoint{1.922387in}{0.108236in}}%
\pgfpathlineto{\pgfqpoint{2.061276in}{0.108236in}}%
\pgfusepath{stroke}%
\end{pgfscope}%
\begin{pgfscope}%
\definecolor{textcolor}{rgb}{0.000000,0.000000,0.000000}%
\pgfsetstrokecolor{textcolor}%
\pgfsetfillcolor{textcolor}%
\pgftext[x=2.150165in,y=0.069347in,left,base]{\color{textcolor}{\rmfamily\fontsize{8.000000}{9.600000}\selectfont\catcode`\^=\active\def^{\ifmmode\sp\else\^{}\fi}\catcode`\%=\active\def
\end{pgfscope}%
\begin{pgfscope}%
\pgfsetrectcap%
\pgfsetroundjoin%
\pgfsetlinewidth{1.405250pt}%
\definecolor{currentstroke}{rgb}{0.368627,0.639216,0.992157}%
\pgfsetstrokecolor{currentstroke}%
\pgfsetdash{}{0pt}%
\pgfpathmoveto{\pgfqpoint{2.800230in}{0.108236in}}%
\pgfpathlineto{\pgfqpoint{2.939119in}{0.108236in}}%
\pgfpathlineto{\pgfqpoint{3.078008in}{0.108236in}}%
\pgfusepath{stroke}%
\end{pgfscope}%
\begin{pgfscope}%
\definecolor{textcolor}{rgb}{0.000000,0.000000,0.000000}%
\pgfsetstrokecolor{textcolor}%
\pgfsetfillcolor{textcolor}%
\pgftext[x=3.166897in,y=0.069347in,left,base]{\color{textcolor}{\rmfamily\fontsize{8.000000}{9.600000}\selectfont\catcode`\^=\active\def^{\ifmmode\sp\else\^{}\fi}\catcode`\%=\active\def
\end{pgfscope}%
\begin{pgfscope}%
\pgfsetrectcap%
\pgfsetroundjoin%
\pgfsetlinewidth{1.405250pt}%
\definecolor{currentstroke}{rgb}{0.247059,0.560784,0.956863}%
\pgfsetstrokecolor{currentstroke}%
\pgfsetdash{}{0pt}%
\pgfpathmoveto{\pgfqpoint{3.710029in}{0.108236in}}%
\pgfpathlineto{\pgfqpoint{3.848917in}{0.108236in}}%
\pgfpathlineto{\pgfqpoint{3.987806in}{0.108236in}}%
\pgfusepath{stroke}%
\end{pgfscope}%
\begin{pgfscope}%
\definecolor{textcolor}{rgb}{0.000000,0.000000,0.000000}%
\pgfsetstrokecolor{textcolor}%
\pgfsetfillcolor{textcolor}%
\pgftext[x=4.076695in,y=0.069347in,left,base]{\color{textcolor}{\rmfamily\fontsize{8.000000}{9.600000}\selectfont\catcode`\^=\active\def^{\ifmmode\sp\else\^{}\fi}\catcode`\%=\active\def
\end{pgfscope}%
\begin{pgfscope}%
\pgfsetrectcap%
\pgfsetroundjoin%
\pgfsetlinewidth{1.405250pt}%
\definecolor{currentstroke}{rgb}{0.537255,0.176471,0.003922}%
\pgfsetstrokecolor{currentstroke}%
\pgfsetdash{}{0pt}%
\pgfpathmoveto{\pgfqpoint{4.781990in}{0.108236in}}%
\pgfpathlineto{\pgfqpoint{4.920879in}{0.108236in}}%
\pgfpathlineto{\pgfqpoint{5.059768in}{0.108236in}}%
\pgfusepath{stroke}%
\end{pgfscope}%
\begin{pgfscope}%
\definecolor{textcolor}{rgb}{0.000000,0.000000,0.000000}%
\pgfsetstrokecolor{textcolor}%
\pgfsetfillcolor{textcolor}%
\pgftext[x=5.148657in,y=0.069347in,left,base]{\color{textcolor}{\rmfamily\fontsize{8.000000}{9.600000}\selectfont\catcode`\^=\active\def^{\ifmmode\sp\else\^{}\fi}\catcode`\%=\active\def
\end{pgfscope}%
\end{pgfpicture}%
\makeatother%
\endgroup%
\par
  \medskip
  \noindent
  \begin{minipage}[t]{2.339964in}%
    \input{media/hp_adam_cmaes.pgf}\par
    \centering
    \begin{minipage}[t]{\dimexpr2.339964in-8pt\relax}%
      \caption{}\label{V}%
    \end{minipage}%
  \end{minipage}%
C
    {Median best-so-far $f - f^{*}$ over 25 runs on the Attractive Sector ($d = 5$) problem, comparing Adam at six learning rates with CMA-ES at an initial step size of $0.2$ box widths. Tuning the learning rate improves Adam's final value by almost two orders of magnitude, but CMA-ES still ends more than seven orders lower than the best Adam. This suggests optimizer choice can matter more than exhaustive hyperparameter tuning.}%
    {fig:hyper_lr}\hfill
  \begin{minipage}[t]{2.339964in}%
    \input{media/protocol_l.pgf}\par
    \centering
    \begin{minipage}[t]{\dimexpr2.339964in-8pt\relax}%
      \caption{}\label{V}%
    \end{minipage}%
  \end{minipage}%
C
    {Median best-so-far $f - f^{*}$ on the Linear Slope ($d = 10$) problem for AdaGrad and PES over 25 runs; shading indicates the interquartile range. Under a fixed budget of $3{,}000$ evaluations, the methods differ by $\Delta f = 4.7$, which is not meaningful in isolation. Under a fixed target $\tau = f^{*} + 10^{-4}$, they differ by $1{,}810$ evaluations, which represents an interpretable effort.}%
    {fig:protocol_budget_target}\hfill
  \begin{minipage}[t]{2.339964in}%
    \input{media/protocol_a.pgf}\par
    \centering
    \begin{minipage}[t]{\dimexpr2.339964in-8pt\relax}%
      \caption{}\label{V}%
    \end{minipage}%
  \end{minipage}%
C
    {Median best-so-far gap $f - f^{*}$ on the Rotated Rosenbrock ($d = 40$) problem for CMA-ES and Adam over 25 runs; shading shows the interquartile range. The dotted line indicates the hardest target reached in at least half the runs by both methods. By iterations (dashed), CMA-ES reaches it sooner; by function evaluations (solid), Adam does. Since Adam uses one evaluation per iteration, its dashed and solid curves coincide.}%
    {fig:protocol_cost}
\end{figure*}

We focus on differentiable design problems, a class that is both broad and rapidly expanding. With automatic differentiation, gradients can be computed for any simulation in a differentiable programming environment~\autocite{Bradbury2018,Blondel2021}, and in data-driven design the objective is often a trained surrogate model that is differentiable by construction~\autocite{Bessa2017}.

\subsection{Performance Assessment}
\label{subsec:assessment}

The performance of an optimizer on a given problem can be viewed as the quality of the solution achieved relative to the invested cost~\autocite{Hansen2022}.

\paragraph{Cost metrics}
The cost metric captures what is spent to optimize, and three measures are commonly used: CPU or wall-clock time, the number of objective function evaluations, and the number of optimizer iterations. The wall-clock time is the most straightforward measure, but it reflects the experimental setup rather than the optimization method itself. It depends on factors such as the implementation language and the hardware used, which are difficult to standardize, and comparisons must be repeated whenever the hardware changes~\autocite{Hansen2022,Hooker1995}. Using the number of optimizer iterations avoids this dependence, but is only justified when an iteration involves an equivalent effort between the compared methods~\autocite{Dolan2002}. This assumption breaks down when comparing a multi-point method, such as a population- or distribution-based one, with a single-point method (Figure~\ref{fig:protocol_cost}). The former evaluates the objective function multiple times per iteration and so requires substantially more work, even if that work may be parallelized. For these reasons, using the number of objective function evaluations as the cost metric has become standard practice. This is especially justified when costly objective function evaluations dominate each iteration, such as when each evaluation requires a simulation.

\paragraph{Quality metrics}

The quality metric is typically the objective function value at a particular point in the optimization process. To evaluate several optimizers on the same problem, one can compare the best objective value each method attains at a given cost. Performance can be aggregated across problems in two different ways, depending on which variable is kept constant.

Under the \emph{fixed-budget} setting, the cost axis is constant, and the quality achieved by each optimizer on each problem is measured to yield an overall performance score across the problems. However, objective values from different problems cannot simply be averaged, since large absolute values can dominate the mean and skew the comparison. Per-problem normalization does not fully resolve this. If the objective value at the initial point is orders of magnitude higher than the global minimum, the normalized range is dominated by the early descent, compressing value differences near the minimum into a negligible part of the scale (Figure~\ref{fig:protocol_normalized}). While setting up a fixed-budget approach is easy, interpreting the resulting performance is challenging. There is no clear way to quantify how much more difficult it is to reach a lower objective value, so a difference in objective value does not consistently reflect a difference in effort (Figure~\ref{fig:protocol_budget_target}).

Under the \emph{fixed-target} setting, the desired quality is fixed and the cost each optimizer needs to achieve it is recorded as the runtime. The desired quality value of the problem can be the global minimum, an approximation, or a theoretical minimum. Using the best value found by the compared optimizers is discouraged, as it binds the benchmark to the set of compared optimizers and can change the optimizer rankings if an optimizer is excluded~\autocite{Gould2016}. Reducing the results to a single success/failure indicator makes an optimizer that nearly reaches the target indistinguishable from one stuck near initialization (Figure~\ref{fig:protocol_targets}). To address this, a \emph{set} of targets can be defined. This turns the success/failure indicator into a graded measure of progress: the performance of the optimizer indicates the proportion of targets achieved. Defining appropriate targets is more challenging than setting up the fixed-budget approach, but the performance metric is easier to understand: runtimes are reported in function evaluations, so they compare optimizers on a scale with meaningful units (Figure~\ref{fig:protocol_budget_target}). The empirical cumulative distribution function (ECDF) of an optimizer gives the proportion of (problem, target) pairs it solves as a function of the number of function evaluations divided by the dimension $d$~\autocite{Hansen2022}.

\begin{figure*}[!t]
  \centering
  \begingroup%
\makeatletter%
\begin{pgfpicture}%
\pgfpathrectangle{\pgfpointorigin}{\pgfqpoint{7.139892in}{0.200000in}}%
\pgfusepath{use as bounding box, clip}%
\begin{pgfscope}%
\pgfsetbuttcap%
\pgfsetmiterjoin%
\definecolor{currentfill}{rgb}{1.000000,1.000000,1.000000}%
\pgfsetfillcolor{currentfill}%
\pgfsetlinewidth{0.000000pt}%
\definecolor{currentstroke}{rgb}{1.000000,1.000000,1.000000}%
\pgfsetstrokecolor{currentstroke}%
\pgfsetdash{}{0pt}%
\pgfpathmoveto{\pgfqpoint{0.000000in}{0.000000in}}%
\pgfpathlineto{\pgfqpoint{7.139892in}{0.000000in}}%
\pgfpathlineto{\pgfqpoint{7.139892in}{0.200000in}}%
\pgfpathlineto{\pgfqpoint{0.000000in}{0.200000in}}%
\pgfpathlineto{\pgfqpoint{0.000000in}{0.000000in}}%
\pgfpathclose%
\pgfusepath{fill}%
\end{pgfscope}%
\begin{pgfscope}%
\pgfsetrectcap%
\pgfsetroundjoin%
\pgfsetlinewidth{1.405250pt}%
\definecolor{currentstroke}{rgb}{0.749020,0.262745,0.023529}%
\pgfsetstrokecolor{currentstroke}%
\pgfsetdash{}{0pt}%
\pgfpathmoveto{\pgfqpoint{2.226923in}{0.108236in}}%
\pgfpathlineto{\pgfqpoint{2.365812in}{0.108236in}}%
\pgfpathlineto{\pgfqpoint{2.504701in}{0.108236in}}%
\pgfusepath{stroke}%
\end{pgfscope}%
\begin{pgfscope}%
\definecolor{textcolor}{rgb}{0.000000,0.000000,0.000000}%
\pgfsetstrokecolor{textcolor}%
\pgfsetfillcolor{textcolor}%
\pgftext[x=2.593590in,y=0.069347in,left,base]{\color{textcolor}{\rmfamily\fontsize{8.000000}{9.600000}\selectfont\catcode`\^=\active\def^{\ifmmode\sp\else\^{}\fi}\catcode`\%=\active\def
\end{pgfscope}%
\begin{pgfscope}%
\pgfsetrectcap%
\pgfsetroundjoin%
\pgfsetlinewidth{1.405250pt}%
\definecolor{currentstroke}{rgb}{0.368627,0.639216,0.992157}%
\pgfsetstrokecolor{currentstroke}%
\pgfsetdash{}{0pt}%
\pgfpathmoveto{\pgfqpoint{3.243655in}{0.108236in}}%
\pgfpathlineto{\pgfqpoint{3.382544in}{0.108236in}}%
\pgfpathlineto{\pgfqpoint{3.521433in}{0.108236in}}%
\pgfusepath{stroke}%
\end{pgfscope}%
\begin{pgfscope}%
\definecolor{textcolor}{rgb}{0.000000,0.000000,0.000000}%
\pgfsetstrokecolor{textcolor}%
\pgfsetfillcolor{textcolor}%
\pgftext[x=3.610321in,y=0.069347in,left,base]{\color{textcolor}{\rmfamily\fontsize{8.000000}{9.600000}\selectfont\catcode`\^=\active\def^{\ifmmode\sp\else\^{}\fi}\catcode`\%=\active\def
\end{pgfscope}%
\begin{pgfscope}%
\pgfsetrectcap%
\pgfsetroundjoin%
\pgfsetlinewidth{1.405250pt}%
\definecolor{currentstroke}{rgb}{0.423529,0.156863,0.576471}%
\pgfsetstrokecolor{currentstroke}%
\pgfsetdash{}{0pt}%
\pgfpathmoveto{\pgfqpoint{4.153453in}{0.108236in}}%
\pgfpathlineto{\pgfqpoint{4.292342in}{0.108236in}}%
\pgfpathlineto{\pgfqpoint{4.431231in}{0.108236in}}%
\pgfusepath{stroke}%
\end{pgfscope}%
\begin{pgfscope}%
\definecolor{textcolor}{rgb}{0.000000,0.000000,0.000000}%
\pgfsetstrokecolor{textcolor}%
\pgfsetfillcolor{textcolor}%
\pgftext[x=4.520120in,y=0.069347in,left,base]{\color{textcolor}{\rmfamily\fontsize{8.000000}{9.600000}\selectfont\catcode`\^=\active\def^{\ifmmode\sp\else\^{}\fi}\catcode`\%=\active\def
\end{pgfscope}%
\end{pgfpicture}%
\makeatother%
\endgroup%
\par
  \medskip
  \noindent
  \begin{minipage}[t]{2.339964in}%
    \input{media/protocol_bc.pgf}\par
    \centering
    \begin{minipage}[t]{\dimexpr2.339964in-8pt\relax}%
      \caption{}\label{V}%
    \end{minipage}%
  \end{minipage}%
C
    {Median optimality gap $f - f^{*}$ on the Ellipsoid ($d = 5$) problem for CMA-ES and Adam across 25 runs, normalized by $f(\boldsymbol{x}^0) - f^{*}$. With a budget of $10^3$ function evaluations per dimension (dotted vertical line), both normalized gaps are close to zero. The inset plot, showing $\log_{10}(f - f^{*})$ on the same evaluation-cost axis, indicates that the two methods differ by more than ten orders of magnitude. This indicates the problem with scaling with respect to the initialization $f(\boldsymbol{x}^0)$.}%
    {fig:protocol_normalized}\hfill
  \begin{minipage}[t]{2.339964in}%
    \input{media/protocol_e.pgf}\par
    \centering
    \begin{minipage}[t]{\dimexpr2.339964in-8pt\relax}%
      \caption{}\label{V}%
    \end{minipage}%
  \end{minipage}%
C
    {Median best-so-far $f - f^{*}$ on the Schaffer F7 (condition 10, $d = 5$) problem over 25 runs for CMA-ES and Adam; shading shows the interquartile range. Neither method hits the hardest target (dashed line), so a single target gives both a 0/1 score of 0. Using 51 targets (grey lines), CMA-ES reaches 21 on average, while Adam reaches 2, providing a graded success measure.}%
    {fig:protocol_targets}\hfill
  \begin{minipage}[t]{2.339964in}%
    \input{media/protocol_f.pgf}\par
    \centering
    \begin{minipage}[t]{\dimexpr2.339964in-8pt\relax}%
      \caption{}\label{V}%
    \end{minipage}%
  \end{minipage}%
C
    {Best so far $f - f^{*}$ on the Gallagher's 21-peak ($d = 40$) problem from 25 L-BFGS runs plotted versus iterations. The runs differ only in the initial point $\boldsymbol{x}^0$, yet they converge to local minima that differ by almost two orders of magnitude. This highlights how strongly the choice of $\boldsymbol{x}^0$ could affect optimization performance.}%
    {fig:protocol_x0}
\end{figure*}

\paragraph{Realizations}
Optimization performance depends on the initial point $\boldsymbol{x}^0$, as optimizers can converge to local minima (Figure~\ref{fig:protocol_x0}). It is common practice to perform multiple optimization runs (realizations) from independently sampled initial points. The expected performance across these realizations indicates what a user can expect from a single run when the initialization is unknown. In practice, optimizers are often restarted during a run. A fast-converging optimizer allows a restart scheme to explore multiple initializations within a fixed cost, whereas exploratory ones may spend the entire run on just one initialization. Simply averaging performance across realizations removes this effect (Figure~\ref{fig:protocol_restarts}). Instead, simulated restarts approximate this restart behavior~\autocite{Hansen2022}. For each target, the runs are taken in random order, and their evaluations are summed up to and including the first run that reaches the target. The mean of this sum over 50 random orders is the expected runtime for the target, and a target counts as solved at a given cost when its expected runtime is within that cost. A target that no run reaches is never solved.

\paragraph{Stopping criteria and failure handling}

The expected performance is highly sensitive to the stopping criterion of the optimizer and the handling of failures (Figure~\ref{fig:protocol_failure}). These criteria may be set externally by enforcing a fixed cost or determined from the optimization process itself, such as the objective function value improvement over a moving window. Stopping earlier lowers the cost of unsuccessful runs and can boost expected performance by enabling more restarts under the same budget. However, it also raises the risk of prematurely terminating a promising run, which degrades performance. Suitable stopping settings depend on both the optimizer and the specific problem. A run can also fail before any stopping criterion is met, when the memory or computation that the optimizer needs per iteration exceeds what is available. CMA-ES stores a $d \times d$ covariance matrix, so its memory grows quadratically with $d$~\autocite{Hansen2016b}. Bayesian optimization with a Gaussian process conditions on all $n$ points evaluated so far through an $n \times n$ kernel matrix, so its memory grows quadratically with $n$ and the factorization of that matrix cubically~\autocite{Rasmussen2006}. Since budgets are commonly set as a multiple of $d$, this cost grows with $d$ as well. Such a run produces no result, and the benchmark must decide how to count it. Scoring it as if it had reached no target charges the optimizer for an overhead that the evaluation count otherwise leaves out. Leaving it out instead compares the optimizer only on the problems it can run, which hides those on which it is unusable, and an oracle such as the VBS is then taken over fewer candidates on exactly those problems.

\begin{figure*}[!t]
  \centering
  \begingroup%
\makeatletter%
\begin{pgfpicture}%
\pgfpathrectangle{\pgfpointorigin}{\pgfqpoint{7.139892in}{0.200000in}}%
\pgfusepath{use as bounding box, clip}%
\begin{pgfscope}%
\pgfsetbuttcap%
\pgfsetmiterjoin%
\definecolor{currentfill}{rgb}{1.000000,1.000000,1.000000}%
\pgfsetfillcolor{currentfill}%
\pgfsetlinewidth{0.000000pt}%
\definecolor{currentstroke}{rgb}{1.000000,1.000000,1.000000}%
\pgfsetstrokecolor{currentstroke}%
\pgfsetdash{}{0pt}%
\pgfpathmoveto{\pgfqpoint{0.000000in}{0.000000in}}%
\pgfpathlineto{\pgfqpoint{7.139892in}{0.000000in}}%
\pgfpathlineto{\pgfqpoint{7.139892in}{0.200000in}}%
\pgfpathlineto{\pgfqpoint{0.000000in}{0.200000in}}%
\pgfpathlineto{\pgfqpoint{0.000000in}{0.000000in}}%
\pgfpathclose%
\pgfusepath{fill}%
\end{pgfscope}%
\begin{pgfscope}%
\pgfsetrectcap%
\pgfsetroundjoin%
\pgfsetlinewidth{1.405250pt}%
\definecolor{currentstroke}{rgb}{0.423529,0.156863,0.576471}%
\pgfsetstrokecolor{currentstroke}%
\pgfsetdash{}{0pt}%
\pgfpathmoveto{\pgfqpoint{2.681822in}{0.108236in}}%
\pgfpathlineto{\pgfqpoint{2.820711in}{0.108236in}}%
\pgfpathlineto{\pgfqpoint{2.959600in}{0.108236in}}%
\pgfusepath{stroke}%
\end{pgfscope}%
\begin{pgfscope}%
\definecolor{textcolor}{rgb}{0.000000,0.000000,0.000000}%
\pgfsetstrokecolor{textcolor}%
\pgfsetfillcolor{textcolor}%
\pgftext[x=3.048489in,y=0.069347in,left,base]{\color{textcolor}{\rmfamily\fontsize{8.000000}{9.600000}\selectfont\catcode`\^=\active\def^{\ifmmode\sp\else\^{}\fi}\catcode`\%=\active\def
\end{pgfscope}%
\begin{pgfscope}%
\pgfsetrectcap%
\pgfsetroundjoin%
\pgfsetlinewidth{1.405250pt}%
\definecolor{currentstroke}{rgb}{0.749020,0.262745,0.023529}%
\pgfsetstrokecolor{currentstroke}%
\pgfsetdash{}{0pt}%
\pgfpathmoveto{\pgfqpoint{3.663560in}{0.108236in}}%
\pgfpathlineto{\pgfqpoint{3.802449in}{0.108236in}}%
\pgfpathlineto{\pgfqpoint{3.941338in}{0.108236in}}%
\pgfusepath{stroke}%
\end{pgfscope}%
\begin{pgfscope}%
\definecolor{textcolor}{rgb}{0.000000,0.000000,0.000000}%
\pgfsetstrokecolor{textcolor}%
\pgfsetfillcolor{textcolor}%
\pgftext[x=4.030227in,y=0.069347in,left,base]{\color{textcolor}{\rmfamily\fontsize{8.000000}{9.600000}\selectfont\catcode`\^=\active\def^{\ifmmode\sp\else\^{}\fi}\catcode`\%=\active\def
\end{pgfscope}%
\end{pgfpicture}%
\makeatother%
\endgroup%
\par
  \medskip
  \noindent
  \begin{minipage}[t]{2.339964in}%
    \input{media/protocol_g.pgf}\par
    \centering
    \begin{minipage}[t]{\dimexpr2.339964in-8pt\relax}%
      \caption{}\label{V}%
    \end{minipage}%
  \end{minipage}%
C
    {ECDFs for L-BFGS and CMA-ES on the Gallagher's 21-peak ($d = 2$) problem, shown as averages over individual runs (dashed) and with simulated restarts (solid). On average, CMA-ES performs better. When restarts are included, L-BFGS comes out ahead, since its unsuccessful runs terminate quickly and free up budget for additional initializations.}%
    {fig:protocol_restarts}\figcolumngap
  \begin{minipage}[t]{2.339964in}%
    \input{media/protocol_h.pgf}\par
    \centering
    \begin{minipage}[t]{\dimexpr2.339964in-8pt\relax}%
      \caption{}\label{V}%
    \end{minipage}%
  \end{minipage}%
C
    {Expected runtime (ERT) on the Lunacek bi-Rastrigin ($d = 40$) problem for L-BFGS and CMA-ES to hit the easiest target, where runs are truncated at an increasing maximum budget. When unsuccessful runs are counted only up to their last improvement (solid), L-BFGS stays in front. If instead the entire budget is charged (dashed), the ranking becomes budget-dependent. CMA-ES does not fail in this setting, so both of its curves overlap.}%
    {fig:protocol_failure}
\end{figure*}

\subsection{Benchmark Suites}
\label{subsec:suites}

Most benchmark suites provide the experimental protocol for all design decisions mentioned earlier. Table~\ref{tab:protocol-comparison} summarizes the protocol choices of several established suites. These protocols vary between suites and reflect both the kind of problem and the optimizers that the suite is intended to evaluate.

\newcolumntype{Y}{>{\raggedright\arraybackslash}X}

\begin{table}[t]
  \centering
  \caption{Experimental protocol choices of the BBOB, CEC~2017, EXPObench, and HPOBench benchmark suites.}
  \label{tab:protocol-comparison}
  \footnotesize
  \begin{tabularx}{\textwidth}{@{}l Y Y Y Y@{}}
    \toprule
    & \textbf{BBOB}~\autocite{Hansen2009} & \textbf{CEC~2017}~\autocite{Awad2016} & \textbf{EXPObench}~\autocite{Bliek2023} & \textbf{HPOBench}~\autocite{Eggensperger2022} \\
    \midrule

    Cost metric
      & Objective function evaluations. The CPU time is reported separately.
      & Objective function evaluations. No CPU timing experiments.
      & Objective function evaluations and wall-clock time.
      & Objective function evaluations, fidelity level (epochs, data fraction) and accumulated benchmark time. \\
    \addlinespace

    Quality metric
      & Fixed-target: 51 targets, log-spaced in $[10^{2},10^{-8}]$ relative to the global minimum $f^{*}$.
      & Fixed-budget: $f-f^{*}$, thresholded at $10^{-8}$. Reported as final-error statistics and a composite error/rank score.
      & Fixed-budget: best objective found. No known $f^{*}$.
      & Fixed-budget over time: regret against the best known value for tabular and surrogate problems, absolute objective values otherwise. Aggregated as performance- or rank-over-time. \\
    \addlinespace

    Restarts
      & A restarted sequence is treated as a single run. 15 realizations across 15 instances. Expected runtime estimated via simulated restarts using bootstrapping.
      & No restarts. Mean performance over 51 independent realizations.
      & No restarts. Multiple realizations per problem, with the number set by the task.
      & No restarts. Multiple realizations across 32 pseudo-random number generator seeds. \\
    \addlinespace

    Stopping criteria
      & Free; chosen and reported by the user (recommended maximum function evaluations of $10^{5}$--$10^{7}\cdot d$). Failed runs charge all evaluations spent, so early stopping trades cost against unresolved targets.
      & Fixed: maximum number of function evaluations of $10^{4}\cdot d$, or $f-f^{*} \leq 10^{-8}$.
      & Fixed evaluation budget, set per problem according to simulation cost.
      & Fixed evaluation budget per benchmark family, expressed in accumulated time or evaluations. \\
    \addlinespace

    Failure handling
      & Explicit: unsuccessful runs are penalized their full runtime.
      & Implicit: no runtime cost, a stalled run only contributes a large objective function value.
      & Implicit: a failed simulation is a missing evaluation rather than a penalized cost.
      & Implicit: no runtime cost; the trajectory construction instead resolves inconsistencies across fidelities. \\
    \addlinespace

    Constraints
      & Soft box constraints $[-5,5]^{d}$; functions defined on all of $\mathbb{R}^{d}$. Explicit constraints in the separate \texttt{bbob-constrained} suite.
      & Hard box constraints $[-100,100]^{d}$. Explicit constraints are provided in the separate constrained competitions.
      & Mixed continuous, integer and categorical variables; some problems carry simulation-side feasibility constraints.
      & Structured, conditional and hierarchical configuration spaces rather than a box domain. \\

    \bottomrule
  \end{tabularx}
\end{table}

In black-box optimization suites such as BBOB~\autocite{Hansen2009,Hansen2009a} and CEC competition benchmarks~\autocite{Suganthan2005,Awad2016,Li2013}, the objectives are given in closed form, so the landscape is controlled and the global optimum is known. Naturally, a fixed-target protocol follows since the targets can be stated as precision levels relative to the global minimum. When the objective comes from a simulator or a trained model, this reference point is typically not available. EXPObench~\autocite{Bliek2023} draws problems from engineering and computer science applications, mimicking expensive real-world optimization problems, and reports quality under a fixed budget because no optimum is known. HPOBench~\autocite{Eggensperger2022} collects hyperparameter optimization problems and reports regret with respect to the best value observed so far.

Analytical benchmark function suites are designed to be inexpensive enough to allow budgets of many thousands of evaluations, as well as repeated runs to assess sensitivity to initialization. The maximum cost budget is commonly set as a multiple of the problem dimension, reflecting the growth of the search space with the size of the input space. For high-fidelity simulations or objectives that require training a model, that same protocol is infeasible, and the available budget shrinks by orders of magnitude. The notion of cost also changes: when evaluation time dominates optimizer overhead, wall-clock time and evaluation counts no longer coincide, and in the multi-fidelity setting of HPOBench an evaluation is described not only by its wall-clock time but also by its fidelity.

These protocol differences become a problem when results from several suites are pooled into a single, more diverse collection, as is desirable when training an algorithm selector. Platforms that combine results across suites do not eliminate these differences. Analysis frameworks standardize how runs are stored and how performance profiles are derived from them~\autocite{Doerr2018,Wang2022}. Benchmarking libraries connect a set of optimizers to multiple problem collections and output rankings~\autocite{Rapin2018,Liu2020}. However, all of these operate on archived data generated under their original suite protocol and inherit its choices, so measurements produced under one protocol are not immediately comparable to those produced under another.

\subsection{Profiling the Existing Suites}
\label{subsec:audit}

\noindent To examine how the benchmark suites behave when run under the same experimental protocol, and how well they function as training data for algorithm selection, we profile BBOB~\autocite{Hansen2009}, BBOB-noisy~\autocite{Hansen2009a}, CEC~2005~\autocite{Suganthan2005}, and CEC~2017~\autocite{Awad2016} using the 60 candidate optimizers listed in Appendix~\ref{app:dataset-optimizers}. We write the suites as run under the protocol below \texttt{bbob}, \texttt{bbob-noisy}, \texttt{cec2005}, and \texttt{cec2017}, and Appendix~\ref{app:implementations} describes how every suite is implemented. We also include random search as a baseline, and run all experiments with a fixed set of protocol settings.

As in all suites listed in Table~\ref{tab:protocol-comparison}, we use the number of objective function evaluations as a cost measure. For the quality metric, we follow the fixed-target approach, since runtimes reported in function evaluations provide meaningful units that can be interpreted quantitatively~\autocite{Hansen2022}. The single-objective suites of the COCO platform~\autocite{Hansen2016} use one precision grid for all problems and assume that each function is scaled so that this grid spans the meaningful range of its landscape~\autocite{Hansen2022}. This requires the suite designer to know the global structure of each function and what makes a given target easy or hard to reach, knowledge that is not available for problems outside a curated analytical suite. Instead, we construct the precision vector $\boldsymbol{\varepsilon}$ per problem. The targets $\boldsymbol{\tau}$ for each problem $p$ are defined as

\begin{equation}
    \boldsymbol{\tau}_p(\boldsymbol{\varepsilon}^p) = l_p^{\mathrm{ref}} \mathbf{1} + \boldsymbol{\varepsilon}^p,
\label{eq:target}
\end{equation}

where $l_p^{\mathrm{ref}}$ is the reference value of problem $p$, its known global minimum $f^{*}$, and $\boldsymbol{\varepsilon}^p = (\varepsilon_1^p, \dots, \varepsilon_{n_\tau}^p)^\top \in \mathbb{R}_{\geq 0}^{n_\tau}$ collects the $n_\tau$ precisions, each defining a target. We anchor the easiest precision $\varepsilon_{1}^p$ to the performance of a naive random search with the same cost axis:

\begin{equation}
    \varepsilon_{1}^{p} = q_{0.25}\!\left(l_p^{\mathrm{RS}}\right) - l_p^{\mathrm{ref}},
\label{eq:eps-max}
\end{equation}

where $q_{0.25}(l_p^{\mathrm{RS}})$ is the first quartile of the objective function values of individual random-search samples. All $n_\tau = 51$ precisions are logarithmically spaced between $\varepsilon_1^p$ and a floor $\varepsilon_{\min} = 10^{-8}$, which matches the hardest precision of the COCO grid:

\begin{equation}
    \varepsilon_k^{p} = \varepsilon_{1}^{p} \left( \frac{\varepsilon_{\min}}{\varepsilon_{1}^{p}} \right)^{\frac{k-1}{n_\tau - 1}}, \qquad k = 1, \dots, n_\tau.
\label{eq:eps-grid}
\end{equation}

Each optimizer is run $25$ times on every instance, and the runs are aggregated via simulated restarts~\autocite{Hansen2022}. This reflects real-world practice, in which a run that stalls is restarted with a new initialization. Every problem is posed in normalized coordinates, in which the native box of its suite becomes $[0,1]^{d}$. The $25$ starting points $\boldsymbol{x}^0$ are drawn uniformly from this box. Every run has a budget $B$ of $10^3$ function evaluations per dimension, up to at most $10^5$. Each call to the objective counts as one function evaluation, whether it returns the value alone or the value together with the gradient. Not charging anything additional for the gradient aligns with the differentiable problems in Section~\ref{sec:relatedwork}, where reverse-mode automatic differentiation produces the gradient at a small constant-factor overhead relative to evaluating the objective, regardless of $d$. 

Apart from this budget, no stopping criterion is used. We avoid using internal stopping criteria because appropriate parameter choices depend heavily on the problem properties, and enforcing a single setting would introduce a bias. A run that does not reach a target is charged, for that target, only the evaluations spent up to the last improvement of its best-found objective value, determined in hindsight. While this is an optimistic perspective, since it assumes that a run is stopped exactly when it ceases to make progress, the alternative of charging each failed run its full budget could bias the expected performance, because it would then depend on the chosen per-run budget rather than on the optimizer itself (Figure~\ref{fig:protocol_failure}). 

For noisy problems, optimizers observe only stochastic objective values. However, each target is computed from the noise-free values at the sampled points, as in COCO~\autocite{Hansen2009a}. The problems are not subject to box-constraints. Each problem has four instances, from seeds 0--3. All runs are executed in double precision. 

\begin{table}[!t]
\caption{Potential for algorithm selection in the benchmark suites, by AUC, with the VBS and SBS taken over all 60 candidates. Gap is the VBS minus the AUC of the SBS. Beats SBS is the fraction of instances on which the VBS exceeds the AUC of the SBS by more than $0.02$; the leading share is the fraction of those instances won by the most frequent winner.}
\label{tab:audit}
\centering
\setlength{\tabcolsep}{4pt}
\begin{tabularx}{\columnwidth}{l c L c c c c}
\toprule
\textbf{Suite} & \textbf{VBS} & \textbf{SBS} & \textbf{SBS AUC} & \textbf{Gap} & \textbf{Beats SBS} & \textbf{Leading share} \\
\midrule
\texttt{bbob}       & 0.425 & L-BFGS        & 0.332 & 0.093 & 59\% & 25\% \\
\texttt{bbob-noisy} & 0.450 & Rprop         & 0.342 & 0.108 & 75\% & 38\% \\
\texttt{cec2005}    & 0.251 & L-BFGS        & 0.201 & 0.049 & 66\% & 19\% \\
\texttt{cec2017}    & 0.251 & L-BFGS        & 0.219 & 0.031 & 29\% & 50\% \\
\bottomrule
\end{tabularx}
\end{table}

\noindent To compare optimizers on a given problem, we summarize the ECDF curve by the area under it (AUC), a standard measure of anytime performance~\autocite{Vermetten2022, Lopez-Ibanez2025}. We integrate the ECDF over $\log_{10}$ of the evaluations per dimension, from $10^{-1}$ to $2.5 \cdot 10^4$, the largest expected runtime that simulated restarts can reach. We divide by the length of this interval so that the AUC lies in $[0,1]$. Here the SBS is the optimizer with the largest average AUC across the entire suite. It is the optimizer a practitioner would recommend using by default on all problems in the suite if the available budget is not known in advance, since the AUC weighs all budgets up to $2.5 \cdot 10^4$ evaluations per dimension equally.

To quantify how much performance can be gained by choosing an optimizer on a per-problem basis, we visualize two oracle references. The VBS selects, for each problem, the candidate with the largest AUC. The \emph{per-budget virtual best solver} ($\mathrm{VBS}_{\mathrm{budget}}$) takes, on each problem and at each cost, the largest fraction of targets that any candidate reaches. The $\mathrm{VBS}_{\mathrm{budget}}$ cannot be achieved by a single choice of optimizer, since the best candidate may change along the cost axis. In this section, both references range over all 60 candidates. From Section~\ref{subsec:selection} on, they range over the four portfolio members, and we call them the portfolio VBS and portfolio $\mathrm{VBS}_{\mathrm{budget}}$. The gap between $\mathrm{VBS}_{\mathrm{budget}}$ and VBS shows how much performance is lost by committing to one optimizer per problem, while the gap between VBS and SBS indicates the benefit of algorithm selection over using a single optimizer for the entire suite~\autocite{Bischl2012}.

\paragraph{Selection gap per suite}
Table~\ref{tab:audit} reports both the VBS and SBS for each suite, as well as the proportion of instances on which the VBS exceeds the AUC of the SBS by more than $0.02$ and, within that subset, the share won by the most frequent winner. There is potential for algorithm selection on \texttt{bbob}, \texttt{bbob-noisy}, and \texttt{cec2005}, while for \texttt{cec2017} the SBS lies within $0.03$ of the VBS.


\begin{figure*}[!t]
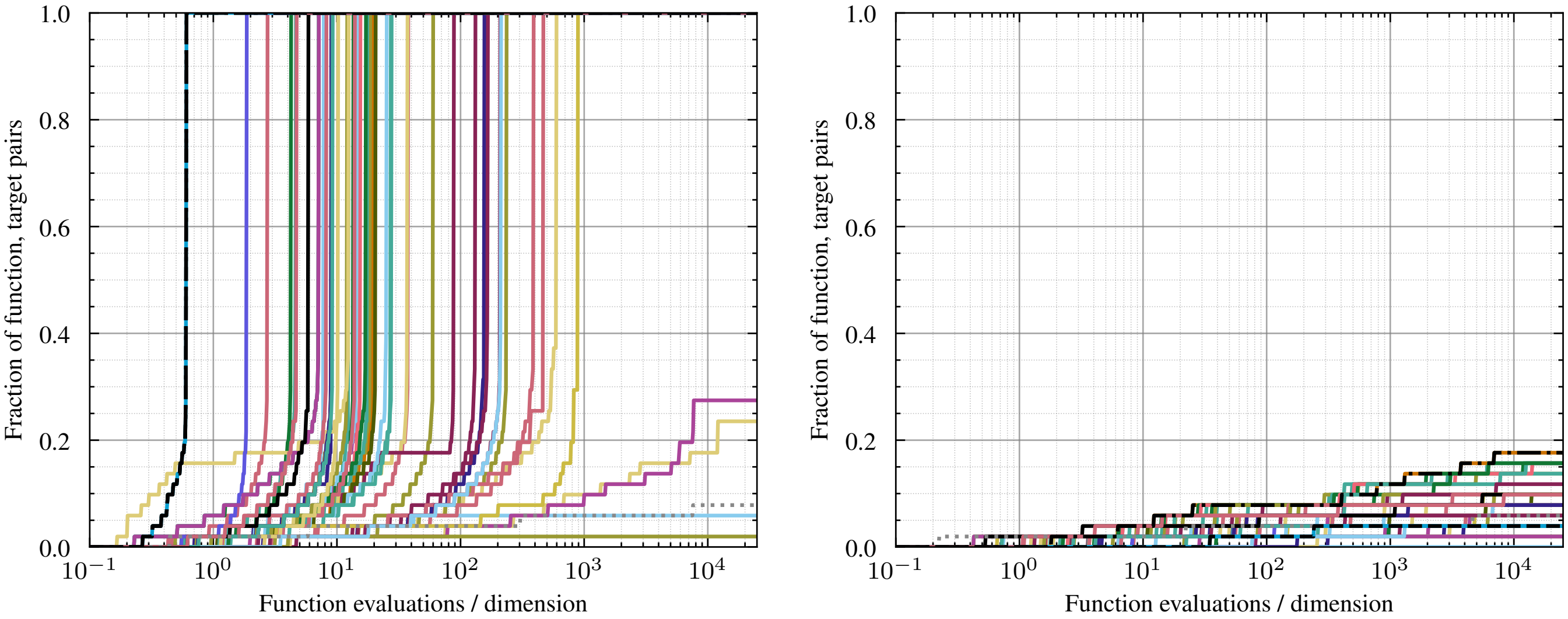

  \begingroup
    \catcode`\_=12
    \noindent
  \parbox[t]{3.539946in}{%
    \input{media/rtd_task_2db3beb743a4d3de.pgf}\par
    \vspace{2pt}%
    {\centering\footnotesize (a) Linear slope, $d = 10$\par}%
  }%
\hfill
  \parbox[t]{3.539946in}{%
    \input{media/rtd_task_5aab390b89e48c0a.pgf}\par
    \vspace{2pt}%
    {\centering\footnotesize (b) Lunacek bi-Rastrigin, $d = 20$\par}%
  }%
\par
  \endgroup
  \caption{Empirical cumulative distribution function of the candidates on two \texttt{bbob} problems at opposite extremes: (a)~the linear slope in 10-D, the problem with the highest 10th-percentile AUC across the candidates, on which most optimizers reach every target; and (b)~the Lunacek bi-Rastrigin function in 20-D, the problem with the lowest VBS, on which no candidate exceeds an AUC of $0.07$.}
  \label{fig:rtd_tasks_extremes}
\end{figure*}

\paragraph{Uninformative problems}
Targets that nearly every optimizer can achieve with a small cost are useful to check that an optimizer behaves correctly on simple problems, while targets that no optimizer attains indicate where the candidates fail. However, for choosing an optimizer, neither extreme is very helpful. If all optimizers perform the same on a given problem, the choice among them is irrelevant: the problem tells the selector nothing and dilutes the aggregate performance. Figure~\ref{fig:rtd_tasks_extremes} illustrates these extremes in the \texttt{bbob} suite: one problem on which nearly every candidate reaches all targets, and one with the lowest VBS, where no candidate reaches an AUC above $0.07$. An algorithm-selection benchmark should instead include problems on which performance varies across the candidates.

%
%
%

\begin{figure*}[!t]
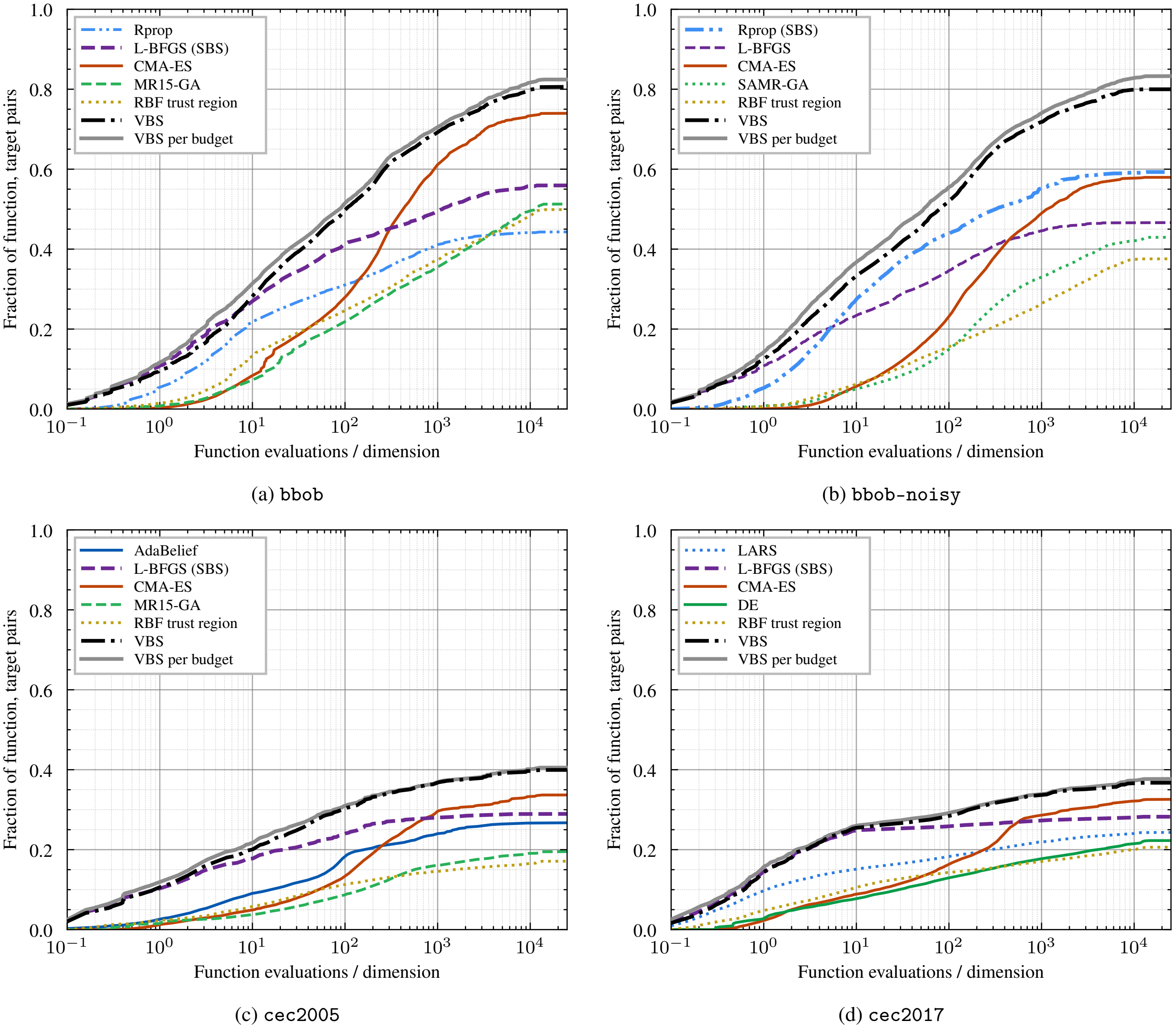

  \begingroup
    \catcode`\_=12
    \noindent
  \parbox[t]{3.539946in}{%
    \input{media/rtd_bbob_best.pgf}\par
    \vspace{2pt}%
    {\centering\footnotesize (a) \texttt{bbob}\par}%
  }%
\hfill
  \parbox[t]{3.539946in}{%
    \input{media/rtd_bbob_noisy_best.pgf}\par
    \vspace{2pt}%
    {\centering\footnotesize (b) \texttt{bbob-noisy}\par}%
  }%
\par
    \medskip
    \noindent
  \parbox[t]{3.539946in}{%
    \input{media/rtd_cec2005_best.pgf}\par
    \vspace{2pt}%
    {\centering\footnotesize (c) \texttt{cec2005}\par}%
  }%
\hfill
  \parbox[t]{3.539946in}{%
    \input{media/rtd_cec2017_best.pgf}\par
    \vspace{2pt}%
    {\centering\footnotesize (d) \texttt{cec2017}\par}%
  }%
\par
  \endgroup
  \caption{Empirical cumulative distribution function of the optimizer with the highest mean AUC in each family on the (a)~\texttt{bbob}, (b)~\texttt{bbob-noisy}, (c)~\texttt{cec2005} and (d)~\texttt{cec2017} suites, with the VBS and the $\mathrm{VBS}_{\mathrm{budget}}$ over all 60 candidates. The SBS is drawn thicker and marked in each legend.}
  \label{fig:rtd_best}
\end{figure*}

\paragraph{Best family by budget}
Figure~\ref{fig:rtd_best} reports, for each suite, the candidate that achieves the highest AUC within each optimizer family. At large budgets, distribution-based methods are best on all suites but \texttt{bbob-noisy}, where they finish just behind the best first-order method, whereas at small budgets quasi-Newton and first-order methods dominate. Among the instances where the candidates differ at both costs, on $44.5\%$ there is no single optimizer that reaches the most targets both at $10^1$ function evaluations per dimension and at $2.5 \cdot 10^4$ function evaluations per dimension. Since the AUC balances both regimes, no family is uniformly best by AUC: first-order methods are best on \texttt{bbob-noisy}, and quasi-Newton methods lead on \texttt{bbob}, \texttt{cec2005}, and \texttt{cec2017}. The noise of \texttt{bbob-noisy} acts on objective values only: the gradient of a noisy value is a positive multiple of the noise-free gradient, so for first-order candidates the noise perturbs step lengths, not directions. Counted per instance, wins are distributed across the distribution-based, first-order, and quasi-Newton families, while population-based and surrogate-based methods win few ($1.7\%$ and $5.2\%$, respectively). Appendix~\ref{app:suite-rtds} shows the ECDFs of all 60 candidates on each suite.

\paragraph{Dimensionality}
The profiled suites stop at 40-D for BBOB and 50-D for CEC, while the differentiable design and model-training problems that motivate this work commonly have hundreds to millions of parameters. Dimensionality is also where optimizer families differ most in per-iteration overhead, costs the evaluation count omits and that can prevent a run from finishing. This is why variants of CMA-ES with a separable or low-rank covariance were proposed for high-dimensional landscapes~\autocite{Ros2008,Nomura2022}, and first-order methods are the standard choice for training models with many parameters~\autocite{Kingma2015}. A benchmark suite limited to 50-D cannot show how algorithm selection behaves in this regime.

The CEC~2013 LSGO~\autocite{Li2013} benchmark suite creates 1000-D problems, while bbob-largescale~\autocite{Varelas2020} extends BBOB to 640-D. In each case, every additional dimension affects the resulting objective value. This effect does not match the behavior of over-parameterized models commonly used in neural network training. These landscapes are high-dimensional yet effectively low-rank. Gradients tend to align with the subspace spanned by a small set of Hessian eigenvectors~\autocite{Gur-Ari2018}, the Hessian spectrum separates into a near-zero bulk plus a few outliers~\autocite{Sagun2018,Papyan2019}, and optimization can succeed inside random subspaces that are much smaller than the total number of parameters~\autocite{Li2018}. \textcite{Wang2016a} captured this phenomenon as low effective dimensionality: the objective changes only within a linear subspace.

Together, these findings highlight three shortcomings in existing suites as training data for algorithm selection. First, on many problems the candidates perform alike. Second, wins are distributed unevenly and the SBS varies across suites, so the best overall optimizer for a combined collection depends on the particular mix of suites included. Third, no suite attains the high dimensionalities seen in the intended applications.
\section{Dataset Construction}
\label{sec:construction}



As mentioned in Section~\ref{subsec:audit}, simply increasing the dimensionality of a benchmark function does not produce the loss landscape characteristics of over-parameterized neural networks. Instead, we impose this effect directly by embedding a $d_{\text{int}}$-dimensional BBOB function $f$ in a $d$-dimensional space with $d_{\text{int}} \le d$:

\begin{equation}
    F(\boldsymbol{x}) = f\!\left(\boldsymbol{z}^{*} + w\,\boldsymbol{B}\,(\boldsymbol{x} - \boldsymbol{\xi})\right)
    \label{eq:embedded}
\end{equation}

for $\boldsymbol{x} \in [0,1]^{d}$. The matrix $\boldsymbol{B} \in \mathbb{R}^{d_{\text{int}} \times d}$ has orthonormal rows, taken from the reduced QR factorization of a Gaussian matrix, and the anchor $\boldsymbol{\xi}$ is drawn uniformly from $[0,1]^{d}$. The minimizer of $f$ is $\boldsymbol{z}^{*}$, and $w$ is the width of the native box of $f$. This is the scaling factor that plain BBOB problems use to map $[0,1]^{d}$ onto $[-5,5]^{d}$. Because every row of $\boldsymbol{B}$ is a unit vector and the coordinates of $\boldsymbol{x}$ and $\boldsymbol{\xi}$ are independent with equal variance, the uniform starting points of Section~\ref{subsec:audit} spread each argument of $f$ approximately as widely as in the plain suite: its standard deviation is $w/\sqrt{6} \approx 4.1$ native units, against about $3.7$ for $\boldsymbol{z} - \boldsymbol{z}^{*}$ in plain BBOB, where the start is uniform on $[-5,5]^{d}$ and the optimum on $[-4,4]^{d}$. Since $F(\boldsymbol{\xi}) = f(\boldsymbol{z}^{*})$, the anchor is a global minimizer, so the minimum lies inside the box and its value is known exactly, as the targets of Equation~\eqref{eq:target} require.

This construction gives these problems the structure reported for over-parameterized models. The gradient of $F$ lies in the $d_{\text{int}}$-dimensional row space of $\boldsymbol{B}$, an exact and fixed version of the subspace concentration observed for gradient descent on deep networks~\autocite{Gur-Ari2018}. Where $f$ is twice differentiable, the Hessian of $F$ has the eigenvalues of the Hessian of $f$, scaled by $w^2$, together with $d-d_{\text{int}}$ zero eigenvalues: the bulk-plus-outliers shape reported for such models~\autocite{Sagun2018,Papyan2019}. Because $F$ depends on $\boldsymbol{x}$ only through $\boldsymbol{B}(\boldsymbol{x} - \boldsymbol{\xi})$, it is constant along the null space of $\boldsymbol{B}$, and its minimizer is a $(d-d_{\text{int}})$-dimensional manifold through $\boldsymbol{\xi}$ rather than a point. In the terms of \textcite{Wang2016a}, $F$ has effective dimensionality $d_{\text{int}}$. We call $d_{\text{int}}$ the intrinsic dimension; it is set by construction, not measured as in \textcite{Li2018}.

All 24 noiseless BBOB functions, with $d_{\text{int}} \in \{2, 5, 10, 40\}$, are embedded in $d \in \{64, 1024\}$, with four random seeds per combination. The resulting 192 problems (768 instances) have ratios $d / d_{\text{int}}$ from $1.6$ to $512$ and form the \texttt{bbob-embedded} suite.


\begin{table}[!t]
\caption{The problem pool: suites, dimensions, and seeds.}
\label{tab:pool}
\centering
\setlength{\tabcolsep}{4pt}
\begin{tabularx}{\columnwidth}{l c L c c}
\toprule
\textbf{Suite} & \textbf{Functions} & \textbf{Dimensions} & \textbf{Seeds} & \textbf{Instances} \\
\midrule
\texttt{bbob}          & 24 & $d \in \{2, 3, 5, 10, 20, 40\}$ & 4 & 576  \\
\texttt{bbob-embedded} & 24 & $d_{\text{int}} \in \{2, 5, 10, 40\}$ \newline $d \in \{64, 1024\}$ & 4 & 768 \\
\texttt{bbob-noisy}    & 30 & $d \in \{2, 3, 5, 10, 20, 40\}$ & 4 & 720  \\
\texttt{cec2005}       & 25 & $d \in \{10, 30, 50\}$ & 4 & 300 \\
\texttt{cec2017}       & 29 & $d \in \{10, 30, 50\}$ & 4 & 348 \\
\midrule
\textbf{Total}         &    &            &   & \textbf{2712} \\
\bottomrule
\end{tabularx}
\end{table}

\noindent The pool of benchmark problems $\mathcal{P}$ aggregates the four suites profiled in Section~\ref{subsec:audit} with the \texttt{bbob-embedded} suite (Table~\ref{tab:pool}). As in Section~\ref{subsec:audit}, a function in one dimension $d$ (and, for \texttt{the bbob-embedded} ones, one intrinsic dimension $d_{\text{int}}$) defines a problem with four instances, one for each of the seeds 0--3. The joint selection (Section~\ref{subsec:selection}) uses the seed-0 instance of each problem. The other three instances are not used by the selection; they show whether the VBS--SBS gap of the chosen problems persists on new instances. We first split the pool into a training half and a test half, so that the selector is assessed on landscapes it has not encountered before. A random split by problem would introduce leakage from training to test, since the same analytical functions appear repeatedly across benchmark suites in slightly modified versions: the 30 noisy BBOB functions are noisy counterparts of eight noiseless BBOB functions, the core CEC functions are shifted versions of canonical landscapes, and each \texttt{bbob-embedded} function wraps a BBOB function. We split according to the underlying \textit{base landscape} instead. Two functions are considered to share a base landscape when they rely on the same formula and differ only through a shift, rotation, conditioning strength, BBOB oscillation/asymmetry transformations, a parameter setting of the same generator, added noise, embedding, or the choice between separable and rotated variants. Overall, the 108 functions are partitioned into 58 base landscapes (Appendix~\ref{app:base-landscapes}), and each base landscape is assigned to one half, giving two halves of 339 problems each. Each base landscape is assigned at random to the training or the test half, with equal probability.

The set of candidate optimizers $\mathcal{O}$ consists of the 60 optimizers listed in Appendix~\ref{app:dataset-optimizers}: 23 distribution-based, 7 population-based, 27 first-order, 1 quasi-Newton, and 2 surrogate-based methods, all run with the fixed hyperparameter settings of Appendix~\ref{app:dataset-optimizers}. As a baseline, a simple random search is used to define the easiest target for each problem through Equation~\eqref{eq:eps-max}. Each candidate is run on every instance following the protocol in Section~\ref{subsec:audit}. The score $u_{p,o}$ of the optimizer $o$ in the problem $p$ is its AUC (Section~\ref{subsec:audit}) on the seed-0 instance. An optimizer that needs more than $0.5$ seconds per iteration for the $25$ realizations, after an allowance of five minutes for start-up and compilation, scores $u_{p,o} = 0$ on that problem, as if it had reached no target.

\subsection{Joint Problem and Portfolio Selection}
\label{subsec:selection}

\noindent For the benchmark to be informative, it should meet three requirements. First, the per-problem oracle of the best portfolio member must clearly outperform the single best solver across all candidates. Second, portfolio members should be similarly competitive on average, so that no member can serve as a default, an optimizer that does well enough on every problem to make selection unnecessary. Third, each chosen problem should make algorithm selection worthwhile: the best portfolio member must outperform a randomly selected member. Problems and portfolio are determined together because they are interdependent: which problems differentiate optimizers depends on the competing optimizers, and which optimizers complement one another depends on which problems remain. Choosing one of the two in advance can only reduce the VBS--SBS gap that joint selection can reach.

Let $S \subseteq \mathcal{O}$ denote a portfolio containing $K$ optimizers, and let a selection vector $\boldsymbol{\chi} \in \{0,1\}^{|\mathcal{P}|}$ choose $N$ problems, where $\chi_p = 1$ indicates that problem $p$ is included. For a given problem $p$, the virtual best solver within the portfolio achieves $v_p$, while the mean score across portfolio members is $m_p$:

\begin{equation}
    v_p = \max_{o \in S} u_{p,o}, \qquad m_p = \frac{1}{K}\sum_{o \in S} u_{p,o}.
    \label{eq:portfolio-scores}
\end{equation}

With $S$ fixed, $v_p$ and $m_p$ are fixed values for each problem, so their averages over the selected set of problems depend linearly on $\boldsymbol{\chi}$. In contrast, the single best solver is defined as the optimizer with the highest average $u$ on the selected problems; this score is obtained by taking the maximum over the optimizer's averages, and the optimizer achieving it can change depending on the chosen subset.

The objective is to quantify the advantage of selecting the best-performing member of $S$ for each problem, compared to relying on the single best solver across all problems:

\begin{equation}
    \Delta(S, \boldsymbol{\chi}) = \frac{1}{N}\sum_{p \in \mathcal{P}} v_p\,\chi_p \;-\; \max_{o \in \mathcal{O}} \frac{1}{N}\sum_{p \in \mathcal{P}} u_{p,o}\,\chi_p.
    \label{eq:delta}
\end{equation}

This is the VBS--SBS gap of Section~\ref{subsec:audit} with one difference: the oracle is limited to the portfolio, while the single best solver still ranges over all 60 candidates. The portfolio is a subset of the candidates, so its oracle can never exceed the oracle of all candidates. $\Delta$ is therefore a conservative measure: it never exceeds the gap that the 60 candidates give on the same problems. We accept this on purpose. If the single best solver were also limited to $S$, a portfolio of weak optimizers would only need to beat one another, and it could look strong even when every member does worse than the strongest candidate outside the portfolio.

With $K$ and $N$ the maximum in Equation~\eqref{eq:delta} is the only nonlinear component. It can be replaced by an auxiliary variable $t$ that must be at least the average score of every candidate on the selected problems. Because the objective subtracts $t$, any optimal solution has $t$ equal to the largest of these averages, which is the score of the single best solver. With this substitution, the joint selection becomes a mixed-integer linear program:

\begin{equation}
\begin{aligned}
\max_{\boldsymbol{\chi},\, t} \;\; & \frac{1}{N}\sum_{p \in \mathcal{P}} v_p\,\chi_p - t \\
\text{s.t.} \;\; & \sum_{p \in \mathcal{P}} \chi_p = N, \\
& \frac{1}{N}\sum_{p \in \mathcal{P}} u_{p,o}\,\chi_p \le t \quad \forall\, o \in \mathcal{O}, \\
& \frac{1}{N}\sum_{p \in \mathcal{P}} v_p\,\chi_p - t \ge \mu, \\
& \frac{1}{N}\sum_{p \in \mathcal{P}} (u_{p,o} - m_p)\,\chi_p \le \beta \quad \forall\, o \in S, \\
& \chi_p = 0 \quad \forall\, p \in \mathcal{P} : v_p - m_p < \gamma.
\end{aligned}
\label{eq:selection}
\end{equation}

The five constraints can be interpreted as follows:

\begin{enumerate}
    \item \emph{Size.} We allow exactly $N$ problems to be chosen.
    \item \emph{Single best solver.} The variable $t \in \mathbb{R}$ is constrained to be at least the average score on the selected problems of each candidate. Since the objective penalizes $t$, any optimal solution has $t$ equal to the maximum of these averages.
    \item \emph{VBS--SBS gap.} Averaged over the selected problems, the virtual best solver of $S$ should outperform the single best solver by at least $\mu$. This matches the first requirement, expressed as a lower bound on $\Delta$, which the program maximizes.
    \item \emph{Balance.} When the performance is averaged over the chosen problems, no optimizer in the portfolio should exceed the portfolio's mean performance by more than $\beta$. This corresponds to the second requirement: no member should be such a default.
    \item \emph{Separation.} A problem can only be chosen when its best portfolio member $v_p$ outperforms the average performance of members $m_p$ by at least $\gamma$. This satisfies the third requirement and filters out problems where the choice of member makes little difference. Since $v_p$ and $m_p$ are determined solely by $S$, the constraint merely sets certain values of $\chi_p$ to zero, so the optimization remains linear.
\end{enumerate}

We set $K=4$ manually to keep the algorithm-selection task interpretable and to keep the portfolio search manageable, and we choose $N=100$ to provide a compact benchmark that can be assessed with relatively modest computational effort. If two optimizers reach comparable targets, an optimizer that is $10^{s}$ times cheaper improves its score by roughly $s/5.4$, since the AUC spans $5.4$ decades of cost. Choosing $\mu=1/6$ means that, averaged over the selected problems, the per-problem best member should be about $10^{5.4/6} \approx 8$ times cheaper than the single best solver. We set the balance and separation thresholds after a search over their values, resulting in $\beta=0.06$ and $\gamma=0.02$.

We solve the joint selection by an exact portfolio search. We list all $\binom{60}{4}=487{,}635$ portfolios and solve the linear relaxation of Equation~\eqref{eq:selection} for each to prove infeasibility or compute an upper bound on $\Delta$. Next, we solve the remaining portfolios to optimality in order of decreasing bound, and stop once the next bound is no greater than the best $\Delta$ obtained, which ensures optimality for the specified $N$. The relaxations and the mixed-integer programs are all solved with HiGHS~\autocite{Huangfu2018}, and $\beta$ and $\mu$ are tightened by $10^{-5}$ so that the rounded solution satisfies Equation~\eqref{eq:selection} exactly.

We solve Equation~\eqref{eq:selection} with $\mathcal{P}$ set to the training half to determine the optimizer portfolio and the training set. Keeping the resulting optimizer portfolio fixed, we then choose the test set from the other half, at the same size $N = 100$. The test set is held out in its functions, since the two halves share no base landscape, but like the training set it is chosen on its own performance data. A selector scored on it is therefore scored on problems where the choice among the members matters, not on a random sample of the test half. Seeds 1--3 were run for every problem in the pool, and for the chosen problems we use them to check that the VBS--SBS gap persists beyond the instance on which the problems were chosen. The supplementary material describes every function of the training and test sets, with the ECDFs of the four portfolio members on each of their problems.
\section{Benchmark}
\label{sec:benchmark}

\noindent This section presents the training and test sets obtained through joint selection.

\begin{table}[!t]
\caption{Training and test sets for the portfolio (AUC). For each split half, we report results on the full half and on the chosen set, both on the seed-0 instances that the joint selection used and, aggregated, on seeds 1–3 of the same problems. VBS is the per-problem best member; SBS is the single best candidate (of all 60 optimizers) by mean performance. $\Delta$ = VBS $-$ SBS. Sep. is the fraction of problems that pass the separation constraint of Equation~\eqref{eq:selection}: the best member exceeds the members' mean by at least $\gamma = 0.02$. Wins is the fraction of problems where each member is best; a tie goes to the member listed first, and the chosen sets have none.}
\label{tab:sets}
\centering
\footnotesize
\setlength{\tabcolsep}{1.5pt}
\begin{tabular*}{\textwidth}{@{\extracolsep{\fill}} l r c l c c c c c c c c c c c}
\toprule
 & & & \multicolumn{2}{c}{\textbf{SBS}} & & & \multicolumn{4}{c}{\textbf{Mean $u$}} & \multicolumn{4}{c}{\textbf{Wins}} \\
\cmidrule(lr){4-5}\cmidrule(lr){8-11}\cmidrule(lr){12-15}
\textbf{Problems} & \textbf{$N$} & \textbf{VBS} & \textbf{Name} & \textbf{AUC} & \textbf{$\Delta$} & \textbf{Sep.} & \begin{tabular}[b]{@{}c@{}}\textbf{CR-FM-}\\\textbf{NES}\end{tabular} & \begin{tabular}[b]{@{}c@{}}\textbf{MR15-}\\\textbf{GA}\end{tabular} & \begin{tabular}[b]{@{}c@{}}\textbf{}\\\textbf{Rprop}\end{tabular} & \begin{tabular}[b]{@{}c@{}}\textbf{}\\\textbf{L-BFGS}\end{tabular} & \begin{tabular}[b]{@{}c@{}}\textbf{CR-FM-}\\\textbf{NES}\end{tabular} & \begin{tabular}[b]{@{}c@{}}\textbf{MR15-}\\\textbf{GA}\end{tabular} & \begin{tabular}[b]{@{}c@{}}\textbf{}\\\textbf{Rprop}\end{tabular} & \begin{tabular}[b]{@{}c@{}}\textbf{}\\\textbf{L-BFGS}\end{tabular} \\
\midrule
Training half & 339 & 0.433 & L-BFGS & 0.360 & 0.074 & 88\% & 0.249 & 0.245 & 0.334 & 0.360 & 30\% & 12\% & 13\% & 45\% \\
Training set & 100 & 0.532 & Rprop & 0.342 & 0.190 & 100\% & 0.244 & 0.278 & 0.342 & 0.342 & 19\% & 23\% & 24\% & 34\% \\
\quad seeds 1--3 & 300 & 0.525 & L-BFGS & 0.359 & 0.165 & 100\% & 0.245 & 0.277 & 0.346 & 0.359 & 18\% & 22\% & 23\% & 37\% \\
\midrule
Test half & 339 & 0.418 & L-BFGS & 0.318 & 0.100 & 89\% & 0.230 & 0.197 & 0.261 & 0.318 & 35\% & 10\% & 16\% & 39\% \\
Test set & 100 & 0.539 & L-BFGS & 0.291 & 0.248 & 100\% & 0.286 & 0.247 & 0.291 & 0.291 & 33\% & 16\% & 28\% & 23\% \\
\quad seeds 1--3 & 300 & 0.542 & Rprop & 0.301 & 0.241 & 100\% & 0.290 & 0.250 & 0.301 & 0.293 & 32\% & 17\% & 28\% & 23\% \\
\bottomrule
\end{tabular*}
\end{table}


\begin{figure*}[!t]
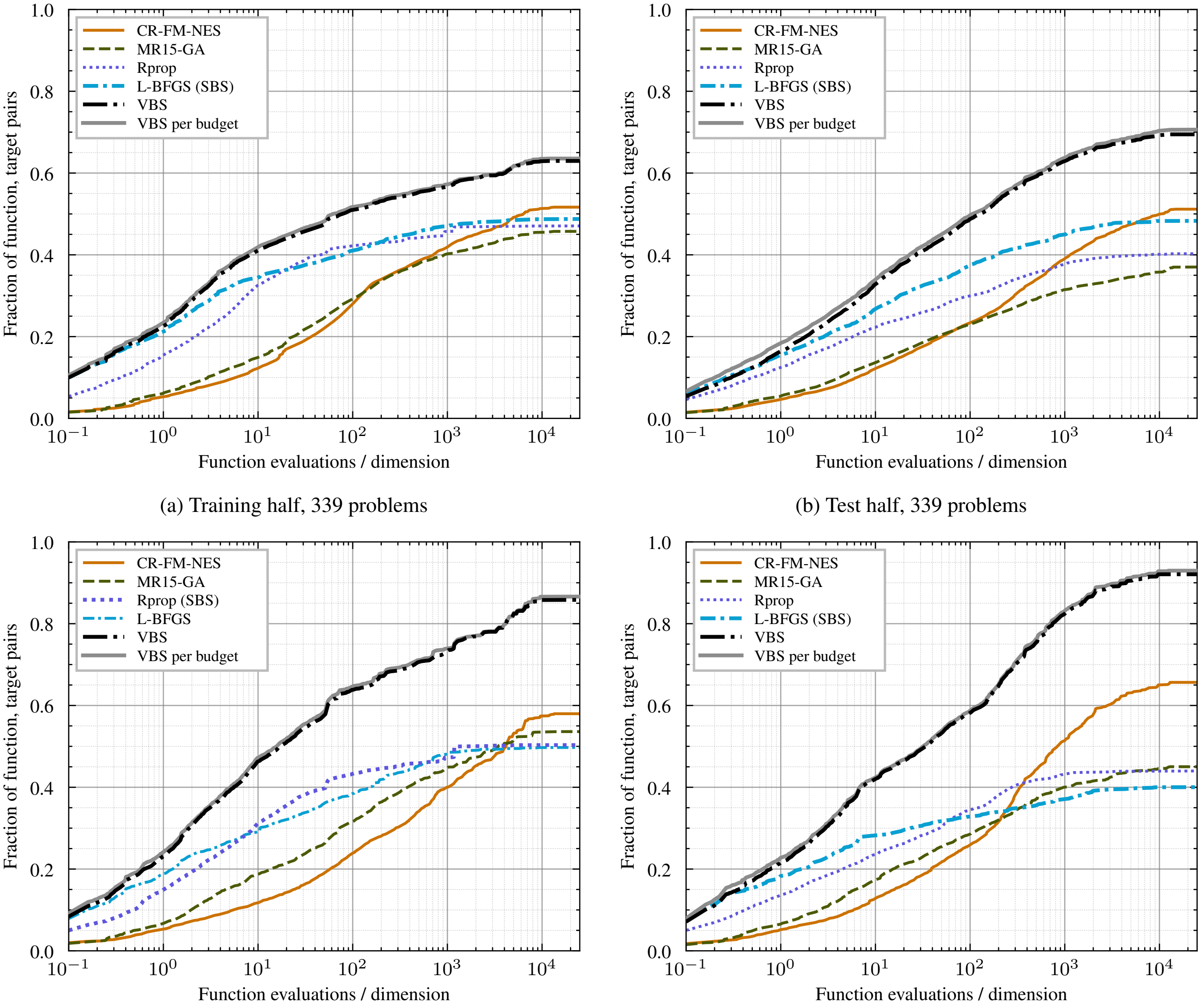

  \centering
  \noindent
  \parbox[t]{3.539946in}{%
    \input{media/rtd_sets_train_half.pgf}\par
    \vspace{2pt}%
    {\centering\footnotesize (a) Training half, 339 problems\par}%
  }%
\hfill
  \parbox[t]{3.539946in}{%
    \input{media/rtd_sets_test_half.pgf}\par
    \vspace{2pt}%
    {\centering\footnotesize (b) Test half, 339 problems\par}%
  }%
\par
  \medskip
  \noindent
  \parbox[t]{3.539946in}{%
    \input{media/rtd_sets_train.pgf}\par
    \vspace{2pt}%
    {\centering\footnotesize (c) Training set, 100 problems\par}%
  }%
\hfill
  \parbox[t]{3.539946in}{%
    \input{media/rtd_sets_test.pgf}\par
    \vspace{2pt}%
    {\centering\footnotesize (d) Test set, 100 problems\par}%
  }%
\par
  \caption{Empirical cumulative distribution functions for the four portfolio members on (a) the training half and (b) the test half, as well as on (c) the training set and (d) the test set chosen from these halves. The plots also report the portfolio VBS and $\mathrm{VBS}_{\mathrm{budget}}$. The member with the highest mean AUC is drawn thicker and marked as SBS in each legend; unlike the SBS of Table~\ref{tab:sets}, it ranges over the four members only.}
  \label{fig:rtd_sets}
\end{figure*}

\begin{table}[!t]
\caption{Problems per suite in the training and test sets. Counts are seed-0 problems, not instances: each half holds the problems of its base landscapes, and each set is chosen from its half by the joint selection.}
\label{tab:contributions}
\centering
\setlength{\tabcolsep}{4pt}
\begin{tabularx}{\columnwidth}{l C C C C C}
\toprule
 & & \multicolumn{2}{c}{\textbf{Training}} & \multicolumn{2}{c}{\textbf{Test}} \\
\cmidrule(lr){3-4}\cmidrule(lr){5-6}
\textbf{Suite} & \textbf{Pool} & \textbf{Half} & \textbf{Set} & \textbf{Half} & \textbf{Set} \\
\midrule
\texttt{bbob} & 144 & 72 & 20 & 72 & 16 \\
\texttt{bbob-embedded} & 192 & 96 & 44 & 96 & 38 \\
\texttt{bbob-noisy} & 180 & 90 & 28 & 90 & 32 \\
\texttt{cec2005} & 75 & 39 & 5 & 36 & 5 \\
\texttt{cec2017} & 87 & 42 & 3 & 45 & 9 \\
\midrule
\textbf{Total} & \textbf{678} & \textbf{339} & \textbf{100} & \textbf{339} & \textbf{100} \\
\bottomrule
\end{tabularx}
\end{table}

In the training half, joint selection chooses one optimizer from four different families: 

\begin{itemize}
    \item \textbf{L-BFGS}: a quasi-Newton method with a limited-memory inverse-Hessian approximation and line search along the resulting direction~\autocite{Liu1989}.
    \item \textbf{Rprop}: a first-order method that ignores gradient magnitude and adapts per-coordinate step sizes from the sign of successive gradients~\autocite{Riedmiller1993}.
    \item \textbf{CR-FM-NES}: a natural evolution strategy for high-dimensional problems that samples mirrored pairs around an adaptive mean with a rank-one covariance factor~\autocite{Nomura2022}.
    \item \textbf{MR15-GA}: a genetic algorithm with mutation rate adapted by the one-fifth success rule~\autocite{Rechenberg1989}.
\end{itemize}

Table~\ref{tab:sets} gives an overview of both the training and testing sets, while the supplementary material describes each function and reports the ECDFs of the four members on each individual problem.

Figure~\ref{fig:rtd_sets} shows the ECDFs of the four portfolio members for each full half and its selected subset, together with the portfolio's two oracle references. Relative to the full halves, $\Delta$ rises from $0.074$ to $0.190$ on the selected training set and from $0.100$ to $0.248$ on the selected test set. Most of this gain comes from the VBS, whose AUC increases from $0.433$ to $0.532$ in training and from $0.418$ to $0.539$ in testing. Joint selection favors problems on which one member reaches most targets, and the others fall short. At the end of the cost axis, the VBS reaches fractions of $0.86$ and $0.92$ in the selected sets, compared to $0.63$ and $0.70$ in the corresponding full halves. In contrast, the SBS AUC drops slightly, from $0.360$ to $0.342$ for training and from $0.318$ to $0.291$ for testing. In both selected sets, the mean AUCs of Rprop and L-BFGS differ by no more than $3 \cdot 10^{-4}$, with Rprop serving as the SBS on the training set and L-BFGS on the test set. Joint selection excludes 239 problems from each half; of these, L-BFGS or CR-FM-NES performs best on 201 training problems and 193 test problems. Only $12\%$ of problems in the training half and $11\%$ in the test half fail the separation constraint. Thus, most excluded problems still differentiate the members: their exclusion reflects the objective and the balance constraint rather than similar performance across members.

The test set measures how well the portfolio generalizes to unseen base landscapes. The gap does not narrow on landscapes that were not used to select the portfolio: $\Delta$ is $0.248$ on the test set, compared with $0.190$ on the training set. The results for seeds 1--3 in Table~\ref{tab:sets} show that the VBS--SBS gap persists across other instances of the selected problems.

When evaluation cost is taken into account, the leading optimizer changes as optimization progresses. L-BFGS performs best up to approximately $10^{1}$ evaluations per dimension on the training set and $6 \cdot 10^{1}$ on the test set. Rprop then generally leads through about $3 \cdot 10^{3}$ evaluations per dimension on the training set and $4 \cdot 10^{2}$ on the test set. On the training set, L-BFGS briefly regains the lead near $10^{3}$, and MR15-GA briefly leads near $4 \cdot 10^{3}$. At higher budgets, CR-FM-NES performs best. The $\mathrm{VBS}_{\mathrm{budget}}$ is only slightly above the VBS. Knowledge of the budget adds $0.007$ to the AUC on the training set and $0.008$ on the test set, which is small compared with $\Delta$ values of $0.190$ and $0.248$. The changes of leader above describe the average over all problems, but both oracles choose a member per problem. The AUC rewards an optimizer that does well over the whole cost axis, and on most problems the member with the largest AUC also leads for most of the axis. A member that leads the portfolio only in one part of the run therefore adds little to the $\mathrm{VBS}_{\mathrm{budget}}$.
\section{Conclusion}
\label{sec:conclusion}

\noindent We provide training and test sets for algorithm selection in continuous optimization, along with an optimizer portfolio. A benchmark evaluation under a unified protocol exposed three issues, which we address in turn. We discard problems where solvers perform equivalently so that on each remaining problem the best optimizer clearly outperforms the average. We also restrict how much any one optimizer can dominate in average performance while the single best solver is still drawn from all candidates, so that a selector cannot approach the oracle by choosing a fixed default. Finally, we add higher-dimensional problems whose landscapes are effectively low-rank, a structure absent from existing suites. The release includes performance data and the fixed split into training and test sets. We encourage researchers to benchmark their algorithm selection methods on this benchmark and report the results.

With a portfolio of four optimizers, the best member for a given problem stays the same on most problems as the cost increases. This is also why the $\mathrm{VBS}_{\mathrm{budget}}$ is only slightly above the VBS (Section~\ref{sec:benchmark}). These sets therefore reward knowledge of the problem much more than knowledge of the available budget. A specialized set of benchmark functions, where different optimizers surpass each other on the same problem at different budgets, would give dynamic algorithm selection more to exploit. The joint selection method is not specific to this setting: given a table of per-problem results for a new portfolio, a new suite, or an alternative cost metric, it identifies the problems and portfolio for which algorithm selection is worth assessing.

\section*{Acknowledgments}

\noindent This work is supported by the TU Delft AI Labs \& Talent Programme. The first author acknowledges the use of a large language model (Claude) to edit the text of this manuscript after a complete draft was written.

\appendix
\makeatletter
\let\@seccntformat\ds@appendixseccntformat
\makeatother

\section{Candidate Optimizers}
\label{app:dataset-optimizers}

\noindent Table~\ref{tab:candidates} presents the 60 candidates described in Section~\ref{sec:construction}. The distribution- and population-based methods are implemented using \texttt{evosax}~\autocite{Lange2022}, while the gradient-based optimizers are implementations of \texttt{optax}~\autocite{Deepmind2020}. The two surrogate-based methods are provided through the accompanying \texttt{l2co-optimizers} package. Random search serves as a baseline but it is not included as a candidate itself; it draws samples uniformly from the unit box.

Every candidate runs with the hyperparameters its original authors intended, as provided by its implementation, and no setting is tuned per candidate or per problem. The one change is in the length parameters of each optimizer, which are only scaled so that they cover the box $[0,1]^{d}$. These include the distribution widths, such as the initial step size or the mutation strength, following the CMA-ES setup of COCO~\autocite{Hansen2009}, and per-step lengths, such as the learning rate of methods with a normalized step size. The supplementary material lists every hyperparameter of every candidate with its value and the library that implements it.

For each realization, the initial point $\boldsymbol{x}^0$ is sampled uniformly from $[0,1]^{d}$. Distribution-based methods use the initial point $\boldsymbol{x}^0$ as the mean of their sampling distribution and draw the first population around it. In contrast, population-based methods (TuRBO and RBF) start with $\lambda$ points sampled uniformly from the box. For noisy functions, the noise-free objective reported for L-BFGS includes only accepted iterates, not line-search trial points.

\begin{table}[!t]
\caption{The 60 candidate optimizers, by family.}
\label{tab:candidates}
\centering
\begin{tabularx}{\columnwidth}{l c L}
\toprule
\textbf{Family} & \textbf{Count} & \textbf{Optimizers} \\
\midrule
Distribution-based & 23 & ARS, ASEBO, CMA-ES, CR-FM-NES, Discovered ES, ESMC, GLD, Guided ES, Hill climbing, iAMaLGaM (full), iAMaLGaM (univariate), LM-MA-ES, MA-ES, NRES, OpenAI-ES, PES, PGPE, Rm-ES, Sep-CMA-ES, Simulated annealing, Simple ES, SNES, xNES \\
\addlinespace
Population-based   & 7  & DE, Diffusion evolution, GESMR-GA, MR15-GA, PSO, SAMR-GA, Simple GA \\
\addlinespace
First-order        & 27 & AdaBelief, Adadelta, Adafactor, AdaGrad, Adam, Adamax, AdamaxW, AdamW, Adan, AMSGrad, Fromage, GD\footnotemark, LAMB, LARS, Lion, NAdam, NAdamW, Noisy SGD, NovoGrad, Optimistic Adam, Optimistic GD, RAdam, RMSProp, Rprop, signSGD, SM3, Yogi \\
\addlinespace
Quasi-Newton       & 1  & L-BFGS \\
\addlinespace
Surrogate-based    & 2  & RBF trust region, TuRBO \\
\midrule
\textbf{Total}     & \textbf{60} & \\
\bottomrule
\end{tabularx}
\end{table}
\footnotetext{Gradient descent (GD) is implemented with \texttt{optax.sgd}. Because the benchmark problems provide exact gradients, we omit the term ``stochastic'' from the method name.}

\section{Suite Implementations}
\label{app:implementations}

\noindent The noiseless BBOB functions agree with the reference implementation of COCO~\autocite{Hansen2016} to a relative $1.3 \cdot 10^{-10}$ at worst. The instances of both the BBOB and CEC suites are drawn from the same distribution as COCO's, but by a seeded generator, so seeds 0--3 are not official instance numbers.

In the CEC2005 benchmark suite, the rounding operation within the composite functions F23--F25 is replaced with a smooth approximation, enabling the use of automatic differentiation. The supplementary material lists, in a table, all functions whose implementation differs from the official definitions~\autocite{Suganthan2005}. Apart from the smoothed rounding, the instance parameters (shifts, rotations and auxiliary matrices) and the optimal values of all functions are generated by the implementation instead of taken from the official data files and biases, and F17 uses random rotations for its rotated components. One of these differences conflicts with the base-landscape rule in Section~\ref{sec:construction}: that rule regards rounding as an essential characteristic because it introduces plateau regions with zero gradient, whereas F23--F25 remove this effect by smoothing the rounding. The split remains unchanged, since each composite function constitutes its own base landscape. The noisy functions F4, F17, F24, and F25 are evaluated using their noise-free outputs, consistent with how all noisy functions in the pool are scored.

\section{Base Landscapes}
\label{app:base-landscapes}

\noindent Table~\ref{tab:base-landscapes} assigns every function of the pool to its base landscape, by the rule of Section~\ref{sec:construction}. Four calls at the edge of that rule decide some groups. The sphere and the ellipsoid stay apart, because the rule admits a change in condition number but not ill-conditioning introduced where there was none. The discus, bent cigar and sharp ridge each form their own group, with eigenvalue shapes different from the ellipsoid's. Rounded variants, the step ellipsoid and the non-continuous Rastrigin of CEC~2017, stay apart from their smooth counterparts, since rounding creates plateaus with a zero gradient. The Büche-Rastrigin function joins Rastrigin, being the Rastrigin formula on a skewed and oscillated input, whereas the Lunacek bi-Rastrigin function, with its two funnels, does not. Each CEC hybrid or composition function forms its own group, including the CEC~2017 compositions F29 and F30 that are built from hybrids F15--F19.

\begin{table}[!t]
\caption{The 58 base landscapes of the 108 functions in the pool. Functions are listed by their COCO number (BBOB, BBOB-noisy) or CEC number; embedded functions join their BBOB function.}
\label{tab:base-landscapes}
\centering
\footnotesize
\setlength{\tabcolsep}{3pt}
\begin{tabularx}{\columnwidth}{L l L l l r}
\toprule
\textbf{Base landscape} & \textbf{BBOB} & \textbf{BBOB-noisy} & \textbf{CEC~2005} & \textbf{CEC~2017} & \textbf{Instances} \\
\midrule
Sphere & f1 & f101--f103, f107--f109 & F1 &  & 212 \\
Ellipsoid & f2, f10 & f116--f118 & F3 &  & 196 \\
Discus & f11 &  &  &  & 56 \\
Bent cigar & f12 &  &  & F1 & 68 \\
Sharp ridge & f13 &  &  &  & 56 \\
Different powers & f14 & f119--f121 &  &  & 128 \\
Step ellipsoid & f7 & f113--f115 &  &  & 128 \\
Linear slope & f5 &  &  &  & 56 \\
Attractive sector & f6 &  &  &  & 56 \\
Rosenbrock & f8--f9 & f104--f106, f110--f112 & F6 & F4 & 280 \\
Rastrigin & f3--f4, f15 &  & F9--F10 & F5 & 204 \\
Lunacek bi-Rastrigin & f24 &  &  & F7 & 68 \\
Weierstrass & f16 &  & F11 &  & 68 \\
Schaffer F7 & f17--f18 & f122--f124 &  & F6 & 196 \\
Griewank-Rosenbrock (F8F2) & f19 & f125--f127 & F13 &  & 140 \\
Schwefel $x\sin\sqrt{|x|}$ & f20 &  &  & F10 & 68 \\
Gallagher peaks & f21--f22 & f128--f130 &  &  & 184 \\
Katsuura & f23 &  &  &  & 56 \\
Schwefel 1.2 &  &  & F2, F4 &  & 24 \\
Schwefel 2.6 &  &  & F5 &  & 12 \\
Schwefel 2.13 &  &  & F12 &  & 12 \\
Griewank &  &  & F7 &  & 12 \\
Ackley &  &  & F8 &  & 12 \\
Expanded Schaffer F6 &  &  & F14 &  & 12 \\
Zakharov &  &  &  & F3 & 12 \\
Non-continuous Rastrigin &  &  &  & F8 & 12 \\
Levy &  &  &  & F9 & 12 \\
\addlinespace
Each hybrid or composition & & & F15--F25 & F11--F30 & 12 each \\
\bottomrule
\end{tabularx}
\end{table}

\noindent The supplementary material describes every analytical function of the pool and gives further detail, problem by problem, on the selected training and test sets.

\section{Empirical Cumulative Distribution Function per Suite}
\label{app:suite-rtds}

\begin{figure*}[!t]
  \centering
  \begingroup
    \catcode`\_=12
    \input{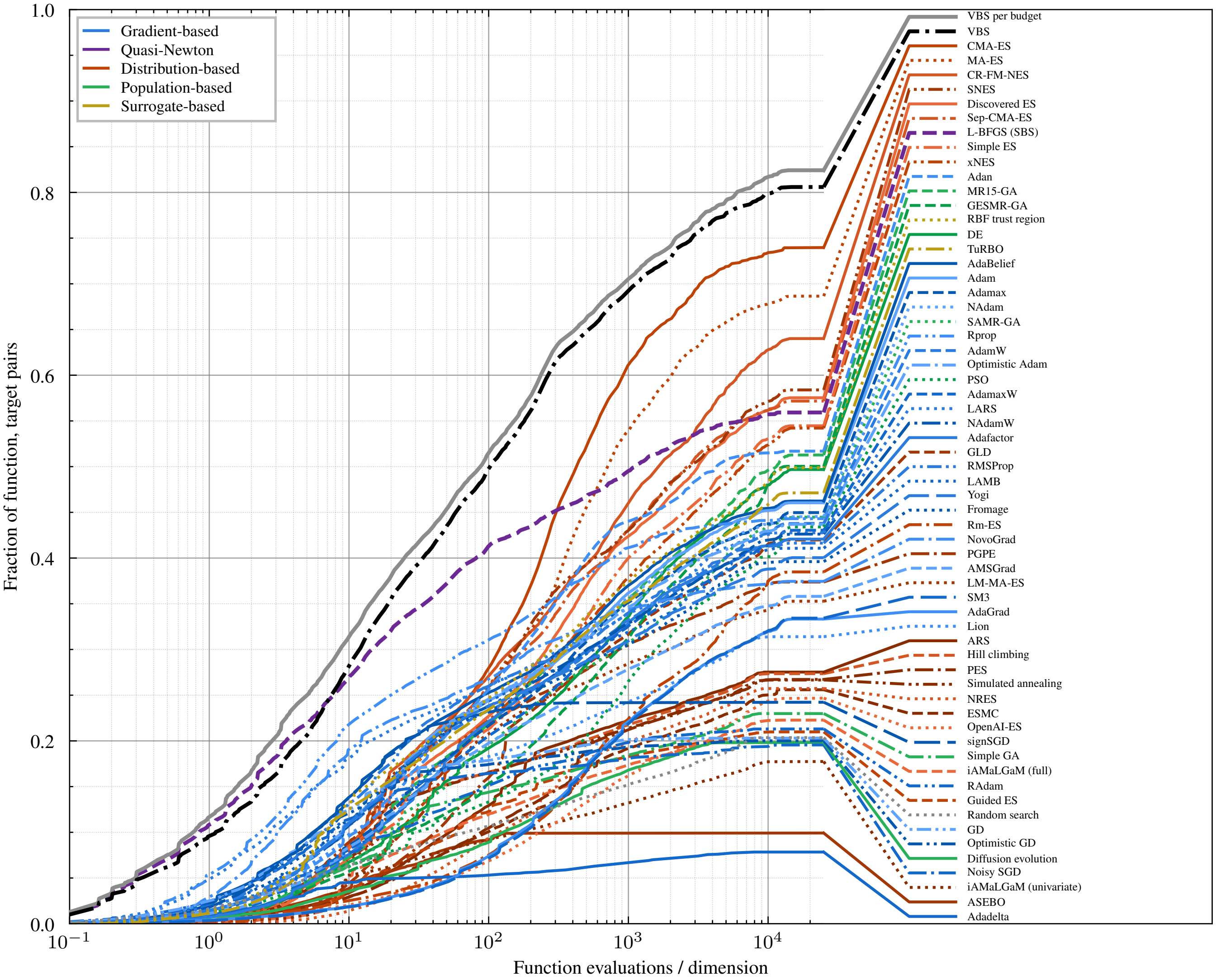}
  \endgroup
  \caption{Empirical cumulative distribution function of the 60 candidates and random search on the \texttt{bbob} suite, with the VBS and the $\mathrm{VBS}_{\mathrm{budget}}$. The SBS is drawn thicker and marked in its label.}
  \label{fig:rtd_bbob}
\end{figure*}

\noindent Figures~\ref{fig:rtd_bbob}--\ref{fig:rtd_cec2017} show the empirical cumulative distribution function of all 60 candidates and random search on each suite profiled in Section~\ref{subsec:audit}, with the VBS and the SBS of Table~\ref{tab:audit} and the $\mathrm{VBS}_{\mathrm{budget}}$; the SBS is drawn thicker and highlighted on its label. Section~\ref{subsec:audit} draws its conclusions from Table~\ref{tab:audit} and Figure~\ref{fig:rtd_best}..

%
%

\begin{figure*}[!t]
  \centering
  \begingroup
    \catcode`\_=12
    \input{media/rtd_bbob_noisy.pgf}
  \endgroup
  \caption{Empirical cumulative distribution function of the 60 candidates and random search on the \texttt{bbob-noisy} suite, with the VBS and the $\mathrm{VBS}_{\mathrm{budget}}$. The SBS is drawn thicker and marked in its label.}
  \label{fig:rtd_bbob_noisy}
\end{figure*}


\begin{figure*}[!t]
  \centering
  \begingroup
    \catcode`\_=12
    \input{media/rtd_cec2005.pgf}
  \endgroup
  \caption{Empirical cumulative distribution function of the 60 candidates and random search on the \texttt{cec2005} suite, with the VBS and the $\mathrm{VBS}_{\mathrm{budget}}$. The SBS is drawn thicker and marked in its label.}
  \label{fig:rtd_cec2005}
\end{figure*}


\begin{figure*}[!t]
  \centering
  \begingroup
    \catcode`\_=12
    \input{media/rtd_cec2017.pgf}
  \endgroup
  \caption{Empirical cumulative distribution function of the 60 candidates and random search on the \texttt{cec2017} suite, with the VBS and the $\mathrm{VBS}_{\mathrm{budget}}$. The SBS is drawn thicker and marked in its label.}
  \label{fig:rtd_cec2017}
\end{figure*}

\clearpage

\printbibliography

\end{document}


\maketitle




\section{Candidate Optimizer Hyperparameters}
\label{sec:hyperparameters}

\noindent This section lists every hyperparameter of the 60 candidate optimizers of Appendix~\ref{M-app:dataset-optimizers} of the main paper, with the value used. Every candidate uses the hyperparameters its original authors intended, as provided by its implementation, and no setting is tuned per candidate or per suite. The one change is to the length parameters of each family, which are scaled so that they cover the box $[0,1]^d$: distribution widths, such as the initial step size or the mutation strength, are $0.2$ of the box width, and per-step lengths, such as the learning rate of a method with a normalized step, are $10^{-2}$.

The exceptions follow from the same rule. GD, Noisy SGD and Optimistic GD, whose step is the gradient itself scaled by the learning rate, take $10^{-3}$. LARS takes a learning rate of $10$, which its trust coefficient of $10^{-3}$ brings to a step of $10^{-2}$ times the norm of $\boldsymbol{x}$. Adafactor takes the relative step $\min(10^{-2}, 1/\sqrt{t})$, and Adadelta has no learning rate, its step being set by its running averages alone.

Table~\ref{tab:hyper-symbols} defines the symbols, each with one meaning across all candidates. Table~\ref{tab:hyper} and its continuations give, family by family, the library that implements each candidate and the value of each of its hyperparameters.

\begin{table}[!tp]
\caption{The symbols of Tables~\ref{tab:hyper} to~\ref{tab:hyper-3}: the shared notation first, then the rest by the family that uses them first. Each has one meaning across all 60 candidates; where the papers of two methods use one symbol for different parameters, a subscript names the method.}
\label{tab:hyper-symbols}
\centering
\footnotesize
\begin{tabularx}{\textwidth}{@{}lL@{\hspace{1.5em}}lL@{}}
\toprule
\textbf{Symbol} & \textbf{Parameter} & \textbf{Symbol} & \textbf{Parameter} \\
\midrule
$d$ & dimension & $m$ & number of evolution paths \\
$t$ & iteration & $c_{d,j}$ & decay rate of path $j$ \\
$i$ & rank of a sample, best first & $c_{c,j}$ & learning rate of path $j$ \\
$j$ & index of an evolution path & $T$ & unroll length (PES, NRES) \\
$f$ & objective value & $K$ & truncation length \\
$\lambda$ & points evaluated per iteration (population or batch size) & $q^*$ & target success rate \\
$\mu$ & selected points (parents or elites) & $T_{\mathrm{Rm}}$ & least generations between stored paths (Rm-ES) \\
$\sigma_0$ & initial step size (sampling standard deviation) & $T_0$ & initial temperature \\
$\sigma$ & step size (sampling standard deviation), constant & $T_{\min}$ & final temperature \\
$\sigma_{\max}$ & largest step size & $k_{\mathrm{B}}$ & Boltzmann constant \\
$\sigma_{\min}$ & smallest step size & $F$ & differential weight \\
$w_i$ & weight of the $i$-th ranked sample in the update & $\mathit{CR}$ & crossover rate \\
$\eta$ & learning rate & $T_{\mathrm{diff}}$ & diffusion steps \\
$\beta_1$ & first-moment decay & $\alpha_t$ & noise schedule of the diffusion \\
$\beta_2$ & second-moment decay & $\sigma_m$ & mutation scale of the diffusion \\
$\epsilon$ & stability constant & $T_f$ & fitness temperature \\
$\epsilon_{\mathrm{root}}$ & stability constant inside the root & $w_{\mathrm{PSO}}$ & inertia weight \\
$b$ & top directions used in the update (ARS) & $c_{1,\mathrm{PSO}}$ & cognitive coefficient \\
$k$ & dimension of the gradient subspace & $c_{2,\mathrm{PSO}}$ & social coefficient \\
$\gamma_{\mathrm{ASEBO}}$ & decay of the gradient memory (ASEBO) & $\rho$ & decay of the squared-gradient average \\
$c_\sigma$ & cumulation rate of the step-size control & $\rho_t$ & relative step size \\
$d_\sigma$ & damping of the step-size control & $c$ & exponent of the second-moment decay schedule (Adafactor) \\
$c_c$ & cumulation rate of the evolution path & $d_{\mathrm{clip}}$ & update clipping threshold \\
$c_1$ & rank-one covariance learning rate & $\epsilon_1$ & regularization constant of the second moment \\
$c_\mu$ & rank-$\mu$ covariance learning rate & $\beta_{2,\mathrm{Adan}}$ & gradient-difference decay \\
$c_m$ & mean learning rate & $\beta_3$ & second-moment decay (Adan) \\
$\eta_m$ & mean learning rate of the natural-gradient update (CR-FM-NES) & $\beta_{1,\mathrm{Lion}}$ & interpolation between momentum and gradient \\
$\eta_{\mathrm{move}}$ & step-size learning rate while the mean moves & $\beta_{2,\mathrm{Lion}}$ & momentum decay \\
$\eta_{\mathrm{stag}}$ & step-size learning rate while the search stagnates & $\gamma$ & decay exponent of the gradient noise (Noisy SGD) \\
$\eta_{\mathrm{conv}}$ & step-size learning rate while the search converges & $\alpha$ & weight of the current gradient (Optimistic GD) \\
$\eta_B$ & shape learning rate & $\beta$ & weight of the previous gradient (Optimistic GD) \\
$\alpha_{\mathrm{dist}}$ & path-length threshold that selects the step-size learning rate & $\Delta_0$ & initial per-coordinate step (Rprop) \\
$\tau$ & temperature of the rank weights (Discovered ES) & $\Delta_{\min}$ & smallest per-coordinate step \\
$\eta_\sigma$ & step-size learning rate & $\Delta_{\max}$ & largest per-coordinate step \\
$R$ & largest search radius (GLD) & $\eta^-$ & step decrease factor \\
$r$ & smallest search radius (GLD) & $\eta^+$ & step increase factor \\
$\alpha_{\mathrm{GES}}$ & weight of the full space against the subspace (Guided ES) & $c_{1,\mathrm{Wolfe}}$ & sufficient-decrease constant of the line search \\
$\beta_{\mathrm{GES}}$ & scale of the gradient estimate (Guided ES) & $c_{2,\mathrm{Wolfe}}$ & curvature constant of the line search \\
$\eta_\Sigma$ & covariance learning rate (iAMaLGaM) & $\Delta_{0,\mathrm{RBF}}$ & initial trust-region radius \\
$\eta_{\mathrm{shift}}$ & mean-shift learning rate & $\Delta_{\min,\mathrm{RBF}}$ & smallest trust-region radius, at which it restarts \\
$\eta^{\mathrm{INC}}$ & variance increase factor & $\Delta_{\max,\mathrm{RBF}}$ & largest trust-region radius \\
$\eta^{\mathrm{DEC}}$ & variance decrease factor & $L_0$ & initial trust-region side length (TuRBO) \\
$\mathrm{NIS}^{\mathrm{MAX}}$ & generations without improvement allowed & $L_{\min}$ & smallest side length, at which it restarts \\
$\delta^{\mathrm{AMS}}$ & anticipated-mean-shift scale & $L_{\max}$ & largest side length \\
$\theta^{\mathrm{SDR}}$ & standard-deviation ratio threshold & $\tau_{\mathrm{succ}}$ & consecutive successes before the trust region expands \\
$c^{\mathrm{Mult}}_0$ & initial variance multiplier & $\tau_{\mathrm{fail}}$ & consecutive failures before the trust region shrinks \\
\bottomrule
\end{tabularx}
\end{table}
\begin{table}[!tp]
\caption{The 60 candidate optimizers by family, the library that implements each, and every hyperparameter of each with the value used (continued in Tables~\ref{tab:hyper-2} to~\ref{tab:hyper-3}). Symbols are defined in Table~\ref{tab:hyper-symbols}. Lengths are in units of the box width, the search space being $[0,1]^d$. No setting was tuned per candidate or suite.}
\label{tab:hyper}
\centering
\footnotesize
\begin{tabularx}{\textwidth}{@{}>{\raggedright\arraybackslash}p{2.4cm}>{\raggedright\arraybackslash}p{1.75cm}L@{}}
\toprule
\textbf{Optimizer} & \textbf{Library} & \textbf{Hyperparameters} \\
\midrule
\multicolumn{3}{@{}l}{\textit{Distribution-based} (23)} \\
ARS & \texttt{evosax} & $\lambda = \lfloor 4 + 3 \ln d \rfloor$, rounded up to even; $b = \max(1, \lfloor \lambda / 4 \rfloor)$; $\sigma = 0.2$; inner optimizer = Adam, $\eta = 10^{-2}$, $\beta_1 = 0.9$, $\beta_2 = 0.999$, $\epsilon = 10^{-8}$; fitness shaping = none \\
ASEBO & \texttt{evosax} & $\lambda = \lfloor 4 + 3 \ln d \rfloor$, rounded up to even; $\sigma = 0.2$; $k = 1$; $\gamma_{\mathrm{ASEBO}} = 0.99$; inner optimizer = Adam, $\eta = 10^{-2}$, $\beta_1 = 0.9$, $\beta_2 = 0.999$, $\epsilon = 10^{-8}$; fitness shaping = none \\
CMA-ES & \texttt{evosax} & $\lambda = \lfloor 4 + 3 \ln d \rfloor$; $\mu = \lfloor \lambda / 2 \rfloor$; $\sigma_0 = 0.2$; negative (active) weights = yes; $w_i$, $c_\sigma$, $d_\sigma$, $c_c$, $c_1$, $c_\mu$ = as in~\autocite[Eqs.~(48)--(58)]{Hansen2016b}; $c_m = 1$; $\sigma_{\max} = 10^{8}$; $\sigma_{\min} = 0$ \\
CR-FM-NES & \texttt{evosax} & $\lambda = \lfloor 4 + 3 \ln d \rfloor$, rounded up to even; $\sigma_0 = 0.2$; $\eta_m = 1$; $\eta_{\mathrm{move}} = 1$; $w_i$, $c_\sigma$, $c_c$, $c_1$, $\eta_{\mathrm{stag}}$, $\eta_{\mathrm{conv}}$, $\eta_B$, $\alpha_{\mathrm{dist}}$ = as in~\autocite{Nomura2022} \\
Discovered ES & \texttt{evosax} & $\lambda = \lfloor 4 + 3 \ln d \rfloor$; $\sigma_0 = 0.2$; $\tau = 12.5$; $\eta_\sigma = 0.1$; inner optimizer = GD, $\eta = 1$, no momentum \\
ESMC & \texttt{evosax} & $\lambda = \lfloor 4 + 3 \ln d \rfloor$, rounded up to even; $\sigma = 0.2$; inner optimizer = Adam, $\eta = 10^{-2} \cdot 0.98^{t/10}$, $\beta_1 = 0.9$, $\beta_2 = 0.999$, $\epsilon = 10^{-8}$; fitness shaping = none \\
GLD & \texttt{evosax} & $\lambda = \lfloor 4 + 3 \ln d \rfloor$; $R = 0.2$; $r = 10^{-3}$; radius half-life in samples = $1$; fitness shaping = none \\
Guided ES & \texttt{evosax} & $\lambda = \lfloor 4 + 3 \ln d \rfloor$, rounded up to even; $\sigma = 0.2$; $k = 1$; $\alpha_{\mathrm{GES}} = 0.5$; $\beta_{\mathrm{GES}} = 1$; inner optimizer = GD, $\eta = 10^{-3}$, no momentum; fitness shaping = none \\
Hill climbing & \texttt{evosax} & $\lambda = \lfloor 4 + 3 \ln d \rfloor$; $\sigma = 0.2$; fitness shaping = none \\
iAMaLGaM (full) & \texttt{evosax} & $\lambda = \lfloor 4 + 3 \ln d \rfloor$; $\mu = \lfloor \lambda / 2 \rfloor$; $\sigma = 0.2$; $\eta_\Sigma = 1 - \exp(-1.1\, \mu^{1.2} / d^{1.6})$; $\eta_{\mathrm{shift}} = 1 - \exp(-1.2\, \mu^{0.31} / d^{0.5})$; $\eta^{\mathrm{INC}} = 1/0.9$; $\eta^{\mathrm{DEC}} = 0.9$; $\mathrm{NIS}^{\mathrm{MAX}} = 50$; $\delta^{\mathrm{AMS}} = 2$; anticipated-shift samples = $\lfloor \lambda (\lambda - 1) / (4 (\lambda - \mu)) \rfloor$; $\theta^{\mathrm{SDR}} = 1$; $c^{\mathrm{Mult}}_0 = 1$; fitness shaping = none \\
iAMaLGaM (univariate) & \texttt{evosax} & $\lambda = \lfloor 4 + 3 \ln d \rfloor$; $\mu = \lfloor \lambda / 2 \rfloor$; $\sigma = 0.2$; $\eta_\Sigma = 1 - \exp(-1.1\, \mu^{1.2} / d^{1.6})$; $\eta_{\mathrm{shift}} = 1 - \exp(-1.2\, \mu^{0.31} / d^{0.5})$; $\eta^{\mathrm{INC}} = 1/0.9$; $\eta^{\mathrm{DEC}} = 0.9$; $\mathrm{NIS}^{\mathrm{MAX}} = 50$; $\delta^{\mathrm{AMS}} = 2$; anticipated-shift samples = $\lfloor \lambda (\lambda - 1) / (4 (\lambda - \mu)) \rfloor$; $\theta^{\mathrm{SDR}} = 1$; $c^{\mathrm{Mult}}_0 = 1$; fitness shaping = none \\
LM-MA-ES & \texttt{evosax} & $\lambda = \lfloor 4 + 3 \ln d \rfloor$; $\mu = \lfloor \lambda / 2 \rfloor$; $\sigma_0 = 0.2$; $m = 4 + \lfloor 3 \ln d \rfloor$; $c_{d,j} = 1 / (1.5^{j-1} d)$; $c_{c,j} = \lambda / (4^{j-1} d)$; $w_i$, $c_\sigma$, $d_\sigma$ = as in~\autocite[Eqs.~(48)--(55)]{Hansen2016b}; $c_m = 1$; $\sigma_{\max} = 10^{8}$; $\sigma_{\min} = 0$ \\
MA-ES & \texttt{evosax} & $\lambda = \lfloor 4 + 3 \ln d \rfloor$; $\mu = \lfloor \lambda / 2 \rfloor$; $\sigma_0 = 0.2$; negative (active) weights = no; $w_i$, $c_\sigma$, $d_\sigma$, $c_c$, $c_1$, $c_\mu$ = as in~\autocite[Eqs.~(48)--(58)]{Hansen2016b}; $c_m = 1$; $\sigma_{\max} = 10^{8}$; $\sigma_{\min} = 0$ \\
NRES & \texttt{evosax} & $\lambda = \lfloor 4 + 3 \ln d \rfloor$, rounded up to even; $\sigma = 0.2$; $T = 100$; $K = 10$; inner optimizer = Adam, $\eta = 10^{-2}$, $\beta_1 = 0.9$, $\beta_2 = 0.999$, $\epsilon = 10^{-8}$; fitness shaping = none \\
OpenAI-ES & \texttt{evosax} & $\lambda = \lfloor 4 + 3 \ln d \rfloor$, rounded up to even; $\sigma = 0.2$; antithetic sampling = yes; inner optimizer = GD, $\eta = 10^{-3}$, no momentum; fitness shaping = centered ranks \\
PES & \texttt{evosax} & $\lambda = \lfloor 4 + 3 \ln d \rfloor$, rounded up to even; $\sigma = 0.2$; $T = 100$; $K = 10$; inner optimizer = Adam, $\eta = 10^{-2}$, $\beta_1 = 0.9$, $\beta_2 = 0.999$, $\epsilon = 10^{-8}$; fitness shaping = none \\
PGPE & \texttt{evosax} & $\lambda = \lfloor 4 + 3 \ln d \rfloor$, rounded up to even; $\sigma_0 = 0.2$; $\eta_\sigma = 0.1$; largest relative step-size change = $0.2$; inner optimizer = ClipUp, $\eta = 10^{-2}$, largest velocity $0.02$, momentum $0.9$; fitness shaping = centered ranks \\
Rm-ES & \texttt{evosax} & $\lambda = \lfloor 4 + 3 \ln d \rfloor$; $\mu = \lfloor \lambda / 2 \rfloor$; $\sigma_0 = 0.2$; $m = 1$; $c_\sigma = 0.3$; $d_\sigma = 1$; $c_c = 2 / (d + 7)$; $c_1 = 1 / (3 \sqrt{d} + 5)$; $q^* = 0.3$; $T_{\mathrm{Rm}} = 20$; $w_i$ = as in~\autocite[Eq.~(48)]{Hansen2016b}; $c_m = 1$; $\sigma_{\max} = 10^{8}$; $\sigma_{\min} = 10^{-3}$ \\
Sep-CMA-ES & \texttt{evosax} & $\lambda = \lfloor 4 + 3 \ln d \rfloor$; $\mu = \lfloor \lambda / 2 \rfloor$; $\sigma_0 = 0.2$; negative (active) weights = no; $w_i$, $c_\sigma$, $d_\sigma$, $c_c$, $c_1$, $c_\mu$ = as in~\autocite[Eqs.~(48)--(58)]{Hansen2016b}; $c_m = 1$; $\sigma_{\max} = 10^{8}$; $\sigma_{\min} = 0$ \\
Simple ES & \texttt{evosax} & $\lambda = \lfloor 4 + 3 \ln d \rfloor$; $\mu = \lfloor \lambda / 2 \rfloor$; $\sigma_0 = 0.2$; $w_i = 1/\mu$ for the best $\mu$; $\eta_\sigma = 0.1$; inner optimizer = GD, $\eta = 1$, no momentum \\
Simulated annealing & \texttt{evosax} & $\lambda = \lfloor 4 + 3 \ln d \rfloor$; $\sigma = 0.2$; $T_0 = 1$; $T_{\min} = 0.1$; temperature decay per generation = $0.999$; $k_{\mathrm{B}} = 5$; fitness shaping = none \\
SNES & \texttt{evosax} & $\lambda = \lfloor 4 + 3 \ln d \rfloor$; $\sigma_0 = 0.2$; $\eta_\sigma = (3 + \ln d) / (5 \sqrt{d})$; $w_i = \frac{\max(0, \ln(\lambda/2 + 1) - \ln i)}{\sum_{i'} \max(0, \ln(\lambda/2 + 1) - \ln i')} - \frac{1}{\lambda}$; inner optimizer = GD, $\eta = 1$, no momentum \\
xNES & \texttt{evosax} & $\lambda = \lfloor 4 + 3 \ln d \rfloor$; $\sigma_0 = 0.2$; $\eta_\sigma = \eta_B = (9 + 3 \ln d) / (5 d \sqrt{d})$; $w_i = \frac{\max(0, \ln(\lambda/2 + 1) - \ln i)}{\sum_{i'} \max(0, \ln(\lambda/2 + 1) - \ln i')} - \frac{1}{\lambda}$; inner optimizer = GD, $\eta = 1$, no momentum \\
\bottomrule
\end{tabularx}
\end{table}
\begin{table}[!tp]
\caption{The candidates of Table~\ref{tab:hyper}, continued: population-based and first-order. Gradient descent (GD) is implemented with \texttt{optax.sgd}; since the benchmark problems provide exact gradients, the term ``stochastic'' is omitted from its name.}
\label{tab:hyper-2}
\centering
\footnotesize
\begin{tabularx}{\textwidth}{@{}>{\raggedright\arraybackslash}p{2.4cm}>{\raggedright\arraybackslash}p{1.75cm}L@{}}
\toprule
\textbf{Optimizer} & \textbf{Library} & \textbf{Hyperparameters} \\
\midrule
\multicolumn{3}{@{}l}{\textit{Population-based} (7)} \\
DE & \texttt{evosax} & $\lambda = \lfloor 4 + 3 \ln d \rfloor$; $F = 0.8$; $\mathit{CR} = 0.9$; difference vectors = $1$; best member as base vector = yes; fitness shaping = none \\
Diffusion evolution & \texttt{evosax} & $\lambda = \lfloor 4 + 3 \ln d \rfloor$; $T_{\mathrm{diff}} = 128$; $\alpha_t$ = cosine over $T_{\mathrm{diff}}$ steps; $\sigma_m = 1$; scale factor = $1$; fitness mapping = $\exp(-f / T_f)$ with $T_f = 1$; latent dimensions = none; fitness shaping = none \\
GESMR-GA & \texttt{evosax} & $\lambda = \lfloor 4 + 3 \ln d \rfloor$; $\mu = \lfloor \lambda / 2 \rfloor$; $\sigma_0 = 0.2$; $\sigma_{\max} = 2$; $\sigma_{\min} = 0$; mutation-strength mutation factor = $2$; groups = $1$; mutation-strength elite ratio = $0.5$; fitness shaping = none \\
MR15-GA & \texttt{evosax} & $\lambda = \lfloor 4 + 3 \ln d \rfloor$; $\sigma_0 = 0.2$; $\sigma_{\max} = \infty$; $\sigma_{\min} = 0$; $q^* = 0.2$; fitness shaping = none \\
PSO & \texttt{evosax} & $\lambda = \lfloor 4 + 3 \ln d \rfloor$; $w_{\mathrm{PSO}} = 0.75$; $c_{1,\mathrm{PSO}} = 1.5$; $c_{2,\mathrm{PSO}} = 2$; fitness shaping = none \\
SAMR-GA & \texttt{evosax} & $\lambda = \lfloor 4 + 3 \ln d \rfloor$; $\mu = \lfloor \lambda / 2 \rfloor$; $\sigma_0 = 0.2$; $\sigma_{\max} = 2$; $\sigma_{\min} = 0$; mutation-strength mutation factor = $2$; fitness shaping = none \\
Simple GA & \texttt{evosax} & $\lambda = \lfloor 4 + 3 \ln d \rfloor$; $\mu = \lfloor \lambda / 2 \rfloor$; $\sigma = 0.2$; $\mathit{CR} = 0$; fitness shaping = none \\
\addlinespace
\multicolumn{3}{@{}l}{\textit{First-order} (27)} \\
AdaBelief & \texttt{optax} & $\eta = 10^{-2}$; $\beta_1 = 0.9$; $\beta_2 = 0.999$; $\epsilon = 10^{-16}$; $\epsilon_{\mathrm{root}} = 10^{-16}$; Nesterov momentum = no \\
Adadelta & \texttt{optax} & $\eta$ = none; $\rho = 0.9$; $\epsilon = 10^{-6}$; weight decay = $0$ \\
Adafactor & \texttt{optax} & $\rho_t = \min(10^{-2}, 1/\sqrt{t})$; $c = 0.8$; decay offset = $0$; step relative to parameter scale = yes; $d_{\mathrm{clip}} = 1$; momentum = none; weight decay = none; $\epsilon_1 = 10^{-30}$ \\
AdaGrad & \texttt{optax} & $\eta = 10^{-2}$; initial accumulator = $0.1$; $\epsilon = 10^{-7}$ \\
Adam & \texttt{optax} & $\eta = 10^{-2}$; $\beta_1 = 0.9$; $\beta_2 = 0.999$; $\epsilon = 10^{-8}$; $\epsilon_{\mathrm{root}} = 0$; Nesterov momentum = no \\
Adamax & \texttt{optax} & $\eta = 10^{-2}$; $\beta_1 = 0.9$; $\beta_2 = 0.999$; $\epsilon = 10^{-8}$ \\
AdamaxW & \texttt{optax} & $\eta = 10^{-2}$; $\beta_1 = 0.9$; $\beta_2 = 0.999$; $\epsilon = 10^{-8}$; weight decay = $10^{-4}$ \\
AdamW & \texttt{optax} & $\eta = 10^{-2}$; $\beta_1 = 0.9$; $\beta_2 = 0.999$; $\epsilon = 10^{-8}$; $\epsilon_{\mathrm{root}} = 0$; weight decay = $10^{-4}$; Nesterov momentum = no \\
Adan & \texttt{optax} & $\eta = 10^{-2}$; $\beta_1 = 0.98$; $\beta_{2,\mathrm{Adan}} = 0.92$; $\beta_3 = 0.99$; $\epsilon = 10^{-8}$; $\epsilon_{\mathrm{root}} = 10^{-8}$; weight decay = $0$ \\
AMSGrad & \texttt{optax} & $\eta = 10^{-2}$; $\beta_1 = 0.9$; $\beta_2 = 0.999$; $\epsilon = 10^{-8}$; $\epsilon_{\mathrm{root}} = 0$; first-moment bias correction = yes; second-moment bias correction = yes \\
Fromage & \texttt{optax} & $\eta = 10^{-2}$; smallest norm = $10^{-6}$ \\
GD & \texttt{optax} & $\eta = 10^{-3}$; momentum = none; Nesterov momentum = no \\
LAMB & \texttt{optax} & $\eta = 10^{-2}$; $\beta_1 = 0.9$; $\beta_2 = 0.999$; $\epsilon = 10^{-6}$; $\epsilon_{\mathrm{root}} = 0$; weight decay = $0$ \\
LARS & \texttt{optax} & $\eta = 10$; weight decay = $0$; trust coefficient = $10^{-3}$; $\epsilon = 0$; momentum = $0.9$; Nesterov momentum = no \\
Lion & \texttt{optax} & $\eta = 10^{-2}$; $\beta_{1,\mathrm{Lion}} = 0.9$; $\beta_{2,\mathrm{Lion}} = 0.99$; weight decay = $10^{-3}$ \\
NAdam & \texttt{optax} & $\eta = 10^{-2}$; $\beta_1 = 0.9$; $\beta_2 = 0.999$; $\epsilon = 10^{-8}$; $\epsilon_{\mathrm{root}} = 0$; Nesterov momentum = yes \\
NAdamW & \texttt{optax} & $\eta = 10^{-2}$; $\beta_1 = 0.9$; $\beta_2 = 0.999$; $\epsilon = 10^{-8}$; $\epsilon_{\mathrm{root}} = 0$; weight decay = $10^{-4}$; Nesterov momentum = yes \\
Noisy SGD & \texttt{optax} & $\eta = 10^{-3}$; initial noise variance = $10^{-2}$; $\gamma = 0.55$ \\
NovoGrad & \texttt{optax} & $\eta = 10^{-2}$; $\beta_1 = 0.9$; $\beta_2 = 0.25$; $\epsilon = 10^{-6}$; $\epsilon_{\mathrm{root}} = 0$; weight decay = $0$ \\
Optimistic Adam & \texttt{optax} & $\eta = 10^{-2}$; optimism = $\eta$; $\beta_1 = 0.9$; $\beta_2 = 0.999$; $\epsilon = 10^{-8}$; $\epsilon_{\mathrm{root}} = 0$; Nesterov momentum = yes \\
Optimistic GD & \texttt{optax} & $\eta = 10^{-3}$; $\alpha = 1$; $\beta = 1$ \\
RAdam & \texttt{optax} & $\eta = 10^{-2}$; $\beta_1 = 0.9$; $\beta_2 = 0.999$; $\epsilon = 10^{-8}$; $\epsilon_{\mathrm{root}} = 0$; rectification threshold = $5$; Nesterov momentum = no \\
RMSProp & \texttt{optax} & $\eta = 10^{-2}$; $\rho = 0.9$; $\epsilon = 10^{-8}$; initial accumulator = $0$; $\epsilon$ inside the root = yes; centered = no; momentum = none; Nesterov momentum = no; bias correction = no \\
Rprop & \texttt{optax} & $\Delta_0 = 10^{-2}$; $\eta^- = 0.5$; $\eta^+ = 1.2$; $\Delta_{\min} = 10^{-6}$; $\Delta_{\max} = 50$ \\
signSGD & \texttt{optax} & $\eta = 10^{-2}$ \\
SM3 & \texttt{optax} & $\eta = 10^{-2}$; momentum = $0.9$ \\
Yogi & \texttt{optax} & $\eta = 10^{-2}$; $\beta_1 = 0.9$; $\beta_2 = 0.999$; $\epsilon = 10^{-3}$ \\
\bottomrule
\end{tabularx}
\end{table}
\begin{table}[!tp]
\caption{The candidates of Table~\ref{tab:hyper}, continued: quasi-Newton and surrogate-based.}
\label{tab:hyper-3}
\centering
\footnotesize
\begin{tabularx}{\textwidth}{@{}>{\raggedright\arraybackslash}p{2.4cm}>{\raggedright\arraybackslash}p{1.75cm}L@{}}
\toprule
\textbf{Optimizer} & \textbf{Library} & \textbf{Hyperparameters} \\
\midrule
\multicolumn{3}{@{}l}{\textit{Quasi-Newton} (1)} \\
L-BFGS & \texttt{optax} & memory = $10$; scaled initial inverse Hessian = yes; $\eta$ = none; line search = zoom (strong Wolfe); line-search trials per iteration = $20$; first trial step = $1$; $c_{1,\mathrm{Wolfe}} = 10^{-4}$; $c_{2,\mathrm{Wolfe}} = 0.9$; step increase factor = $2$; largest step = none; approximate-Wolfe tolerance = $10^{-6}$; step precision = $10^{-5}$; line-search tolerance = $0$ \\
\addlinespace
\multicolumn{3}{@{}l}{\textit{Surrogate-based} (2)} \\
RBF trust region & \texttt{l2co-\allowbreak optimizers} & $\lambda = 5$; points kept for the surrogate = $32$; candidates per step = $\min(\max(\lfloor 2^{20} / (32 d) \rfloor, 32), 128)$; $\Delta_{0,\mathrm{RBF}} = 0.2$; $\Delta_{\min,\mathrm{RBF}} = 10^{-3}$; $\Delta_{\max,\mathrm{RBF}} = 1.6$; expansion factor = $2$; shrink factor = $0.5$; $\tau_{\mathrm{succ}} = 3$; $\tau_{\mathrm{fail}} = 5$; kernel ridge = $10^{-6}$; weight cycle length = $5$; coordinate perturbation probability = $0.2$ \\
TuRBO & \texttt{l2co-\allowbreak optimizers} & $\lambda = 5$; points kept for the surrogate = $64$; candidates per step = $\min(\max(\lfloor 2^{20} / (64 d) \rfloor, 32), 128)$; $L_0 = 0.8$; $L_{\min} = 2^{-7}$; $L_{\max} = 1.6$; expansion factor = $2$; shrink factor = $0.5$; $\tau_{\mathrm{succ}} = 3$; $\tau_{\mathrm{fail}} = 5$; kernel jitter = $10^{-6}$; coordinate perturbation probability = $0.2$ \\
\bottomrule
\end{tabularx}
\end{table}

\clearpage

\section{Reading the Problem Descriptions}
\label{sec:reading}

\noindent The remaining sections detail all functions in the training and test sets constructed in Section~\ref{M-sec:construction} of the main paper, and reports how the four portfolio members perform on each problem. Section~\ref{sec:train} presents the training set and Section~\ref{sec:test} the test set; both are organized by suite and listed according to each suite's internal numbering. The two sets contain no overlapping functions, because the split assigns each base landscape (Table~\ref{M-tab:base-landscapes}) exclusively to one of the two halves.

\paragraph{Problems.} A problem is specified by a suite, a function, a dimension~$d$, and, if applicable, an intrinsic dimension~$d_{\mathrm{int}}$. The joint selection uses the seed-0 instance of each problem; the seed determines the shift $\mathbf{x}^{\mathrm{opt}}$, the rotations $R$ and $Q$, any permutation, and the offset $f^{\mathrm{opt}}$. All optimizers work in normalized coordinates, in which $[0,1]^d$ is linearly mapped onto the function's native box: $[-5,5]^d$ for the BBOB suites, and the box specified by each CEC function. The expressions below are given in native coordinates, where $D$ denotes the number of variables seen by the function ($D = d$, except for an embedded function $D = d_{\mathrm{int}}$).

Each function starts with its number and name, followed by a line of properties: its base landscape, the properties recorded with the problem (unimodal or multimodal; separable or not for the BBOB suites, rotated or not for CEC; and the noise model or the CEC structure), and the dimensions selected. Then come its definition, as a formula with its transformations and the reference that defines it, and a figure. The definitions follow the implementation the scores were measured on, bbob-jax~3.0.0, and a note states each departure from the report. The tag \emph{implementation departs from the report} marks CEC~2005 F23--F25, whose rounding the implementation replaces with a smooth approximation so that every point has a gradient. Table~\ref{tab:cec2005-deviations} lists every departure of that suite. An embedded function is its BBOB function in $D = d_{\mathrm{int}}$ dimensions, evaluated at the argument of Equation~\eqref{M-eq:embedded}.

\paragraph{Notation.} The BBOB functions use the same transformations as specified in their technical reports~\autocite{Hansen2009,Hansen2009a}. Their symbols are kept, so $\alpha$, $\beta$ and $p$ below are unrelated to the symbols of the main paper, and $f^{\mathrm{opt}}$ and $\mathbf{x}^{\mathrm{opt}}$ are its global minimum $f^{*}$ and minimizer. The matrix $\Lambda^{\alpha}$ is diagonal with elements $\alpha^{\frac{1}{2}\frac{i-1}{D-1}}$, yielding a conditioning factor of $\alpha$. The operator $T_{\mathrm{osz}}$ acts coordinate-wise via the oscillation $x \mapsto \operatorname{sign}(x)\exp\bigl(\hat x + 0.049(\sin c_1\hat x + \sin c_2\hat x)\bigr)$, where $\hat x = \log\lvert x\rvert$ and $(c_1, c_2) = (10, 7.9)$ for $x>0$ and $(5.5, 3.1)$ otherwise. The transformation $T_{\mathrm{asy}}^{\beta}$ modifies each positive coordinate by raising it to the exponent $1 + \beta\frac{i-1}{D-1}\sqrt{x_i}$, thereby introducing asymmetry. The penalty term $f_{\mathrm{pen}}(\mathbf{x}) = \sum_i \max(0, \lvert x_i\rvert - 5)^2$ discourages leaving the box. In the BBOB-noisy suite, function values above the optimum, $f$, are perturbed using one of three noise models, resampled independently at each evaluation: Gaussian noise $f_{\mathrm{GN}}(f, \beta) = f\exp\bigl(\beta\,\mathcal{N}(0,1)\bigr)$; uniform noise $f_{\mathrm{UN}}(f, \alpha, \beta) = f\,U_1^{\beta}\max\bigl(1, (10^{9}/f)^{\alpha U_2}\bigr)$; and Cauchy noise $f_{\mathrm{CN}}(f, \alpha, p) = f + \alpha\max\bigl(0, 1000 + \mathbb{1}_{U < p}\,\mathcal{N}_1/\lvert\mathcal{N}_2\rvert\bigr)$, where $U, U_1, U_2$ are uniform on $[0,1]$ and $\mathcal{N}, \mathcal{N}_1, \mathcal{N}_2$ are standard normal. For moderate noise, the parameters are $\beta = 0.01$, $(\alpha, \beta) = (0.01(0.49 + 1/D), 0.01)$, and $(\alpha, p) = (0.01, 0.05)$ respectively; for severe noise, they are $\beta = 1$, $(\alpha, \beta) = (0.49 + 1/D, 1)$, and $(\alpha, p) = (1, 0.2)$. Values within $10^{-8}$ of the optimum are not perturbed, and any perturbed value is additionally increased by $1.01 \cdot 10^{-8}$. Every score on a noisy function uses its noise-free value, the function value without the noise draw, while the optimizers see only the noisy values.

Each panel corresponds to a single problem: it shows, for each portfolio member, the fraction of the 51 targets from Equation~\eqref{M-eq:target} that are attained versus the number of function evaluations divided by $d$, using a logarithmic x-axis spanning $10^{-1}$ to $2.5 \cdot 10^{4}$, the range over which the AUC is computed. The curves displayed are the ECDFs described in Section~\ref{M-subsec:assessment}, calculated from 25 runs with simulated restarts, and the value $u$ shown below each panel is the AUC, i.e., the quantity the joint selection uses in Section~\ref{M-subsec:selection}. For each problem, the best-performing optimizer is highlighted with a thicker line and its score is typed in bold. Columns are organized by dimension. A pale panel on a shaded background indicates a problem that was left out by the joint selection; it is included only for comparison and does not belong to the set. The line styles for members are listed in Figure~\ref{fig:legend}.

\begin{center}
  \includegraphics{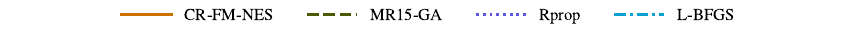}
  \captionof{figure}{The four portfolio members, as drawn in every panel.}
  \label{fig:legend}
\end{center}

\begin{table}[!t]
\caption{Deviations of \texttt{cec2005} from the official CEC~2005 definitions~\autocite{Suganthan2005}, one row per deviation, as bbob-jax lists them, plus F17's matrices. The composition weights and the noise models of F4, F17, F24 and F25 follow the official code. The smoothed rounding of F23, F24 and F25 runs against the base-landscape rule of Appendix~\ref{M-app:base-landscapes} of the main paper, which treats rounding as a defining property; each of these functions is a composition and forms its own group either way, so the split is unaffected.}
\label{tab:cec2005-deviations}
\centering
\footnotesize
\setlength{\tabcolsep}{3pt}
\begin{tabularx}{\columnwidth}{l L}
\toprule
\textbf{Functions} & \textbf{Deviation} \\
\midrule
F1--F25 & Instance parameters (shift vectors, rotation and auxiliary matrices) are generated by bbob-jax, from a JAX key or fixed in the deterministic variant, not read from the official data files. \\
F1--F25 & The optimal value $f^{\mathrm{opt}}$ is generated with the instance instead of the official per-function bias. \\
F17 & The rotated components use random rotations; the official code reuses F16's linear transformations with condition number 2. \\
F23 & $\mathrm{round}(2x)/2$ is replaced by a smooth approximation (\texttt{softjax}), so the function is continuous. The minimum value is unchanged; the minimizer lies about $6 \cdot 10^{-4}$ per coordinate from the first component's optimum, and \texttt{Problem.x\_opt} reports it. \\
F24, F25 & The non-continuous Scaffer F6 and Rastrigin components replace $\mathrm{round}(2x)/2$ with a smooth approximation (\texttt{softjax}), so they are continuous. \\
F24, F25 & The noisy sphere component is height-normalized with a value computed without noise; the official code draws one noise sample into that value at setup, which cannot be reproduced. \\
\bottomrule
\end{tabularx}
\end{table}

\clearpage
\pagestyle{legend}
\section{Training Set}
\label{sec:train}

\noindent The training set holds 100 problems of 30 functions.

\subsection{BBOB}

\noindent\begin{minipage}{\textwidth}
\textbf{f1~Sphere.}\label{fn:train:bbob:sphere}
\textit{Base landscape:} Sphere \textperiodcentered{} unimodal \textperiodcentered{} separable \textperiodcentered{} selected: $d = 40$.\par
\[
f(\mathbf{x}) = \lVert\mathbf{z}\rVert^2 + f^{\mathrm{opt}}
\]
with $\mathbf{z} = \mathbf{x}-\mathbf{x}^{\mathrm{opt}}$~\autocite{Hansen2009}.\par\smallskip
\noindent\includegraphics{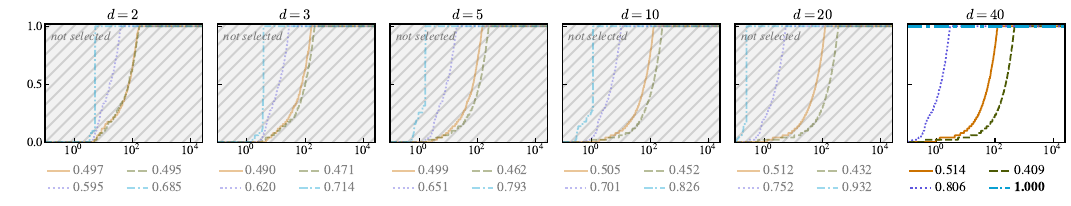}
\end{minipage}\par\bigskip

\noindent\begin{minipage}{\textwidth}
\textbf{f3~Separable Rastrigin.}\label{fn:train:bbob:rastrigin_seperable}
\textit{Base landscape:} Rastrigin \textperiodcentered{} multimodal \textperiodcentered{} separable \textperiodcentered{} selected: $d = 2$.\par
\[
f(\mathbf{x}) = 10\Bigl(D - \sum_{i=1}^{D}\cos(2\pi z_i)\Bigr) + \lVert\mathbf{z}\rVert^2 + f^{\mathrm{opt}}
\]
with $\mathbf{z} = \Lambda^{10} T_{\mathrm{asy}}^{0.2}\bigl(T_{\mathrm{osz}}(\mathbf{x}-\mathbf{x}^{\mathrm{opt}})\bigr)$~\autocite{Hansen2009}.\par\smallskip
\noindent\includegraphics{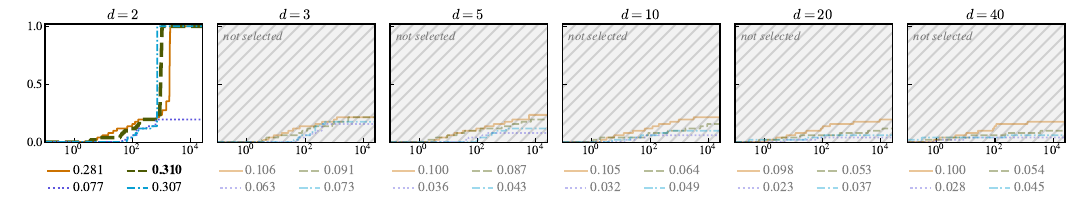}
\end{minipage}\par\bigskip

\noindent\begin{minipage}{\textwidth}
\textbf{f4~Büche-Rastrigin.}\label{fn:train:bbob:skew_rastrigin_bueche}
\textit{Base landscape:} Rastrigin \textperiodcentered{} multimodal \textperiodcentered{} separable \textperiodcentered{} selected: $d = 2$.\par
\[
f(\mathbf{x}) = 10\Bigl(D - \sum_{i=1}^{D}\cos(2\pi z_i)\Bigr) + \lVert\mathbf{z}\rVert^2 + 100\,f_{\mathrm{pen}}(\mathbf{x}) + f^{\mathrm{opt}}
\]
with $z_i = s_i\,T_{\mathrm{osz}}(x_i - x^{\mathrm{opt}}_i)$, $s_i = 10\cdot 10^{\frac{1}{2}\frac{i-1}{D-1}}$ if $i$ is odd and $T_{\mathrm{osz}}(x_i - x^{\mathrm{opt}}_i) > 0$, $s_i = 10^{\frac{1}{2}\frac{i-1}{D-1}}$ otherwise, and $x^{\mathrm{opt}}_i \ge 0$ for odd $i$~\autocite{Hansen2009}.\par\smallskip
\noindent\includegraphics{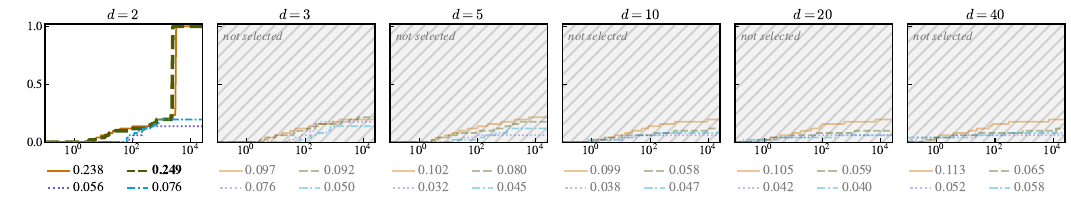}
\end{minipage}\par\bigskip

\noindent\begin{minipage}{\textwidth}
\textbf{f13~Sharp ridge.}\label{fn:train:bbob:sharp_ridge}
\textit{Base landscape:} Sharp ridge \textperiodcentered{} unimodal \textperiodcentered{} non-separable \textperiodcentered{} selected: $d = 2, 3, 5$.\par
\[
f(\mathbf{x}) = z_1^2 + 100\sqrt{\sum_{i=2}^{D}z_i^2} + f^{\mathrm{opt}}
\]
with $\mathbf{z} = Q\Lambda^{10}R(\mathbf{x}-\mathbf{x}^{\mathrm{opt}})$~\autocite{Hansen2009}.\par\smallskip
\noindent\includegraphics{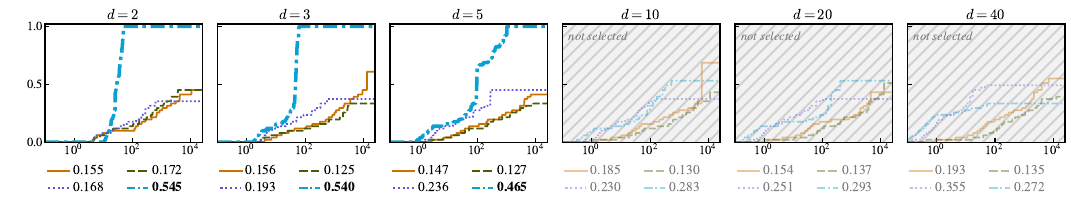}
\end{minipage}\par\bigskip

\noindent\begin{minipage}{\textwidth}
\textbf{f14~Different powers.}\label{fn:train:bbob:sum_of_different_powers}
\textit{Base landscape:} Different powers \textperiodcentered{} unimodal \textperiodcentered{} non-separable \textperiodcentered{} selected: $d = 10, 20, 40$.\par
\[
f(\mathbf{x}) = \sqrt{\sum_{i=1}^{D}\lvert z_i\rvert^{2+4\frac{i-1}{D-1}}} + f^{\mathrm{opt}}
\]
with $\mathbf{z} = R(\mathbf{x}-\mathbf{x}^{\mathrm{opt}})$~\autocite{Hansen2009}.\par\smallskip
\noindent\includegraphics{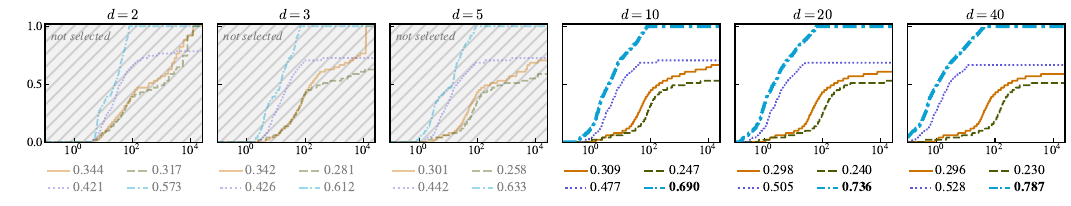}
\end{minipage}\par\bigskip

\noindent\begin{minipage}{\textwidth}
\textbf{f15~Rastrigin.}\label{fn:train:bbob:rastrigin}
\textit{Base landscape:} Rastrigin \textperiodcentered{} multimodal \textperiodcentered{} non-separable \textperiodcentered{} selected: $d = 2, 3, 5$.\par
\[
f(\mathbf{x}) = 10\Bigl(D - \sum_{i=1}^{D}\cos(2\pi z_i)\Bigr) + \lVert\mathbf{z}\rVert^2 + f^{\mathrm{opt}}
\]
with $\mathbf{z} = R\,\Lambda^{10}Q\, T_{\mathrm{asy}}^{0.2}\bigl(T_{\mathrm{osz}}(R(\mathbf{x}-\mathbf{x}^{\mathrm{opt}}))\bigr)$~\autocite{Hansen2009}.\par\smallskip
\noindent\includegraphics{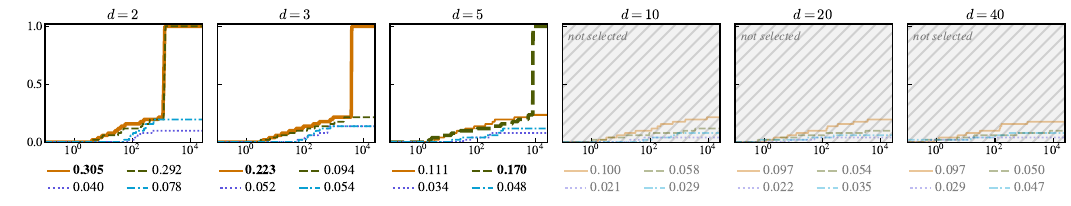}
\end{minipage}\par\bigskip

\noindent\begin{minipage}{\textwidth}
\textbf{f19~Griewank-Rosenbrock F8F2.}\label{fn:train:bbob:griewank_rosenbrock_f8f2}
\textit{Base landscape:} Griewank-Rosenbrock (F8F2) \textperiodcentered{} multimodal \textperiodcentered{} non-separable \textperiodcentered{} selected: $d = 2, 3, 20, 40$.\par
\[
f(\mathbf{x}) = \frac{10}{D-1}\sum_{i=1}^{D-1}\Bigl(\frac{s_i}{4000} - \cos s_i\Bigr) + 10 + f^{\mathrm{opt}}
\]
with $s_i = 100(z_i^2 - z_{i+1})^2 + (z_i - 1)^2$ and $\mathbf{z} = \max(1, \sqrt{D}/8)\,R(\mathbf{x}-\mathbf{x}^{\mathrm{opt}}) + 0.5$~\autocite{Hansen2009}. The report has no shift here, $\mathbf{z} = \max(1, \sqrt{D}/8)R\mathbf{x} + 0.5$; the code also subtracts the sampled $\mathbf{x}^{\mathrm{opt}}$, so the minimum lies at $\mathbf{x}^{\mathrm{opt}} + R^{\top}\mathbf{1}/(2\max(1, \sqrt{D}/8))$, not at $\mathbf{x}^{\mathrm{opt}}$, and can fall outside $[-5, 5]^D$.\par\smallskip
\noindent\includegraphics{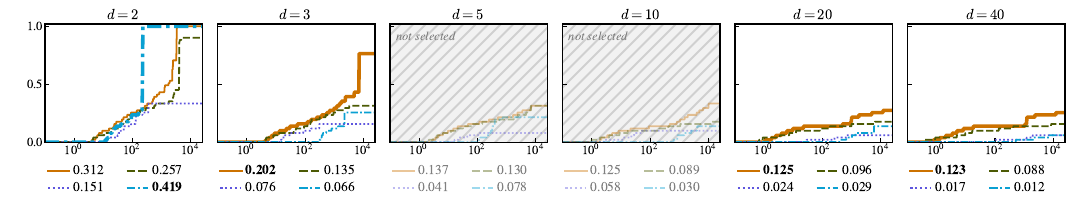}
\end{minipage}\par\bigskip

\noindent\begin{minipage}{\textwidth}
\textbf{f21~Gallagher's Gaussian 101-me peaks.}\label{fn:train:bbob:gallagher_101_peaks}
\textit{Base landscape:} Gallagher peaks \textperiodcentered{} multimodal \textperiodcentered{} non-separable \textperiodcentered{} selected: $d = 3, 5, 10$.\par
\[
f(\mathbf{x}) = T_{\mathrm{osz}}\Bigl(10 - \max_{1\le i\le 101}w_i \exp\Bigl(-\frac{1}{2D}(\mathbf{x}-\mathbf{y}_i)^{\top}R^{\top}C_iR\, (\mathbf{x}-\mathbf{y}_i)\Bigr)\Bigr)^2 + f_{\mathrm{pen}}(\mathbf{x}) + f^{\mathrm{opt}}
\]
with $w_1 = 10$ and $w_i = 1.1 + 8\frac{i-2}{99}$ for $i = 2, \dots, 101$; $C_i = \Lambda^{\alpha_i}/\alpha_i^{1/4}$, the diagonal of each $\Lambda^{\alpha_i}$ in an independent random order; $\alpha_1 = 1000$ and $\alpha_2, \dots, \alpha_{101}$ the values $1000^{2j/100}$, $j = 0, \dots, 99$, in random order; and $\mathbf{y}_1 = \mathbf{x}^{\mathrm{opt}}$, with $\mathbf{y}_2, \dots, \mathbf{y}_{101}$ uniform on $[-5, 5]^D$~\autocite{Hansen2009}. The report draws $\alpha_2, \dots, \alpha_{101}$ from $1000^{2j/99}$, $j = 0, \dots, 99$; the code divides by 100 instead of 99, so its largest $\alpha_i$ for $i \ge 2$ is $1000^{1.98}$ rather than $1000^2$.\par\smallskip
\noindent\includegraphics{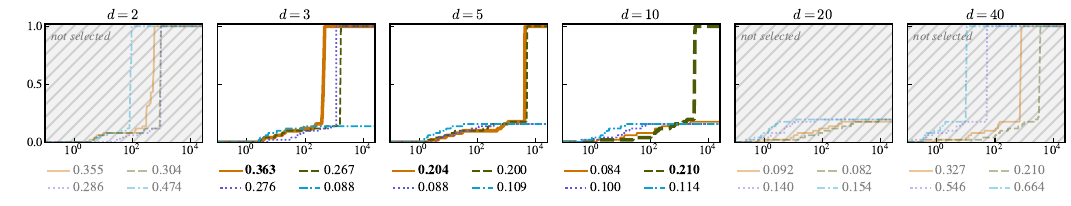}
\end{minipage}\par\bigskip

\noindent\begin{minipage}{\textwidth}
\textbf{f22~Gallagher's Gaussian 21-hi peaks.}\label{fn:train:bbob:gallagher_21_peaks}
\textit{Base landscape:} Gallagher peaks \textperiodcentered{} multimodal \textperiodcentered{} non-separable \textperiodcentered{} selected: $d = 10$.\par
\[
f(\mathbf{x}) = T_{\mathrm{osz}}\Bigl(10 - \max_{1\le i\le 21}w_i \exp\Bigl(-\frac{1}{2D}(\mathbf{x}-\mathbf{y}_i)^{\top}R^{\top}C_iR\, (\mathbf{x}-\mathbf{y}_i)\Bigr)\Bigr)^2 + f_{\mathrm{pen}}(\mathbf{x}) + f^{\mathrm{opt}}
\]
with $w_1 = 10$ and $w_i = 1.1 + 8\frac{i-2}{19}$ for $i = 2, \dots, 21$; $C_i = \Lambda^{\alpha_i}/\alpha_i^{1/4}$, the diagonal of each $\Lambda^{\alpha_i}$ in an independent random order; $\alpha_1 = 1000^2$ and $\alpha_2, \dots, \alpha_{21}$ the values $1000^{2j/20}$, $j = 0, \dots, 19$, in random order; and $\mathbf{y}_1 = \mathbf{x}^{\mathrm{opt}}$, with $\mathbf{y}_2, \dots, \mathbf{y}_{21}$ uniform on $[-4.9, 4.9]^D$~\autocite{Hansen2009}. The report draws $\alpha_2, \dots, \alpha_{21}$ from $1000^{2j/19}$, $j = 0, \dots, 19$, and $\mathbf{y}_1$ from $[-3.92, 3.92]^D$; the code divides by 20 instead of 19, so its largest $\alpha_i$ for $i \ge 2$ is $1000^{1.9}$ rather than $1000^2$, and draws $\mathbf{y}_1$ from $[-4, 4]^D$.\par\smallskip
\noindent\includegraphics{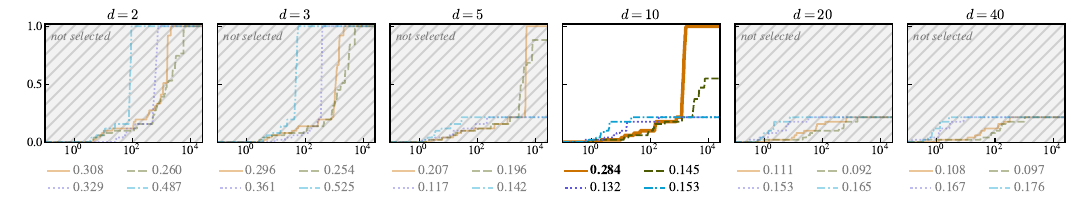}
\end{minipage}\par\bigskip

\subsection{BBOB-embedded}

\noindent\begin{minipage}{\textwidth}
\textbf{f3~Separable Rastrigin, embedded.}\label{fn:train:bbob_embedded:rastrigin_seperable}
\textit{Base landscape:} Rastrigin \textperiodcentered{} multimodal \textperiodcentered{} non-separable \textperiodcentered{} selected: $d = 64$: $d_{\mathrm{int}} = 2$; $d = 1024$: $d_{\mathrm{int}} = 2, 5$.\par
\[
f(\mathbf{x}) = 10\Bigl(D - \sum_{i=1}^{D}\cos(2\pi z_i)\Bigr) + \lVert\mathbf{z}\rVert^2 + f^{\mathrm{opt}}
\]
evaluated in $D = d_{\mathrm{int}}$ dimensions at the argument of Equation~\ref{M-eq:embedded}, with $\mathbf{z} = \Lambda^{10} T_{\mathrm{asy}}^{0.2}\bigl(T_{\mathrm{osz}}(\mathbf{x}-\mathbf{x}^{\mathrm{opt}})\bigr)$~\autocite{Hansen2009}.\par\smallskip
\noindent\includegraphics{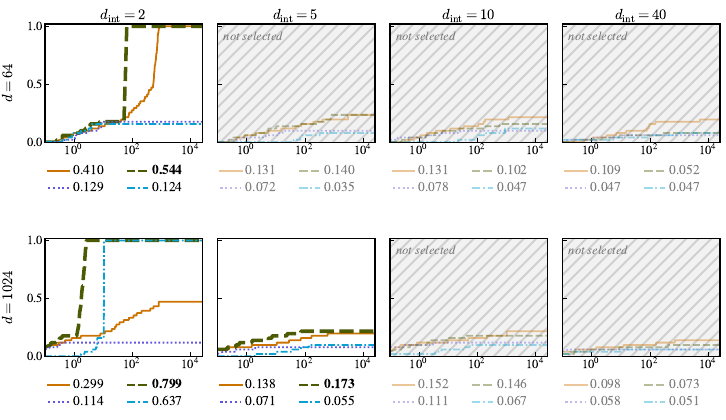}
\end{minipage}\par\bigskip

\noindent\begin{minipage}{\textwidth}
\textbf{f4~Büche-Rastrigin, embedded.}\label{fn:train:bbob_embedded:skew_rastrigin_bueche}
\textit{Base landscape:} Rastrigin \textperiodcentered{} multimodal \textperiodcentered{} non-separable \textperiodcentered{} selected: $d = 64$: $d_{\mathrm{int}} = 2$; $d = 1024$: $d_{\mathrm{int}} = 2, 5$.\par
\[
f(\mathbf{x}) = 10\Bigl(D - \sum_{i=1}^{D}\cos(2\pi z_i)\Bigr) + \lVert\mathbf{z}\rVert^2 + 100\,f_{\mathrm{pen}}(\mathbf{x}) + f^{\mathrm{opt}}
\]
evaluated in $D = d_{\mathrm{int}}$ dimensions at the argument of Equation~\ref{M-eq:embedded}, with $z_i = s_i\,T_{\mathrm{osz}}(x_i - x^{\mathrm{opt}}_i)$, $s_i = 10\cdot 10^{\frac{1}{2}\frac{i-1}{D-1}}$ if $i$ is odd and $T_{\mathrm{osz}}(x_i - x^{\mathrm{opt}}_i) > 0$, $s_i = 10^{\frac{1}{2}\frac{i-1}{D-1}}$ otherwise, and $x^{\mathrm{opt}}_i \ge 0$ for odd $i$~\autocite{Hansen2009}.\par\smallskip
\noindent\includegraphics{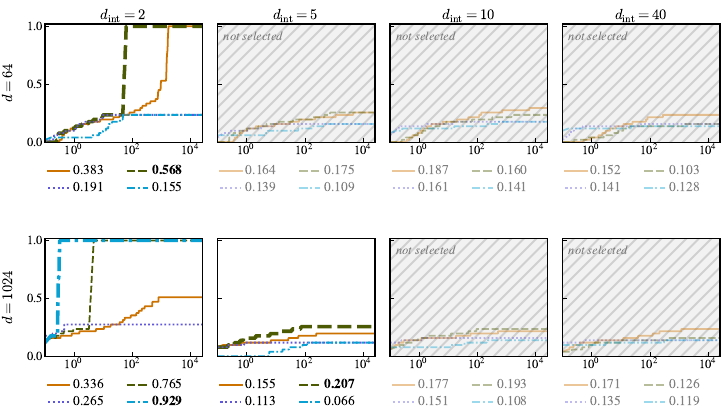}
\end{minipage}\par\bigskip

\noindent\begin{minipage}{\textwidth}
\textbf{f13~Sharp ridge, embedded.}\label{fn:train:bbob_embedded:sharp_ridge}
\textit{Base landscape:} Sharp ridge \textperiodcentered{} unimodal \textperiodcentered{} non-separable \textperiodcentered{} selected: $d = 64$: $d_{\mathrm{int}} = 2, 5$; $d = 1024$: $d_{\mathrm{int}} = 2, 5, 10, 40$.\par
\[
f(\mathbf{x}) = z_1^2 + 100\sqrt{\sum_{i=2}^{D}z_i^2} + f^{\mathrm{opt}}
\]
evaluated in $D = d_{\mathrm{int}}$ dimensions at the argument of Equation~\ref{M-eq:embedded}, with $\mathbf{z} = Q\Lambda^{10}R(\mathbf{x}-\mathbf{x}^{\mathrm{opt}})$~\autocite{Hansen2009}.\par\smallskip
\noindent\includegraphics{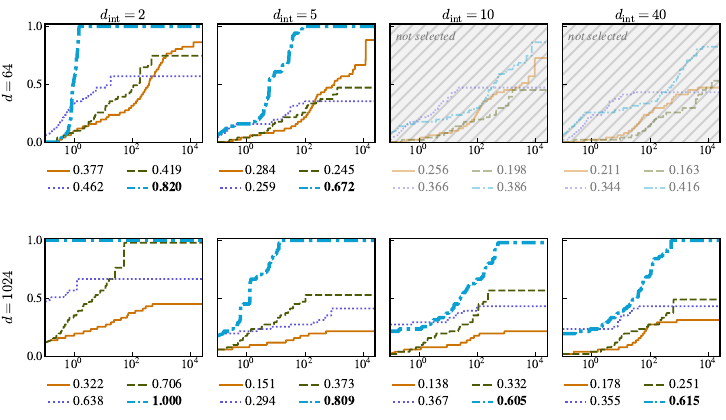}
\end{minipage}\par\bigskip

\noindent\begin{minipage}{\textwidth}
\textbf{f14~Different powers, embedded.}\label{fn:train:bbob_embedded:sum_of_different_powers}
\textit{Base landscape:} Different powers \textperiodcentered{} unimodal \textperiodcentered{} non-separable \textperiodcentered{} selected: $d = 64$: $d_{\mathrm{int}} = 2, 5, 10, 40$; $d = 1024$: $d_{\mathrm{int}} = 2, 5, 10, 40$.\par
\[
f(\mathbf{x}) = \sqrt{\sum_{i=1}^{D}\lvert z_i\rvert^{2+4\frac{i-1}{D-1}}} + f^{\mathrm{opt}}
\]
evaluated in $D = d_{\mathrm{int}}$ dimensions at the argument of Equation~\ref{M-eq:embedded}, with $\mathbf{z} = R(\mathbf{x}-\mathbf{x}^{\mathrm{opt}})$~\autocite{Hansen2009}.\par\smallskip
\noindent\includegraphics{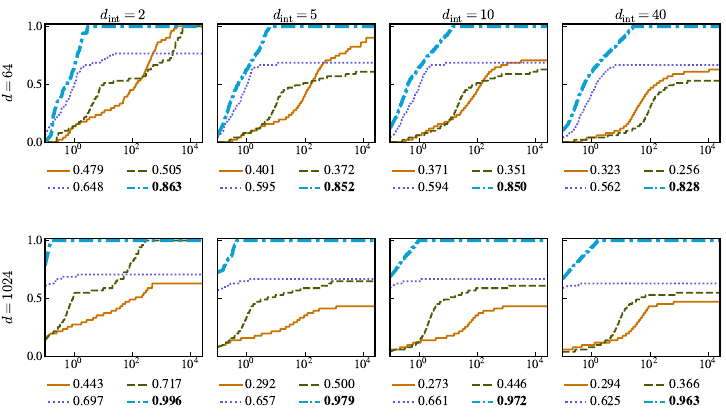}
\end{minipage}\par\bigskip

\noindent\begin{minipage}{\textwidth}
\textbf{f15~Rastrigin, embedded.}\label{fn:train:bbob_embedded:rastrigin}
\textit{Base landscape:} Rastrigin \textperiodcentered{} multimodal \textperiodcentered{} non-separable \textperiodcentered{} selected: $d = 64$: $d_{\mathrm{int}} = 2, 5, 10$; $d = 1024$: $d_{\mathrm{int}} = 2, 5$.\par
\[
f(\mathbf{x}) = 10\Bigl(D - \sum_{i=1}^{D}\cos(2\pi z_i)\Bigr) + \lVert\mathbf{z}\rVert^2 + f^{\mathrm{opt}}
\]
evaluated in $D = d_{\mathrm{int}}$ dimensions at the argument of Equation~\ref{M-eq:embedded}, with $\mathbf{z} = R\,\Lambda^{10}Q\, T_{\mathrm{asy}}^{0.2}\bigl(T_{\mathrm{osz}}(R(\mathbf{x}-\mathbf{x}^{\mathrm{opt}}))\bigr)$~\autocite{Hansen2009}.\par\smallskip
\noindent\includegraphics{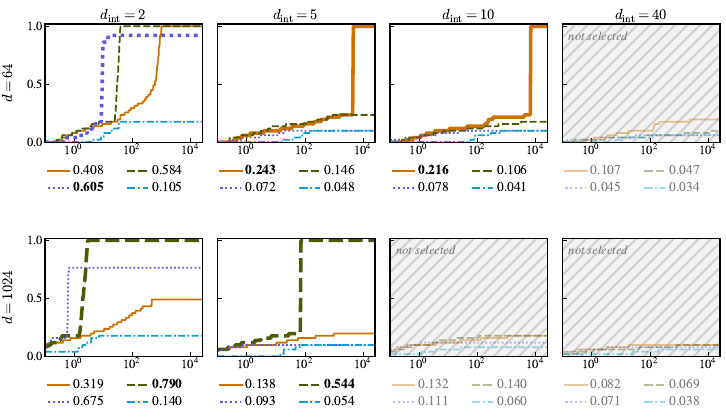}
\end{minipage}\par\bigskip

\noindent\begin{minipage}{\textwidth}
\textbf{f19~Griewank-Rosenbrock F8F2, embedded.}\label{fn:train:bbob_embedded:griewank_rosenbrock_f8f2}
\textit{Base landscape:} Griewank-Rosenbrock (F8F2) \textperiodcentered{} multimodal \textperiodcentered{} non-separable \textperiodcentered{} selected: $d = 64$: $d_{\mathrm{int}} = 2, 5, 10, 40$; $d = 1024$: $d_{\mathrm{int}} = 2, 5, 10$.\par
\[
f(\mathbf{x}) = \frac{10}{D-1}\sum_{i=1}^{D-1}\Bigl(\frac{s_i}{4000} - \cos s_i\Bigr) + 10 + f^{\mathrm{opt}}
\]
evaluated in $D = d_{\mathrm{int}}$ dimensions at the argument of Equation~\ref{M-eq:embedded}, with $s_i = 100(z_i^2 - z_{i+1})^2 + (z_i - 1)^2$ and $\mathbf{z} = \max(1, \sqrt{D}/8)\,R(\mathbf{x}-\mathbf{x}^{\mathrm{opt}}) + 0.5$~\autocite{Hansen2009}. The report has no shift here, $\mathbf{z} = \max(1, \sqrt{D}/8)R\mathbf{x} + 0.5$; the code also subtracts the sampled $\mathbf{x}^{\mathrm{opt}}$, so the minimum lies at $\mathbf{x}^{\mathrm{opt}} + R^{\top}\mathbf{1}/(2\max(1, \sqrt{D}/8))$, not at $\mathbf{x}^{\mathrm{opt}}$, and can fall outside $[-5, 5]^D$.\par\smallskip
\noindent\includegraphics{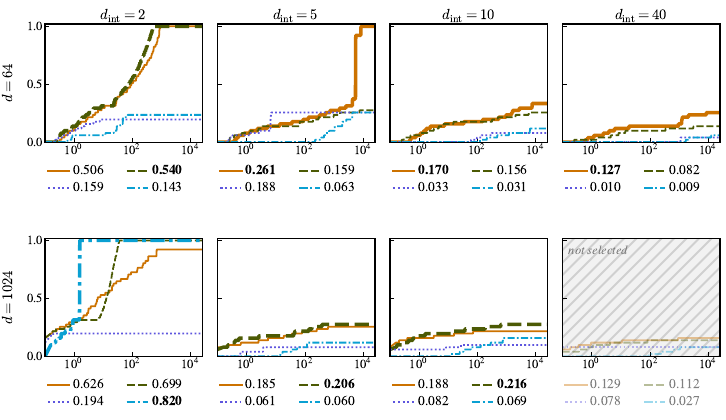}
\end{minipage}\par\bigskip

\noindent\begin{minipage}{\textwidth}
\textbf{f20~Schwefel $x\sin(x)$, embedded.}\label{fn:train:bbob_embedded:schwefel_xsinx}
\textit{Base landscape:} Schwefel $x\sin\sqrt{|x|}$ \textperiodcentered{} multimodal \textperiodcentered{} non-separable \textperiodcentered{} selected: $d = 64$: $d_{\mathrm{int}} = 5$; $d = 1024$: $d_{\mathrm{int}} = 2$.\par
\[
f(\mathbf{x}) = -\frac{1}{100D}\sum_{i=1}^{D}z_i\sin\bigl(\sqrt{\lvert z_i\rvert}\bigr) + a\sin\bigl(10\sqrt{a}\bigr) + 100\,f_{\mathrm{pen}}(\mathbf{z}/100) + f^{\mathrm{opt}}
\]
evaluated in $D = d_{\mathrm{int}}$ dimensions at the argument of Equation~\ref{M-eq:embedded}, with $\mathbf{z} = 100\bigl(\Lambda^{10}(\hat{\mathbf{z}} - a) + a\bigr)$, $\hat z_1 = \hat x_1$ and $\hat z_{i+1} = \hat x_{i+1} + 0.25(\hat x_i - a)$ for $i = 1, \dots, D-1$, $\hat x_i = 2\sigma_i(x_i - x^{\mathrm{opt}}_i) + a$ for random signs $\sigma_i \in \{-1, 1\}$, and $a = 4.2096874633$, which gives $a\sin(10\sqrt{a}) \approx 4.189829$~\autocite{Hansen2009}. The report puts the optimum at $x^{\mathrm{opt}}_i = \sigma_i a/2$ and has $\hat x_i = 2\sigma_i x_i$; the code shifts the whole function so that its optimum lies at the sampled $\mathbf{x}^{\mathrm{opt}}$.\par\smallskip
\noindent\includegraphics{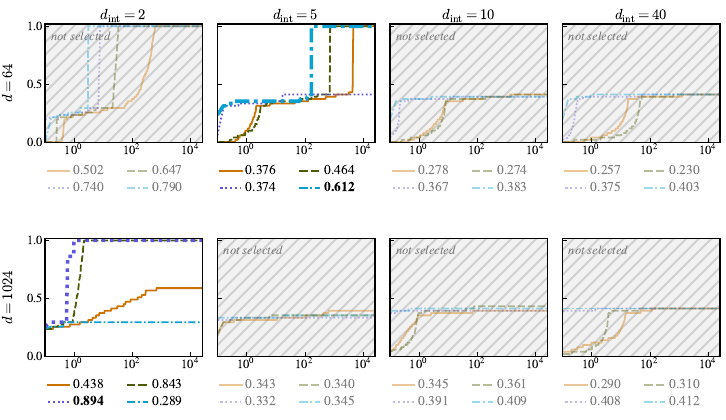}
\end{minipage}\par\bigskip

\noindent\begin{minipage}{\textwidth}
\textbf{f21~Gallagher's Gaussian 101-me peaks, embedded.}\label{fn:train:bbob_embedded:gallagher_101_peaks}
\textit{Base landscape:} Gallagher peaks \textperiodcentered{} multimodal \textperiodcentered{} non-separable \textperiodcentered{} selected: $d = 1024$: $d_{\mathrm{int}} = 5$.\par
\[
f(\mathbf{x}) = T_{\mathrm{osz}}\Bigl(10 - \max_{1\le i\le 101}w_i \exp\Bigl(-\frac{1}{2D}(\mathbf{x}-\mathbf{y}_i)^{\top}R^{\top}C_iR\, (\mathbf{x}-\mathbf{y}_i)\Bigr)\Bigr)^2 + f_{\mathrm{pen}}(\mathbf{x}) + f^{\mathrm{opt}}
\]
evaluated in $D = d_{\mathrm{int}}$ dimensions at the argument of Equation~\ref{M-eq:embedded}, with $w_1 = 10$ and $w_i = 1.1 + 8\frac{i-2}{99}$ for $i = 2, \dots, 101$; $C_i = \Lambda^{\alpha_i}/\alpha_i^{1/4}$, the diagonal of each $\Lambda^{\alpha_i}$ in an independent random order; $\alpha_1 = 1000$ and $\alpha_2, \dots, \alpha_{101}$ the values $1000^{2j/100}$, $j = 0, \dots, 99$, in random order; and $\mathbf{y}_1 = \mathbf{x}^{\mathrm{opt}}$, with $\mathbf{y}_2, \dots, \mathbf{y}_{101}$ uniform on $[-5, 5]^D$~\autocite{Hansen2009}. The report draws $\alpha_2, \dots, \alpha_{101}$ from $1000^{2j/99}$, $j = 0, \dots, 99$; the code divides by 100 instead of 99, so its largest $\alpha_i$ for $i \ge 2$ is $1000^{1.98}$ rather than $1000^2$.\par\smallskip
\noindent\includegraphics{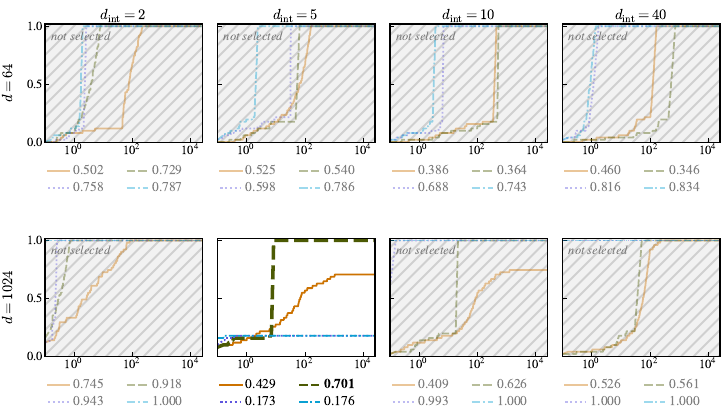}
\end{minipage}\par\bigskip

\noindent\begin{minipage}{\textwidth}
\textbf{f22~Gallagher's Gaussian 21-hi peaks, embedded.}\label{fn:train:bbob_embedded:gallagher_21_peaks}
\textit{Base landscape:} Gallagher peaks \textperiodcentered{} multimodal \textperiodcentered{} non-separable \textperiodcentered{} selected: $d = 64$: $d_{\mathrm{int}} = 40$.\par
\[
f(\mathbf{x}) = T_{\mathrm{osz}}\Bigl(10 - \max_{1\le i\le 21}w_i \exp\Bigl(-\frac{1}{2D}(\mathbf{x}-\mathbf{y}_i)^{\top}R^{\top}C_iR\, (\mathbf{x}-\mathbf{y}_i)\Bigr)\Bigr)^2 + f_{\mathrm{pen}}(\mathbf{x}) + f^{\mathrm{opt}}
\]
evaluated in $D = d_{\mathrm{int}}$ dimensions at the argument of Equation~\ref{M-eq:embedded}, with $w_1 = 10$ and $w_i = 1.1 + 8\frac{i-2}{19}$ for $i = 2, \dots, 21$; $C_i = \Lambda^{\alpha_i}/\alpha_i^{1/4}$, the diagonal of each $\Lambda^{\alpha_i}$ in an independent random order; $\alpha_1 = 1000^2$ and $\alpha_2, \dots, \alpha_{21}$ the values $1000^{2j/20}$, $j = 0, \dots, 19$, in random order; and $\mathbf{y}_1 = \mathbf{x}^{\mathrm{opt}}$, with $\mathbf{y}_2, \dots, \mathbf{y}_{21}$ uniform on $[-4.9, 4.9]^D$~\autocite{Hansen2009}. The report draws $\alpha_2, \dots, \alpha_{21}$ from $1000^{2j/19}$, $j = 0, \dots, 19$, and $\mathbf{y}_1$ from $[-3.92, 3.92]^D$; the code divides by 20 instead of 19, so its largest $\alpha_i$ for $i \ge 2$ is $1000^{1.9}$ rather than $1000^2$, and draws $\mathbf{y}_1$ from $[-4, 4]^D$.\par\smallskip
\noindent\includegraphics{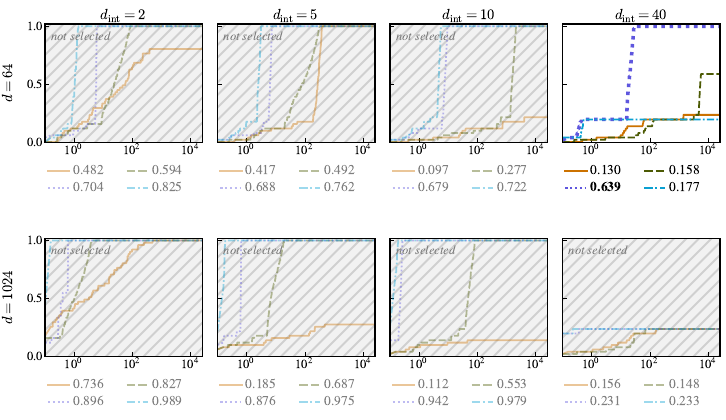}
\end{minipage}\par\bigskip

\noindent\begin{minipage}{\textwidth}
\textbf{f23~Katsuura, embedded.}\label{fn:train:bbob_embedded:katsuura}
\textit{Base landscape:} Katsuura \textperiodcentered{} multimodal \textperiodcentered{} non-separable \textperiodcentered{} selected: $d = 64$: $d_{\mathrm{int}} = 2, 5, 10, 40$; $d = 1024$: $d_{\mathrm{int}} = 2, 5, 10, 40$.\par
\[
f(\mathbf{x}) = \frac{10}{D^2}\prod_{i=1}^{D}\Bigl(1 + i\sum_{j=1}^{32} \frac{\lvert 2^j z_i - [2^j z_i]\rvert}{2^j}\Bigr)^{10/D^{1.2}} - \frac{10}{D^2} + f_{\mathrm{pen}}(\mathbf{x}) + f^{\mathrm{opt}}
\]
evaluated in $D = d_{\mathrm{int}}$ dimensions at the argument of Equation~\ref{M-eq:embedded}, with $\mathbf{z} = Q\Lambda^{100}R(\mathbf{x}-\mathbf{x}^{\mathrm{opt}})$ and $[\cdot]$ rounding to the nearest integer~\autocite{Hansen2009}.\par\smallskip
\noindent\includegraphics{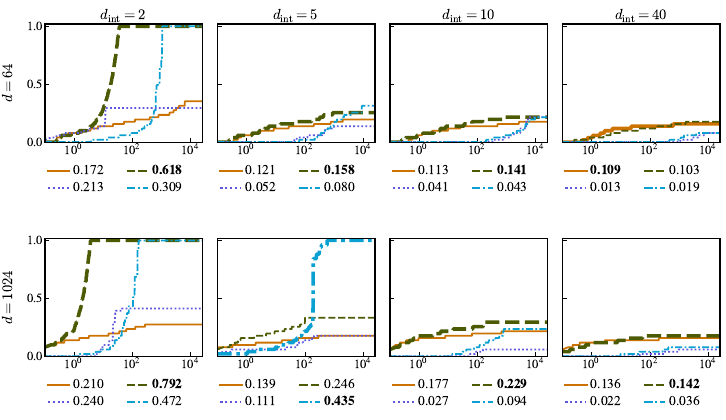}
\end{minipage}\par\bigskip

\subsection{BBOB-noisy}

\noindent\begin{minipage}{\textwidth}
\textbf{f108~Sphere with severe uniform noise.}\label{fn:train:bbob_noisy:bbob_noisy_f108}
\textit{Base landscape:} Sphere \textperiodcentered{} unimodal \textperiodcentered{} separable \textperiodcentered{} severe uniform noise \textperiodcentered{} selected: $d = 2, 3, 5, 10, 20, 40$.\par
\[
f(\mathbf{x}) = f_{\mathrm{UN}}\bigl(f_{\mathrm{S}}(\mathbf{x}),\,0.49 + 1/D,\,1\bigr) + 100\,f_{\mathrm{pen}}(\mathbf{x}) + f^{\mathrm{opt}}
\]
with $f_{\mathrm{S}}(\mathbf{x}) = \lVert\mathbf{z}\rVert^2$ and $\mathbf{z} = \mathbf{x}-\mathbf{x}^{\mathrm{opt}}$~\autocite{Hansen2009a}.\par\smallskip
\noindent\includegraphics{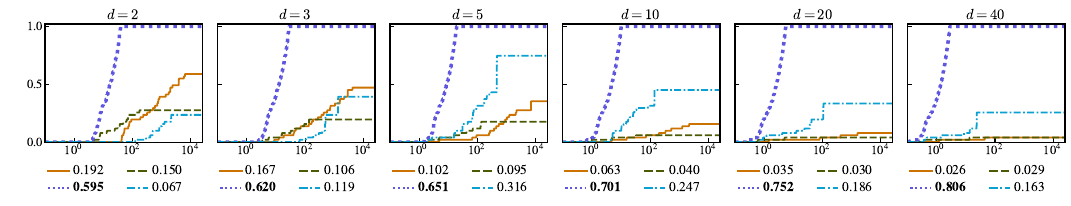}
\end{minipage}\par\bigskip

\noindent\begin{minipage}{\textwidth}
\textbf{f119~Different powers with severe Gaussian noise.}\label{fn:train:bbob_noisy:bbob_noisy_f119}
\textit{Base landscape:} Different powers \textperiodcentered{} unimodal \textperiodcentered{} non-separable \textperiodcentered{} severe Gaussian noise \textperiodcentered{} selected: $d = 2, 3, 5, 10, 20, 40$.\par
\[
f(\mathbf{x}) = f_{\mathrm{GN}}\bigl(f_{\mathrm{DP}}(\mathbf{x}),\,1\bigr) + 100\,f_{\mathrm{pen}}(\mathbf{x}) + f^{\mathrm{opt}}
\]
with $f_{\mathrm{DP}}(\mathbf{x}) = \sqrt{\sum_{i=1}^{D}\lvert z_i\rvert^{2+4\frac{i-1}{D-1}}}$ and $\mathbf{z} = R(\mathbf{x}-\mathbf{x}^{\mathrm{opt}})$~\autocite{Hansen2009a}.\par\smallskip
\noindent\includegraphics{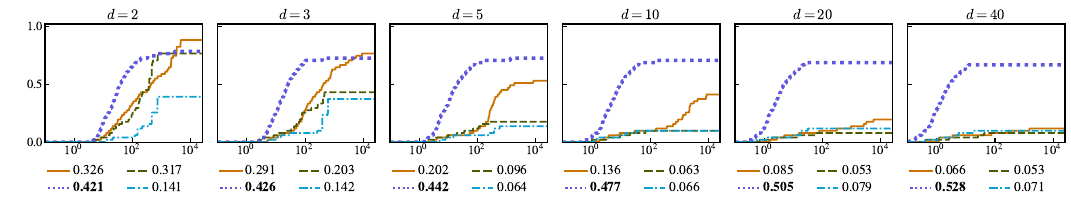}
\end{minipage}\par\bigskip

\noindent\begin{minipage}{\textwidth}
\textbf{f120~Different powers with severe uniform noise.}\label{fn:train:bbob_noisy:bbob_noisy_f120}
\textit{Base landscape:} Different powers \textperiodcentered{} unimodal \textperiodcentered{} non-separable \textperiodcentered{} severe uniform noise \textperiodcentered{} selected: $d = 2, 3, 5, 10, 20, 40$.\par
\[
f(\mathbf{x}) = f_{\mathrm{UN}}\bigl(f_{\mathrm{DP}}(\mathbf{x}),\,0.49 + 1/D,\,1\bigr) + 100\,f_{\mathrm{pen}}(\mathbf{x}) + f^{\mathrm{opt}}
\]
with $f_{\mathrm{DP}}(\mathbf{x}) = \sqrt{\sum_{i=1}^{D}\lvert z_i\rvert^{2+4\frac{i-1}{D-1}}}$ and $\mathbf{z} = R(\mathbf{x}-\mathbf{x}^{\mathrm{opt}})$~\autocite{Hansen2009a}.\par\smallskip
\noindent\includegraphics{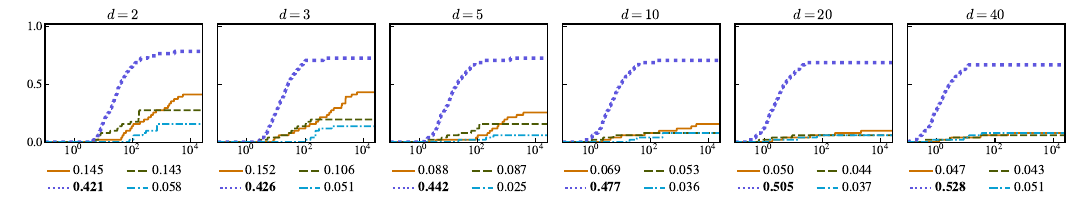}
\end{minipage}\par\bigskip

\noindent\begin{minipage}{\textwidth}
\textbf{f125~Griewank-Rosenbrock with severe Gaussian noise.}\label{fn:train:bbob_noisy:bbob_noisy_f125}
\textit{Base landscape:} Griewank-Rosenbrock (F8F2) \textperiodcentered{} multimodal \textperiodcentered{} non-separable \textperiodcentered{} severe Gaussian noise \textperiodcentered{} selected: $d = 2$.\par
\[
f(\mathbf{x}) = f_{\mathrm{GN}}\bigl(f_{\mathrm{GR}}(\mathbf{x}),\,1\bigr) + 100\,f_{\mathrm{pen}}(\mathbf{x}) + f^{\mathrm{opt}}
\]
with $f_{\mathrm{GR}}(\mathbf{x}) = 1 + \frac{1}{D-1}\sum_{i=1}^{D-1} \bigl(s_i/4000 - \cos s_i\bigr)$, $s_i = 100(z_i^2 - z_{i+1})^2 + (z_i - 1)^2$, and $\mathbf{z} = \max(1, \sqrt{D}/8)\,R(\mathbf{x}-\mathbf{x}^{\mathrm{opt}}) + 0.5$~\autocite{Hansen2009a}. The report and its reference code apply no shift, $\mathbf{z} = \max(1, \sqrt{D}/8)\,R\mathbf{x} + 0.5$. The shift by $\mathbf{x}^{\mathrm{opt}}$ moves the optimum to $\mathbf{x}^{\mathrm{opt}} + R^{\top}\mathbf{1}/\bigl(2\max(1, \sqrt{D}/8)\bigr)$, which can lie outside $[-5, 5]^D$.\par\smallskip
\noindent\includegraphics{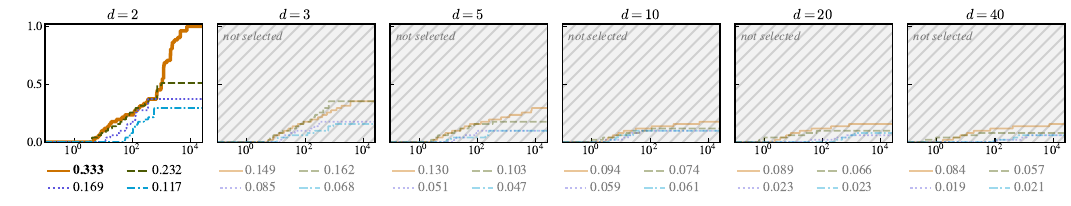}
\end{minipage}\par\bigskip

\noindent\begin{minipage}{\textwidth}
\textbf{f127~Griewank-Rosenbrock with severe Cauchy noise.}\label{fn:train:bbob_noisy:bbob_noisy_f127}
\textit{Base landscape:} Griewank-Rosenbrock (F8F2) \textperiodcentered{} multimodal \textperiodcentered{} non-separable \textperiodcentered{} severe Cauchy noise \textperiodcentered{} selected: $d = 2, 3$.\par
\[
f(\mathbf{x}) = f_{\mathrm{CN}}\bigl(f_{\mathrm{GR}}(\mathbf{x}),\,1,\,0.2\bigr) + 100\,f_{\mathrm{pen}}(\mathbf{x}) + f^{\mathrm{opt}}
\]
with $f_{\mathrm{GR}}(\mathbf{x}) = 1 + \frac{1}{D-1}\sum_{i=1}^{D-1} \bigl(s_i/4000 - \cos s_i\bigr)$, $s_i = 100(z_i^2 - z_{i+1})^2 + (z_i - 1)^2$, and $\mathbf{z} = \max(1, \sqrt{D}/8)\,R(\mathbf{x}-\mathbf{x}^{\mathrm{opt}}) + 0.5$~\autocite{Hansen2009a}. The report and its reference code apply no shift, $\mathbf{z} = \max(1, \sqrt{D}/8)\,R\mathbf{x} + 0.5$. The shift by $\mathbf{x}^{\mathrm{opt}}$ moves the optimum to $\mathbf{x}^{\mathrm{opt}} + R^{\top}\mathbf{1}/\bigl(2\max(1, \sqrt{D}/8)\bigr)$, which can lie outside $[-5, 5]^D$.\par\smallskip
\noindent\includegraphics{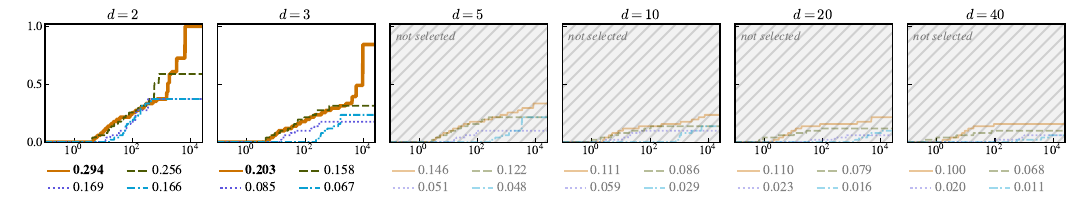}
\end{minipage}\par\bigskip

\noindent\begin{minipage}{\textwidth}
\textbf{f128~Gallagher peaks with severe Gaussian noise.}\label{fn:train:bbob_noisy:bbob_noisy_f128}
\textit{Base landscape:} Gallagher peaks \textperiodcentered{} multimodal \textperiodcentered{} non-separable \textperiodcentered{} severe Gaussian noise \textperiodcentered{} selected: $d = 2, 3, 5, 40$.\par
\[
f(\mathbf{x}) = f_{\mathrm{GN}}\bigl(f_{\mathrm{Gal}}(\mathbf{x}),\,1\bigr) + 100\,f_{\mathrm{pen}}(\mathbf{x}) + f^{\mathrm{opt}}
\]
with $f_{\mathrm{Gal}}(\mathbf{x}) = T_{\mathrm{osz}}\Bigl(10 - \max_{i=1,\dots,101} w_i\exp\bigl(-\tfrac{1}{2D}(\mathbf{x}-\mathbf{y}_i)^{\top}R^{\top}C_iR (\mathbf{x}-\mathbf{y}_i)\bigr)\Bigr)^2$; $w_1 = 10$ and $w_i = 1.1 + 8\frac{i-2}{99}$ for $i \geq 2$; $C_i = \Lambda^{\alpha_i}/\alpha_i^{1/4}$ with its diagonal randomly permuted, $\alpha_1 = 1000$ and $\alpha_2, \dots, \alpha_{101}$ the values $1000^{2j/100}$, $j = 0, \dots, 99$, in random order; and $\mathbf{y}_1 = \mathbf{x}^{\mathrm{opt}}$ and $\mathbf{y}_2, \dots, \mathbf{y}_{101}$ uniform on $[-5, 5]^D$~\autocite{Hansen2009a}. The report draws $\mathbf{y}_2, \dots, \mathbf{y}_{101}$ from $[-4.9, 4.9]^D$ and $\alpha_2, \dots, \alpha_{101}$ from $1000^{2j/99}$. The reference code agrees with the implementation on the first and with the report on the second.\par\smallskip
\noindent\includegraphics{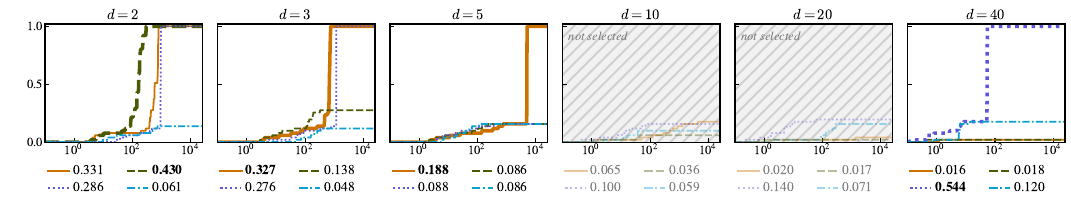}
\end{minipage}\par\bigskip

\noindent\begin{minipage}{\textwidth}
\textbf{f129~Gallagher peaks with severe uniform noise.}\label{fn:train:bbob_noisy:bbob_noisy_f129}
\textit{Base landscape:} Gallagher peaks \textperiodcentered{} multimodal \textperiodcentered{} non-separable \textperiodcentered{} severe uniform noise \textperiodcentered{} selected: $d = 3, 40$.\par
\[
f(\mathbf{x}) = f_{\mathrm{UN}}\bigl(f_{\mathrm{Gal}}(\mathbf{x}),\,0.49 + 1/D,\,1\bigr) + 100\,f_{\mathrm{pen}}(\mathbf{x}) + f^{\mathrm{opt}}
\]
with $f_{\mathrm{Gal}}(\mathbf{x}) = T_{\mathrm{osz}}\Bigl(10 - \max_{i=1,\dots,101} w_i\exp\bigl(-\tfrac{1}{2D}(\mathbf{x}-\mathbf{y}_i)^{\top}R^{\top}C_iR (\mathbf{x}-\mathbf{y}_i)\bigr)\Bigr)^2$; $w_1 = 10$ and $w_i = 1.1 + 8\frac{i-2}{99}$ for $i \geq 2$; $C_i = \Lambda^{\alpha_i}/\alpha_i^{1/4}$ with its diagonal randomly permuted, $\alpha_1 = 1000$ and $\alpha_2, \dots, \alpha_{101}$ the values $1000^{2j/100}$, $j = 0, \dots, 99$, in random order; and $\mathbf{y}_1 = \mathbf{x}^{\mathrm{opt}}$ and $\mathbf{y}_2, \dots, \mathbf{y}_{101}$ uniform on $[-5, 5]^D$~\autocite{Hansen2009a}. The report draws $\mathbf{y}_2, \dots, \mathbf{y}_{101}$ from $[-4.9, 4.9]^D$ and $\alpha_2, \dots, \alpha_{101}$ from $1000^{2j/99}$. The reference code agrees with the implementation on the first and with the report on the second.\par\smallskip
\noindent\includegraphics{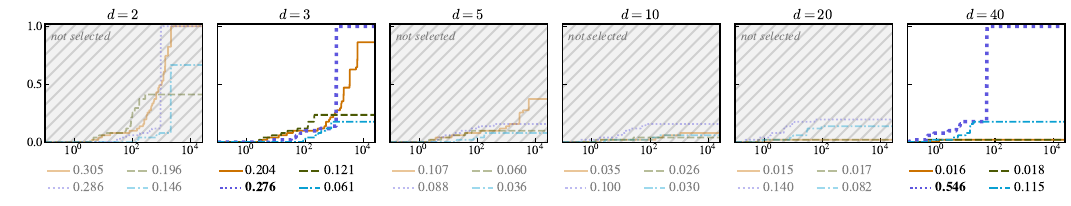}
\end{minipage}\par\bigskip

\noindent\begin{minipage}{\textwidth}
\textbf{f130~Gallagher peaks with severe Cauchy noise.}\label{fn:train:bbob_noisy:bbob_noisy_f130}
\textit{Base landscape:} Gallagher peaks \textperiodcentered{} multimodal \textperiodcentered{} non-separable \textperiodcentered{} severe Cauchy noise \textperiodcentered{} selected: $d = 5$.\par
\[
f(\mathbf{x}) = f_{\mathrm{CN}}\bigl(f_{\mathrm{Gal}}(\mathbf{x}),\,1,\,0.2\bigr) + 100\,f_{\mathrm{pen}}(\mathbf{x}) + f^{\mathrm{opt}}
\]
with $f_{\mathrm{Gal}}(\mathbf{x}) = T_{\mathrm{osz}}\Bigl(10 - \max_{i=1,\dots,101} w_i\exp\bigl(-\tfrac{1}{2D}(\mathbf{x}-\mathbf{y}_i)^{\top}R^{\top}C_iR (\mathbf{x}-\mathbf{y}_i)\bigr)\Bigr)^2$; $w_1 = 10$ and $w_i = 1.1 + 8\frac{i-2}{99}$ for $i \geq 2$; $C_i = \Lambda^{\alpha_i}/\alpha_i^{1/4}$ with its diagonal randomly permuted, $\alpha_1 = 1000$ and $\alpha_2, \dots, \alpha_{101}$ the values $1000^{2j/100}$, $j = 0, \dots, 99$, in random order; and $\mathbf{y}_1 = \mathbf{x}^{\mathrm{opt}}$ and $\mathbf{y}_2, \dots, \mathbf{y}_{101}$ uniform on $[-5, 5]^D$~\autocite{Hansen2009a}. The report draws $\mathbf{y}_2, \dots, \mathbf{y}_{101}$ from $[-4.9, 4.9]^D$ and $\alpha_2, \dots, \alpha_{101}$ from $1000^{2j/99}$. The reference code agrees with the implementation on the first and with the report on the second.\par\smallskip
\noindent\includegraphics{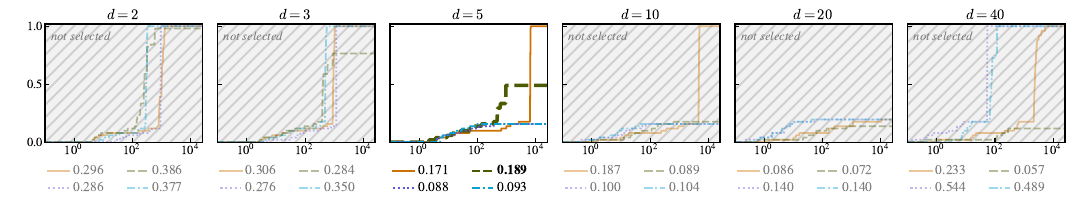}
\end{minipage}\par\bigskip

\subsection{CEC 2005}

\noindent\begin{minipage}{\textwidth}
\textbf{F1~Shifted sphere.}\label{fn:train:cec2005:f1}
\textit{Base landscape:} Sphere \textperiodcentered{} unimodal \textperiodcentered{} selected: $d = 10, 30, 50$.\par
\[
f(\mathbf{x}) = \sum_{i=1}^{D} z_i^2 + f^{\mathrm{opt}}
\]
with $\mathbf{z} = \mathbf{x} - \mathbf{o}$ on $[-100, 100]^D$~\autocite{Suganthan2005}.\par\smallskip
\noindent\includegraphics{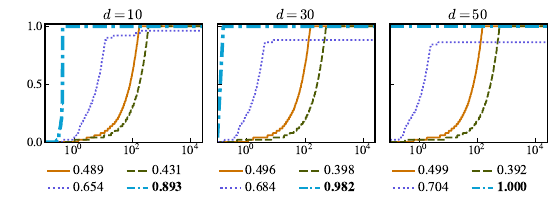}
\end{minipage}\par\bigskip

\noindent\begin{minipage}{\textwidth}
\textbf{F7~Shifted rotated Griewank's without bounds.}\label{fn:train:cec2005:f7}
\textit{Base landscape:} Griewank \textperiodcentered{} multimodal \textperiodcentered{} rotated \textperiodcentered{} selected: $d = 30, 50$.\par
\[
f(\mathbf{x}) = \sum_{i=1}^{D}\frac{z_i^2}{4000} - \prod_{i=1}^{D}\cos\Bigl(\frac{z_i}{\sqrt{i}}\Bigr) + 1 + f^{\mathrm{opt}}
\]
with $\mathbf{z} = M(\mathbf{x} - \mathbf{o})$ on $[0, 600]^D$, where $\mathbf{o}$ is drawn in $[-100, 0]^D$ and $M = (1 + 0.3\lvert\mathcal{N}(0,1)\rvert)\,M'$ is a random linear transformation $M'$ with condition number 3, scaled by a factor drawn once per instance. As in the report, the box only sets where runs start, and $\mathbf{o}$ lies outside it~\autocite{Suganthan2005}.\par\smallskip
\noindent\includegraphics{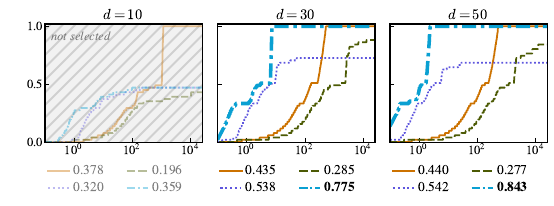}
\end{minipage}\par\bigskip

\subsection{CEC 2017}

\noindent\begin{minipage}{\textwidth}
\textbf{F3~Shifted and rotated Zakharov.}\label{fn:train:cec2017:cec2017_f3}
\textit{Base landscape:} Zakharov \textperiodcentered{} unimodal \textperiodcentered{} rotated \textperiodcentered{} selected: $d = 10, 30, 50$.\par
\[
f(\mathbf{x}) = \lVert\mathbf{z}\rVert^2 + \Bigl(\sum_{i=1}^{D} 0.5\,i\,z_i\Bigr)^2 + \Bigl(\sum_{i=1}^{D} 0.5\,i\,z_i\Bigr)^4 + f^{\mathrm{opt}}
\]
with $\mathbf{z} = R(\mathbf{x}-\mathbf{o})$ on $[-100, 100]^D$~\autocite{Awad2016}. The report weights every $z_i$ in the two sums by $0.5$; the reference code, followed here, weights it by $0.5\,i$.\par\smallskip
\noindent\includegraphics{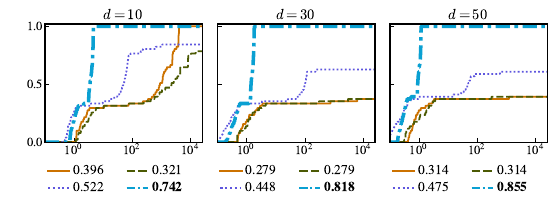}
\end{minipage}\par\bigskip

\section{Test Set}
\label{sec:test}

\noindent The test set holds 100 problems of 33 functions.

\subsection{BBOB}

\noindent\begin{minipage}{\textwidth}
\textbf{f2~Separable ellipsoid.}\label{fn:test:bbob:ellipsoid_seperable}
\textit{Base landscape:} Ellipsoid \textperiodcentered{} unimodal \textperiodcentered{} separable \textperiodcentered{} selected: $d = 5, 10, 20, 40$.\par
\[
f(\mathbf{x}) = \sum_{i=1}^{D}10^{6\frac{i-1}{D-1}}z_i^2 + f^{\mathrm{opt}}
\]
with $\mathbf{z} = T_{\mathrm{osz}}(\mathbf{x}-\mathbf{x}^{\mathrm{opt}})$~\autocite{Hansen2009}.\par\smallskip
\noindent\includegraphics{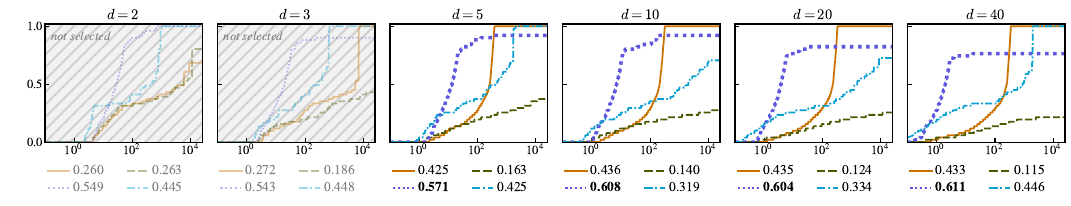}
\end{minipage}\par\bigskip

\noindent\begin{minipage}{\textwidth}
\textbf{f6~Attractive sector.}\label{fn:test:bbob:attractive_sector}
\textit{Base landscape:} Attractive sector \textperiodcentered{} unimodal \textperiodcentered{} non-separable \textperiodcentered{} selected: $d = 10$.\par
\[
f(\mathbf{x}) = T_{\mathrm{osz}}\Bigl(\sum_{i=1}^{D}(s_i z_i)^2\Bigr)^{0.9} + f^{\mathrm{opt}}
\]
with $\mathbf{z} = Q\Lambda^{10}R(\mathbf{x}-\mathbf{x}^{\mathrm{opt}})$, and $s_i = 100$ if $z_i x^{\mathrm{opt}}_i > 0$ and $s_i = 1$ otherwise~\autocite{Hansen2009}.\par\smallskip
\noindent\includegraphics{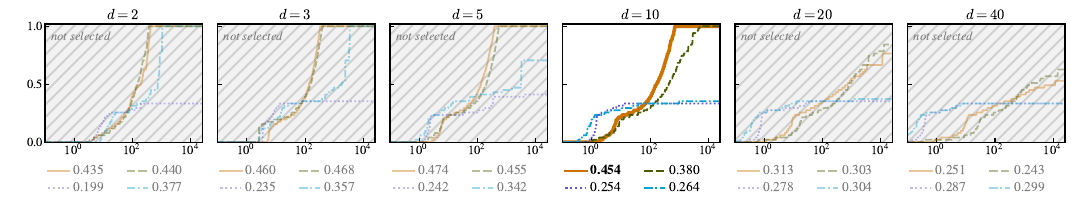}
\end{minipage}\par\bigskip

\noindent\begin{minipage}{\textwidth}
\textbf{f7~Step ellipsoid.}\label{fn:test:bbob:step_ellipsoid}
\textit{Base landscape:} Step ellipsoid \textperiodcentered{} unimodal \textperiodcentered{} non-separable \textperiodcentered{} selected: $d = 2, 3, 5$.\par
\[
f(\mathbf{x}) = 0.1\max\Bigl(\lvert\hat z_1\rvert/10^{4},\, \sum_{i=1}^{D}10^{2\frac{i-1}{D-1}}z_i^2\Bigr) + f_{\mathrm{pen}}(\mathbf{x}) + f^{\mathrm{opt}}
\]
with $\hat{\mathbf{z}} = \Lambda^{10}R(\mathbf{x}-\mathbf{x}^{\mathrm{opt}})$, $\tilde z_i = \lfloor 0.5 + \hat z_i\rfloor$ if $\lvert\hat z_i\rvert > 0.5$ and $\tilde z_i = \lfloor 0.5 + 10\hat z_i\rfloor/10$ otherwise, and $\mathbf{z} = Q\tilde{\mathbf{z}}$~\autocite{Hansen2009}.\par\smallskip
\noindent\includegraphics{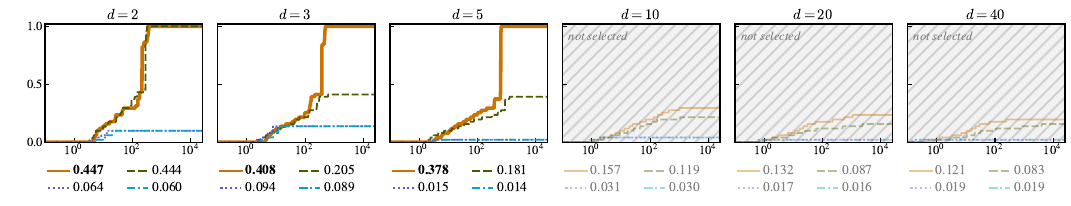}
\end{minipage}\par\bigskip

\noindent\begin{minipage}{\textwidth}
\textbf{f9~Rosenbrock, rotated.}\label{fn:test:bbob:rosenbrock_rotated}
\textit{Base landscape:} Rosenbrock \textperiodcentered{} unimodal \textperiodcentered{} non-separable \textperiodcentered{} selected: $d = 40$.\par
\[
f(\mathbf{x}) = \sum_{i=1}^{D-1}\Bigl(100\bigl(z_i^2 - z_{i+1}\bigr)^2 + (z_i - 1)^2\Bigr) + f^{\mathrm{opt}}
\]
with $\mathbf{z} = \max(1, \sqrt{D}/8)\,R^{\top}(\mathbf{x}-\mathbf{x}^{\mathrm{opt}}) + 0.5$~\autocite{Hansen2009}. The report has no shift here, $\mathbf{z} = \max(1, \sqrt{D}/8)R\mathbf{x} + 0.5$; the code also subtracts the sampled $\mathbf{x}^{\mathrm{opt}}$, so the minimum lies at $\mathbf{x}^{\mathrm{opt}} + R\mathbf{1}/(2\max(1, \sqrt{D}/8))$, not at $\mathbf{x}^{\mathrm{opt}}$, and can fall outside $[-5, 5]^D$.\par\smallskip
\noindent\includegraphics{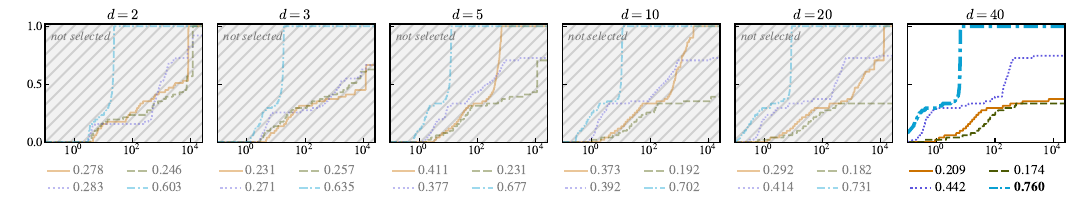}
\end{minipage}\par\bigskip

\noindent\begin{minipage}{\textwidth}
\textbf{f16~Weierstrass.}\label{fn:test:bbob:weierstrass}
\textit{Base landscape:} Weierstrass \textperiodcentered{} multimodal \textperiodcentered{} non-separable \textperiodcentered{} selected: $d = 2, 3, 5$.\par
\[
f(\mathbf{x}) = 10\Bigl(\frac{1}{D}\sum_{i=1}^{D}\sum_{k=0}^{11} 2^{-k}\cos\bigl(2\pi 3^k(z_i + 1/2)\bigr) - f_0\Bigr)^3 + \frac{10}{D}\,f_{\mathrm{pen}}(\mathbf{x}) + f^{\mathrm{opt}}
\]
with $\mathbf{z} = R\,\Lambda^{1/100}Q\, T_{\mathrm{osz}}\bigl(R(\mathbf{x}-\mathbf{x}^{\mathrm{opt}})\bigr)$ and $f_0 = \sum_{k=0}^{11}2^{-k}\cos(\pi 3^k)$~\autocite{Hansen2009}.\par\smallskip
\noindent\includegraphics{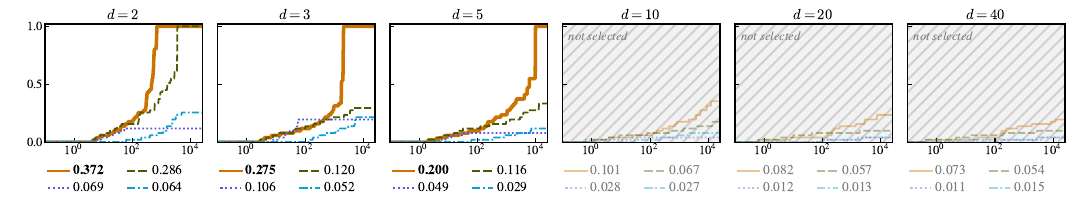}
\end{minipage}\par\bigskip

\noindent\begin{minipage}{\textwidth}
\textbf{f17~Schaffer F7, condition 10.}\label{fn:test:bbob:schaffer_f7_condition_10}
\textit{Base landscape:} Schaffer F7 \textperiodcentered{} multimodal \textperiodcentered{} non-separable \textperiodcentered{} selected: $d = 2, 3, 5$.\par
\[
f(\mathbf{x}) = \Bigl(\frac{1}{D-1}\sum_{i=1}^{D-1} \bigl(\sqrt{s_i} + \sqrt{s_i}\sin^2(50\,s_i^{1/5})\bigr)\Bigr)^2 + 10\,f_{\mathrm{pen}}(\mathbf{x}) + f^{\mathrm{opt}}
\]
with $s_i = \sqrt{z_i^2 + z_{i+1}^2}$ and $\mathbf{z} = \Lambda^{10}Q\, T_{\mathrm{asy}}^{0.5}\bigl(R(\mathbf{x}-\mathbf{x}^{\mathrm{opt}})\bigr)$~\autocite{Hansen2009}.\par\smallskip
\noindent\includegraphics{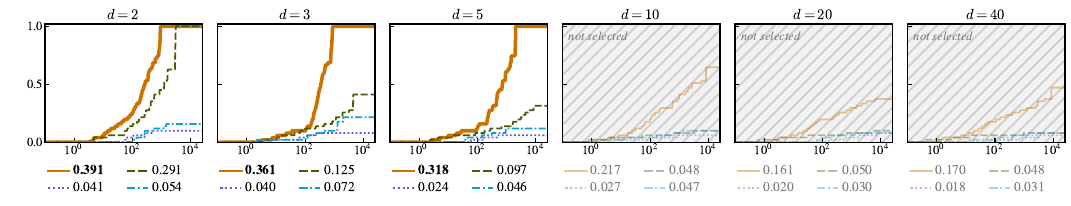}
\end{minipage}\par\bigskip

\noindent\begin{minipage}{\textwidth}
\textbf{f18~Schaffer F7, condition 1000.}\label{fn:test:bbob:schaffer_f7_condition_1000}
\textit{Base landscape:} Schaffer F7 \textperiodcentered{} multimodal \textperiodcentered{} non-separable \textperiodcentered{} selected: $d = 3$.\par
\[
f(\mathbf{x}) = \Bigl(\frac{1}{D-1}\sum_{i=1}^{D-1} \bigl(\sqrt{s_i} + \sqrt{s_i}\sin^2(50\,s_i^{1/5})\bigr)\Bigr)^2 + 10\,f_{\mathrm{pen}}(\mathbf{x}) + f^{\mathrm{opt}}
\]
with $s_i = \sqrt{z_i^2 + z_{i+1}^2}$ and $\mathbf{z} = \Lambda^{1000}Q\, T_{\mathrm{asy}}^{0.5}\bigl(R(\mathbf{x}-\mathbf{x}^{\mathrm{opt}})\bigr)$~\autocite{Hansen2009}.\par\smallskip
\noindent\includegraphics{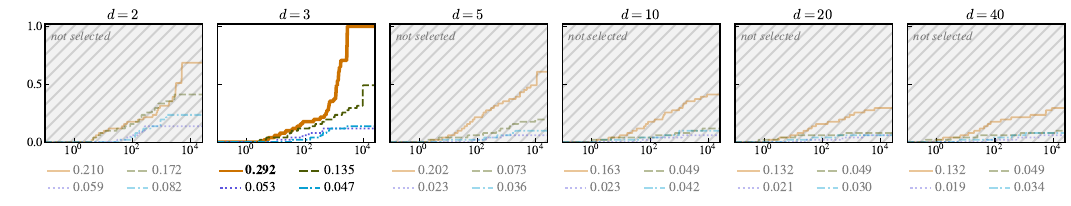}
\end{minipage}\par\bigskip

\subsection{BBOB-embedded}

\noindent\begin{minipage}{\textwidth}
\textbf{f6~Attractive sector, embedded.}\label{fn:test:bbob_embedded:attractive_sector}
\textit{Base landscape:} Attractive sector \textperiodcentered{} unimodal \textperiodcentered{} non-separable \textperiodcentered{} selected: $d = 64$: $d_{\mathrm{int}} = 10$; $d = 1024$: $d_{\mathrm{int}} = 10, 40$.\par
\[
f(\mathbf{x}) = T_{\mathrm{osz}}\Bigl(\sum_{i=1}^{D}(s_i z_i)^2\Bigr)^{0.9} + f^{\mathrm{opt}}
\]
evaluated in $D = d_{\mathrm{int}}$ dimensions at the argument of Equation~\ref{M-eq:embedded}, with $\mathbf{z} = Q\Lambda^{10}R(\mathbf{x}-\mathbf{x}^{\mathrm{opt}})$, and $s_i = 100$ if $z_i x^{\mathrm{opt}}_i > 0$ and $s_i = 1$ otherwise~\autocite{Hansen2009}.\par\smallskip
\noindent\includegraphics{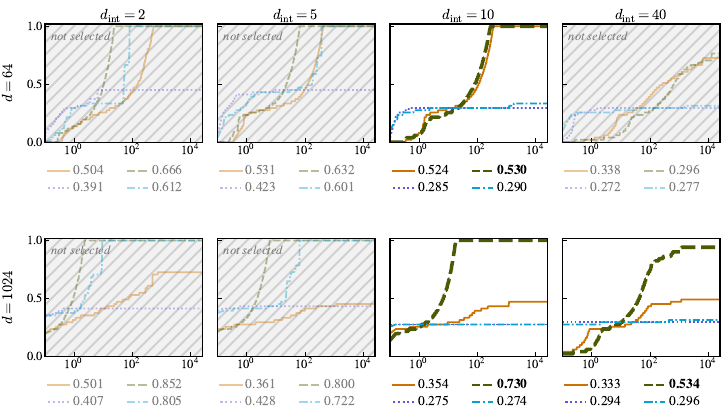}
\end{minipage}\par\bigskip

\noindent\begin{minipage}{\textwidth}
\textbf{f7~Step ellipsoid, embedded.}\label{fn:test:bbob_embedded:step_ellipsoid}
\textit{Base landscape:} Step ellipsoid \textperiodcentered{} unimodal \textperiodcentered{} non-separable \textperiodcentered{} selected: $d = 64$: $d_{\mathrm{int}} = 2, 5, 10$; $d = 1024$: $d_{\mathrm{int}} = 2, 5, 40$.\par
\[
f(\mathbf{x}) = 0.1\max\Bigl(\lvert\hat z_1\rvert/10^{4},\, \sum_{i=1}^{D}10^{2\frac{i-1}{D-1}}z_i^2\Bigr) + f_{\mathrm{pen}}(\mathbf{x}) + f^{\mathrm{opt}}
\]
evaluated in $D = d_{\mathrm{int}}$ dimensions at the argument of Equation~\ref{M-eq:embedded}, with $\hat{\mathbf{z}} = \Lambda^{10}R(\mathbf{x}-\mathbf{x}^{\mathrm{opt}})$, $\tilde z_i = \lfloor 0.5 + \hat z_i\rfloor$ if $\lvert\hat z_i\rvert > 0.5$ and $\tilde z_i = \lfloor 0.5 + 10\hat z_i\rfloor/10$ otherwise, and $\mathbf{z} = Q\tilde{\mathbf{z}}$~\autocite{Hansen2009}.\par\smallskip
\noindent\includegraphics{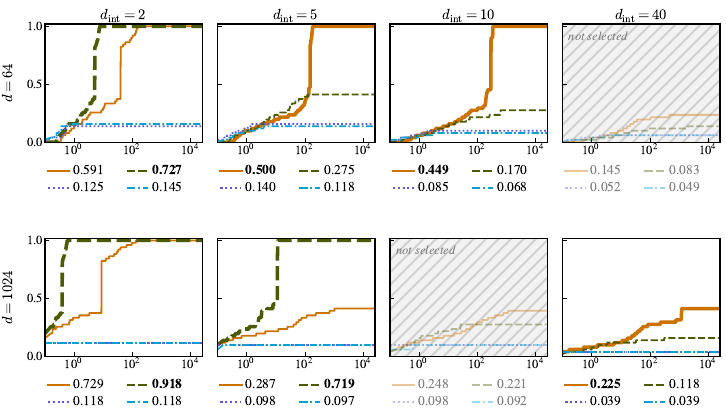}
\end{minipage}\par\bigskip

\noindent\begin{minipage}{\textwidth}
\textbf{f8~Rosenbrock, original, embedded.}\label{fn:test:bbob_embedded:rosenbrock}
\textit{Base landscape:} Rosenbrock \textperiodcentered{} unimodal \textperiodcentered{} non-separable \textperiodcentered{} selected: $d = 64$: $d_{\mathrm{int}} = 10, 40$; $d = 1024$: $d_{\mathrm{int}} = 5, 10, 40$.\par
\[
f(\mathbf{x}) = \sum_{i=1}^{D-1}\Bigl(100\bigl(z_i^2 - z_{i+1}\bigr)^2 + (z_i - 1)^2\Bigr) + f^{\mathrm{opt}}
\]
evaluated in $D = d_{\mathrm{int}}$ dimensions at the argument of Equation~\ref{M-eq:embedded}, with $\mathbf{z} = \max(1, \sqrt{D}/8)(\mathbf{x}-\mathbf{x}^{\mathrm{opt}}) + 1$~\autocite{Hansen2009}.\par\smallskip
\noindent\includegraphics{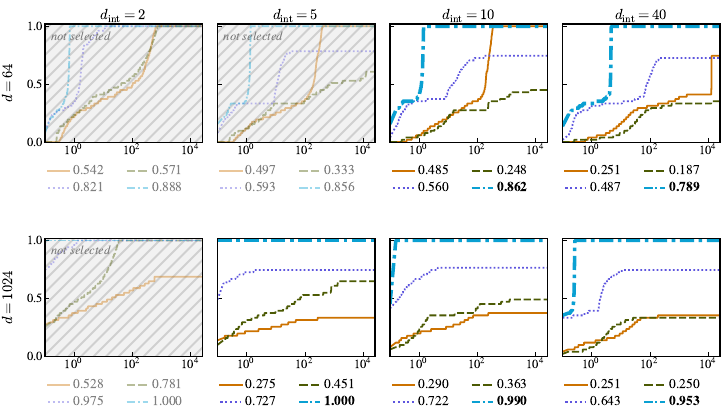}
\end{minipage}\par\bigskip

\noindent\begin{minipage}{\textwidth}
\textbf{f9~Rosenbrock, rotated, embedded.}\label{fn:test:bbob_embedded:rosenbrock_rotated}
\textit{Base landscape:} Rosenbrock \textperiodcentered{} unimodal \textperiodcentered{} non-separable \textperiodcentered{} selected: $d = 64$: $d_{\mathrm{int}} = 10$; $d = 1024$: $d_{\mathrm{int}} = 5, 10, 40$.\par
\[
f(\mathbf{x}) = \sum_{i=1}^{D-1}\Bigl(100\bigl(z_i^2 - z_{i+1}\bigr)^2 + (z_i - 1)^2\Bigr) + f^{\mathrm{opt}}
\]
evaluated in $D = d_{\mathrm{int}}$ dimensions at the argument of Equation~\ref{M-eq:embedded}, with $\mathbf{z} = \max(1, \sqrt{D}/8)\,R^{\top}(\mathbf{x}-\mathbf{x}^{\mathrm{opt}}) + 0.5$~\autocite{Hansen2009}. The report has no shift here, $\mathbf{z} = \max(1, \sqrt{D}/8)R\mathbf{x} + 0.5$; the code also subtracts the sampled $\mathbf{x}^{\mathrm{opt}}$, so the minimum lies at $\mathbf{x}^{\mathrm{opt}} + R\mathbf{1}/(2\max(1, \sqrt{D}/8))$, not at $\mathbf{x}^{\mathrm{opt}}$, and can fall outside $[-5, 5]^D$.\par\smallskip
\noindent\includegraphics{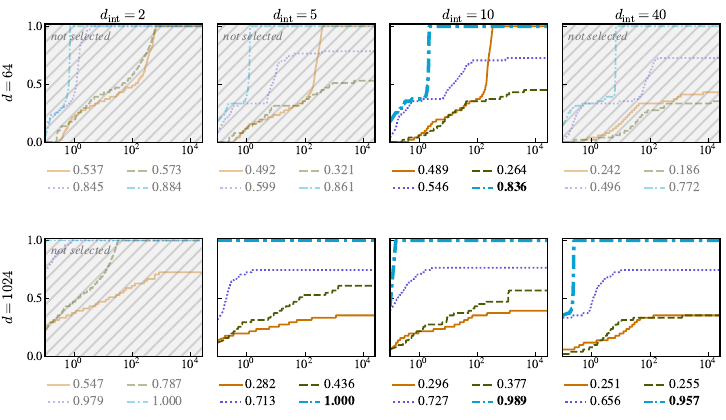}
\end{minipage}\par\bigskip

\noindent\begin{minipage}{\textwidth}
\textbf{f12~Bent cigar, embedded.}\label{fn:test:bbob_embedded:bent_cigar}
\textit{Base landscape:} Bent cigar \textperiodcentered{} unimodal \textperiodcentered{} non-separable \textperiodcentered{} selected: $d = 64$: $d_{\mathrm{int}} = 5, 40$; $d = 1024$: $d_{\mathrm{int}} = 5, 10, 40$.\par
\[
f(\mathbf{x}) = z_1^2 + 10^6\sum_{i=2}^{D}z_i^2 + f^{\mathrm{opt}}
\]
evaluated in $D = d_{\mathrm{int}}$ dimensions at the argument of Equation~\ref{M-eq:embedded}, with $\mathbf{z} = R\,T_{\mathrm{asy}}^{0.5}\bigl(R(\mathbf{x}-\mathbf{x}^{\mathrm{opt}})\bigr)$~\autocite{Hansen2009}.\par\smallskip
\noindent\includegraphics{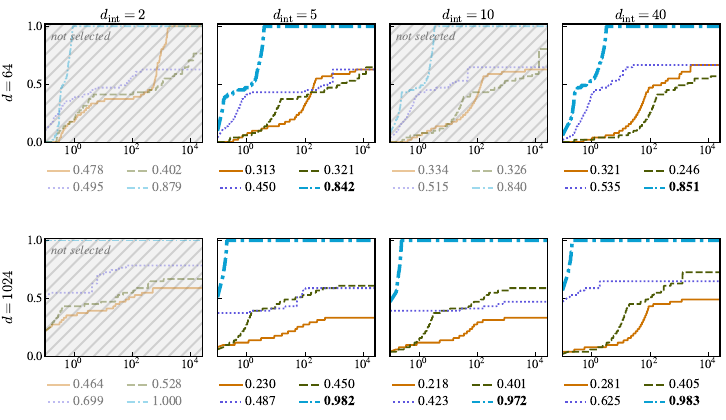}
\end{minipage}\par\bigskip

\noindent\begin{minipage}{\textwidth}
\textbf{f16~Weierstrass, embedded.}\label{fn:test:bbob_embedded:weierstrass}
\textit{Base landscape:} Weierstrass \textperiodcentered{} multimodal \textperiodcentered{} non-separable \textperiodcentered{} selected: $d = 64$: $d_{\mathrm{int}} = 2, 5, 10$; $d = 1024$: $d_{\mathrm{int}} = 2, 5$.\par
\[
f(\mathbf{x}) = 10\Bigl(\frac{1}{D}\sum_{i=1}^{D}\sum_{k=0}^{11} 2^{-k}\cos\bigl(2\pi 3^k(z_i + 1/2)\bigr) - f_0\Bigr)^3 + \frac{10}{D}\,f_{\mathrm{pen}}(\mathbf{x}) + f^{\mathrm{opt}}
\]
evaluated in $D = d_{\mathrm{int}}$ dimensions at the argument of Equation~\ref{M-eq:embedded}, with $\mathbf{z} = R\,\Lambda^{1/100}Q\, T_{\mathrm{osz}}\bigl(R(\mathbf{x}-\mathbf{x}^{\mathrm{opt}})\bigr)$ and $f_0 = \sum_{k=0}^{11}2^{-k}\cos(\pi 3^k)$~\autocite{Hansen2009}.\par\smallskip
\noindent\includegraphics{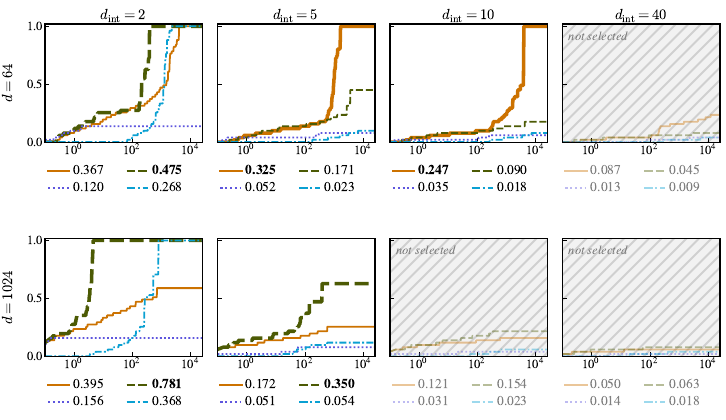}
\end{minipage}\par\bigskip

\noindent\begin{minipage}{\textwidth}
\textbf{f17~Schaffer F7, condition 10, embedded.}\label{fn:test:bbob_embedded:schaffer_f7_condition_10}
\textit{Base landscape:} Schaffer F7 \textperiodcentered{} multimodal \textperiodcentered{} non-separable \textperiodcentered{} selected: $d = 64$: $d_{\mathrm{int}} = 2, 5, 10$; $d = 1024$: $d_{\mathrm{int}} = 2, 5$.\par
\[
f(\mathbf{x}) = \Bigl(\frac{1}{D-1}\sum_{i=1}^{D-1} \bigl(\sqrt{s_i} + \sqrt{s_i}\sin^2(50\,s_i^{1/5})\bigr)\Bigr)^2 + 10\,f_{\mathrm{pen}}(\mathbf{x}) + f^{\mathrm{opt}}
\]
evaluated in $D = d_{\mathrm{int}}$ dimensions at the argument of Equation~\ref{M-eq:embedded}, with $s_i = \sqrt{z_i^2 + z_{i+1}^2}$ and $\mathbf{z} = \Lambda^{10}Q\, T_{\mathrm{asy}}^{0.5}\bigl(R(\mathbf{x}-\mathbf{x}^{\mathrm{opt}})\bigr)$~\autocite{Hansen2009}.\par\smallskip
\noindent\includegraphics{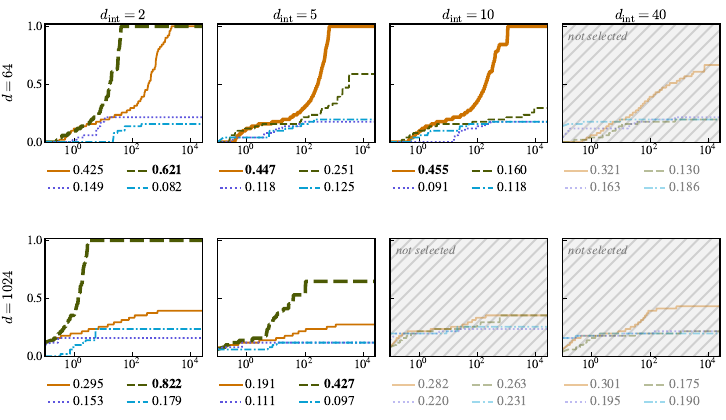}
\end{minipage}\par\bigskip

\noindent\begin{minipage}{\textwidth}
\textbf{f18~Schaffer F7, condition 1000, embedded.}\label{fn:test:bbob_embedded:schaffer_f7_condition_1000}
\textit{Base landscape:} Schaffer F7 \textperiodcentered{} multimodal \textperiodcentered{} non-separable \textperiodcentered{} selected: $d = 64$: $d_{\mathrm{int}} = 2, 5, 10$; $d = 1024$: $d_{\mathrm{int}} = 2, 5$.\par
\[
f(\mathbf{x}) = \Bigl(\frac{1}{D-1}\sum_{i=1}^{D-1} \bigl(\sqrt{s_i} + \sqrt{s_i}\sin^2(50\,s_i^{1/5})\bigr)\Bigr)^2 + 10\,f_{\mathrm{pen}}(\mathbf{x}) + f^{\mathrm{opt}}
\]
evaluated in $D = d_{\mathrm{int}}$ dimensions at the argument of Equation~\ref{M-eq:embedded}, with $s_i = \sqrt{z_i^2 + z_{i+1}^2}$ and $\mathbf{z} = \Lambda^{1000}Q\, T_{\mathrm{asy}}^{0.5}\bigl(R(\mathbf{x}-\mathbf{x}^{\mathrm{opt}})\bigr)$~\autocite{Hansen2009}.\par\smallskip
\noindent\includegraphics{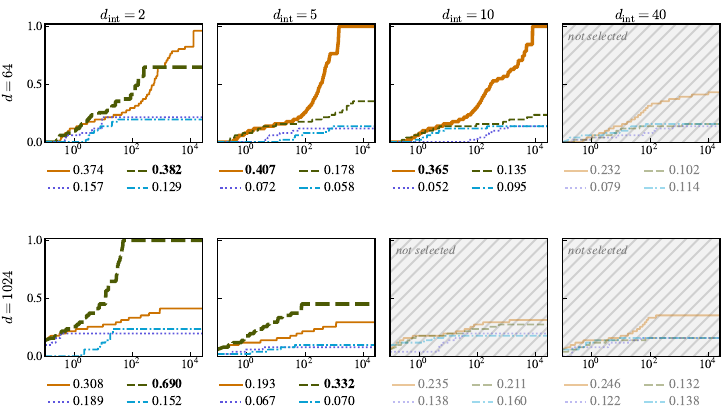}
\end{minipage}\par\bigskip

\subsection{BBOB-noisy}

\noindent\begin{minipage}{\textwidth}
\textbf{f104~Rosenbrock with moderate Gaussian noise.}\label{fn:test:bbob_noisy:bbob_noisy_f104}
\textit{Base landscape:} Rosenbrock \textperiodcentered{} unimodal \textperiodcentered{} non-separable \textperiodcentered{} moderate Gaussian noise \textperiodcentered{} selected: $d = 40$.\par
\[
f(\mathbf{x}) = f_{\mathrm{GN}}\bigl(f_{\mathrm{Ros}}(\mathbf{x}),\,0.01\bigr) + 100\,f_{\mathrm{pen}}(\mathbf{x}) + f^{\mathrm{opt}}
\]
with $f_{\mathrm{Ros}}(\mathbf{x}) = \sum_{i=1}^{D-1} \bigl(100(z_i^2 - z_{i+1})^2 + (z_i - 1)^2\bigr)$ and $\mathbf{z} = \max(1, \sqrt{D}/8)\,(\mathbf{x}-\mathbf{x}^{\mathrm{opt}}) + 1$~\autocite{Hansen2009a}.\par\smallskip
\noindent\includegraphics{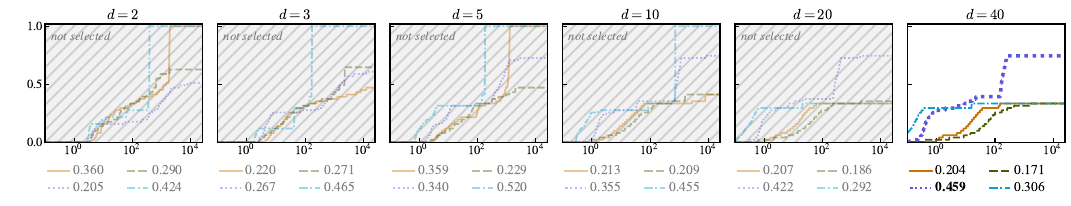}
\end{minipage}\par\bigskip

\noindent\begin{minipage}{\textwidth}
\textbf{f105~Rosenbrock with moderate uniform noise.}\label{fn:test:bbob_noisy:bbob_noisy_f105}
\textit{Base landscape:} Rosenbrock \textperiodcentered{} unimodal \textperiodcentered{} non-separable \textperiodcentered{} moderate uniform noise \textperiodcentered{} selected: $d = 40$.\par
\[
f(\mathbf{x}) = f_{\mathrm{UN}}\bigl(f_{\mathrm{Ros}}(\mathbf{x}),\, 0.01(0.49 + 1/D),\,0.01\bigr) + 100\,f_{\mathrm{pen}}(\mathbf{x}) + f^{\mathrm{opt}}
\]
with $f_{\mathrm{Ros}}(\mathbf{x}) = \sum_{i=1}^{D-1} \bigl(100(z_i^2 - z_{i+1})^2 + (z_i - 1)^2\bigr)$ and $\mathbf{z} = \max(1, \sqrt{D}/8)\,(\mathbf{x}-\mathbf{x}^{\mathrm{opt}}) + 1$~\autocite{Hansen2009a}.\par\smallskip
\noindent\includegraphics{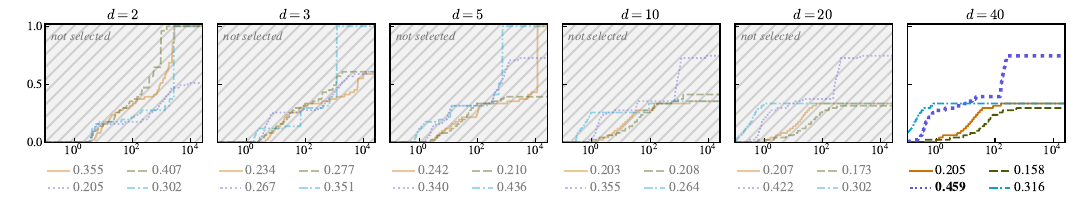}
\end{minipage}\par\bigskip

\noindent\begin{minipage}{\textwidth}
\textbf{f110~Rosenbrock with severe Gaussian noise.}\label{fn:test:bbob_noisy:bbob_noisy_f110}
\textit{Base landscape:} Rosenbrock \textperiodcentered{} unimodal \textperiodcentered{} non-separable \textperiodcentered{} severe Gaussian noise \textperiodcentered{} selected: $d = 5, 10, 20, 40$.\par
\[
f(\mathbf{x}) = f_{\mathrm{GN}}\bigl(f_{\mathrm{Ros}}(\mathbf{x}),\,1\bigr) + 100\,f_{\mathrm{pen}}(\mathbf{x}) + f^{\mathrm{opt}}
\]
with $f_{\mathrm{Ros}}(\mathbf{x}) = \sum_{i=1}^{D-1} \bigl(100(z_i^2 - z_{i+1})^2 + (z_i - 1)^2\bigr)$ and $\mathbf{z} = \max(1, \sqrt{D}/8)\,(\mathbf{x}-\mathbf{x}^{\mathrm{opt}}) + 1$~\autocite{Hansen2009a}.\par\smallskip
\noindent\includegraphics{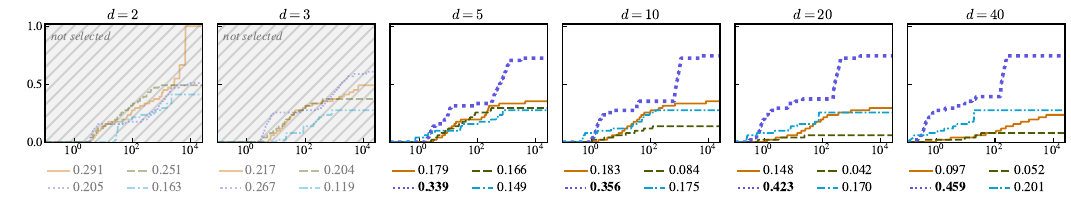}
\end{minipage}\par\bigskip

\noindent\begin{minipage}{\textwidth}
\textbf{f111~Rosenbrock with severe uniform noise.}\label{fn:test:bbob_noisy:bbob_noisy_f111}
\textit{Base landscape:} Rosenbrock \textperiodcentered{} unimodal \textperiodcentered{} non-separable \textperiodcentered{} severe uniform noise \textperiodcentered{} selected: $d = 5, 10, 20, 40$.\par
\[
f(\mathbf{x}) = f_{\mathrm{UN}}\bigl(f_{\mathrm{Ros}}(\mathbf{x}),\,0.49 + 1/D,\,1\bigr) + 100\,f_{\mathrm{pen}}(\mathbf{x}) + f^{\mathrm{opt}}
\]
with $f_{\mathrm{Ros}}(\mathbf{x}) = \sum_{i=1}^{D-1} \bigl(100(z_i^2 - z_{i+1})^2 + (z_i - 1)^2\bigr)$ and $\mathbf{z} = \max(1, \sqrt{D}/8)\,(\mathbf{x}-\mathbf{x}^{\mathrm{opt}}) + 1$~\autocite{Hansen2009a}.\par\smallskip
\noindent\includegraphics{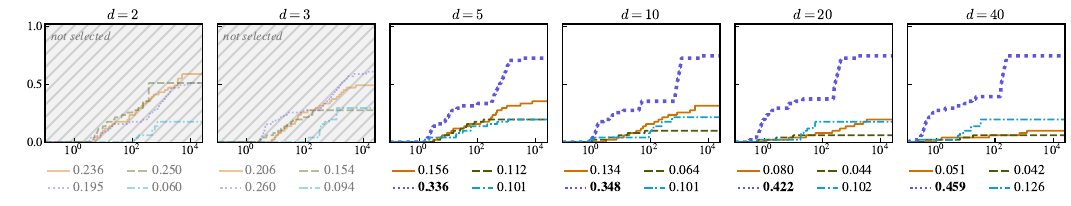}
\end{minipage}\par\bigskip

\noindent\begin{minipage}{\textwidth}
\textbf{f113~Step ellipsoid with severe Gaussian noise.}\label{fn:test:bbob_noisy:bbob_noisy_f113}
\textit{Base landscape:} Step ellipsoid \textperiodcentered{} unimodal \textperiodcentered{} non-separable \textperiodcentered{} severe Gaussian noise \textperiodcentered{} selected: $d = 2, 3$.\par
\[
f(\mathbf{x}) = f_{\mathrm{GN}}\bigl(f_{\mathrm{SE}}(\mathbf{x}),\,1\bigr) + 100\,f_{\mathrm{pen}}(\mathbf{x}) + f^{\mathrm{opt}}
\]
with $f_{\mathrm{SE}}(\mathbf{x}) = 0.1\max\bigl(\lvert\hat z_1\rvert/10^{4},\, \sum_{i=1}^{D}10^{2\frac{i-1}{D-1}}z_i^2\bigr)$, $\hat{\mathbf{z}} = \Lambda^{10}R(\mathbf{x}-\mathbf{x}^{\mathrm{opt}})$, $\tilde z_i = \lfloor 0.5 + \hat z_i\rfloor$ if $\lvert\hat z_i\rvert > 0.5$ and $\tilde z_i = \lfloor 0.5 + 10\hat z_i\rfloor/10$ otherwise, and $\mathbf{z} = Q\tilde{\mathbf{z}}$~\autocite{Hansen2009a}.\par\smallskip
\noindent\includegraphics{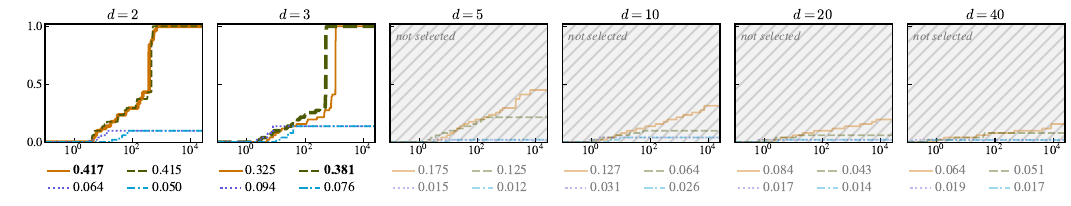}
\end{minipage}\par\bigskip

\noindent\begin{minipage}{\textwidth}
\textbf{f114~Step ellipsoid with severe uniform noise.}\label{fn:test:bbob_noisy:bbob_noisy_f114}
\textit{Base landscape:} Step ellipsoid \textperiodcentered{} unimodal \textperiodcentered{} non-separable \textperiodcentered{} severe uniform noise \textperiodcentered{} selected: $d = 2$.\par
\[
f(\mathbf{x}) = f_{\mathrm{UN}}\bigl(f_{\mathrm{SE}}(\mathbf{x}),\,0.49 + 1/D,\,1\bigr) + 100\,f_{\mathrm{pen}}(\mathbf{x}) + f^{\mathrm{opt}}
\]
with $f_{\mathrm{SE}}(\mathbf{x}) = 0.1\max\bigl(\lvert\hat z_1\rvert/10^{4},\, \sum_{i=1}^{D}10^{2\frac{i-1}{D-1}}z_i^2\bigr)$, $\hat{\mathbf{z}} = \Lambda^{10}R(\mathbf{x}-\mathbf{x}^{\mathrm{opt}})$, $\tilde z_i = \lfloor 0.5 + \hat z_i\rfloor$ if $\lvert\hat z_i\rvert > 0.5$ and $\tilde z_i = \lfloor 0.5 + 10\hat z_i\rfloor/10$ otherwise, and $\mathbf{z} = Q\tilde{\mathbf{z}}$~\autocite{Hansen2009a}.\par\smallskip
\noindent\includegraphics{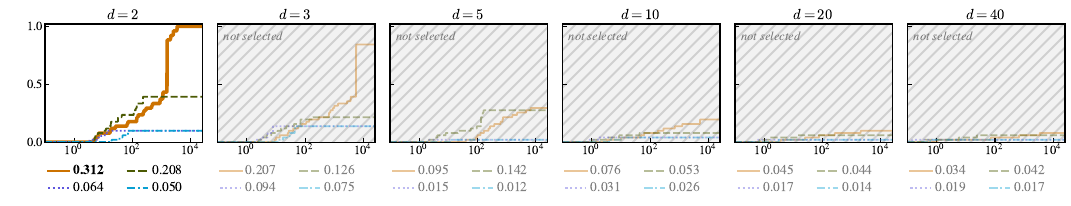}
\end{minipage}\par\bigskip

\noindent\begin{minipage}{\textwidth}
\textbf{f115~Step ellipsoid with severe Cauchy noise.}\label{fn:test:bbob_noisy:bbob_noisy_f115}
\textit{Base landscape:} Step ellipsoid \textperiodcentered{} unimodal \textperiodcentered{} non-separable \textperiodcentered{} severe Cauchy noise \textperiodcentered{} selected: $d = 2, 3, 5$.\par
\[
f(\mathbf{x}) = f_{\mathrm{CN}}\bigl(f_{\mathrm{SE}}(\mathbf{x}),\,1,\,0.2\bigr) + 100\,f_{\mathrm{pen}}(\mathbf{x}) + f^{\mathrm{opt}}
\]
with $f_{\mathrm{SE}}(\mathbf{x}) = 0.1\max\bigl(\lvert\hat z_1\rvert/10^{4},\, \sum_{i=1}^{D}10^{2\frac{i-1}{D-1}}z_i^2\bigr)$, $\hat{\mathbf{z}} = \Lambda^{10}R(\mathbf{x}-\mathbf{x}^{\mathrm{opt}})$, $\tilde z_i = \lfloor 0.5 + \hat z_i\rfloor$ if $\lvert\hat z_i\rvert > 0.5$ and $\tilde z_i = \lfloor 0.5 + 10\hat z_i\rfloor/10$ otherwise, and $\mathbf{z} = Q\tilde{\mathbf{z}}$~\autocite{Hansen2009a}.\par\smallskip
\noindent\includegraphics{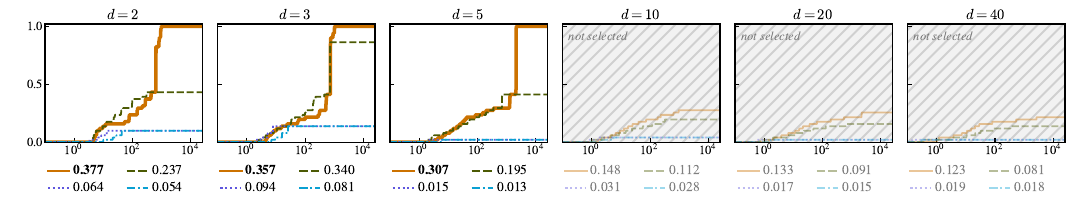}
\end{minipage}\par\bigskip

\noindent\begin{minipage}{\textwidth}
\textbf{f116~Ellipsoid with severe Gaussian noise.}\label{fn:test:bbob_noisy:bbob_noisy_f116}
\textit{Base landscape:} Ellipsoid \textperiodcentered{} unimodal \textperiodcentered{} non-separable \textperiodcentered{} severe Gaussian noise \textperiodcentered{} selected: $d = 2, 3, 5, 10, 20, 40$.\par
\[
f(\mathbf{x}) = f_{\mathrm{GN}}\bigl(f_{\mathrm{E}}(\mathbf{x}),\,1\bigr) + 100\,f_{\mathrm{pen}}(\mathbf{x}) + f^{\mathrm{opt}}
\]
with $f_{\mathrm{E}}(\mathbf{x}) = \sum_{i=1}^{D}10^{4\frac{i-1}{D-1}}z_i^2$ and $\mathbf{z} = T_{\mathrm{osz}}\bigl(R(\mathbf{x}-\mathbf{x}^{\mathrm{opt}})\bigr)$~\autocite{Hansen2009a}.\par\smallskip
\noindent\includegraphics{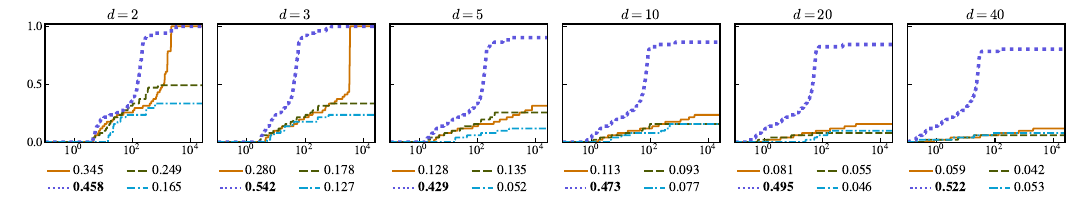}
\end{minipage}\par\bigskip

\noindent\begin{minipage}{\textwidth}
\textbf{f117~Ellipsoid with severe uniform noise.}\label{fn:test:bbob_noisy:bbob_noisy_f117}
\textit{Base landscape:} Ellipsoid \textperiodcentered{} unimodal \textperiodcentered{} non-separable \textperiodcentered{} severe uniform noise \textperiodcentered{} selected: $d = 2, 3, 5, 10, 20, 40$.\par
\[
f(\mathbf{x}) = f_{\mathrm{UN}}\bigl(f_{\mathrm{E}}(\mathbf{x}),\,0.49 + 1/D,\,1\bigr) + 100\,f_{\mathrm{pen}}(\mathbf{x}) + f^{\mathrm{opt}}
\]
with $f_{\mathrm{E}}(\mathbf{x}) = \sum_{i=1}^{D}10^{4\frac{i-1}{D-1}}z_i^2$ and $\mathbf{z} = T_{\mathrm{osz}}\bigl(R(\mathbf{x}-\mathbf{x}^{\mathrm{opt}})\bigr)$~\autocite{Hansen2009a}.\par\smallskip
\noindent\includegraphics{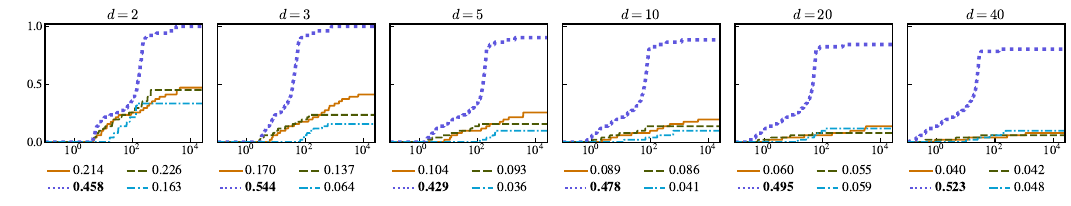}
\end{minipage}\par\bigskip

\noindent\begin{minipage}{\textwidth}
\textbf{f122~Schaffer F7 with severe Gaussian noise.}\label{fn:test:bbob_noisy:bbob_noisy_f122}
\textit{Base landscape:} Schaffer F7 \textperiodcentered{} multimodal \textperiodcentered{} non-separable \textperiodcentered{} severe Gaussian noise \textperiodcentered{} selected: $d = 2, 3$.\par
\[
f(\mathbf{x}) = f_{\mathrm{GN}}\bigl(f_{\mathrm{F7}}(\mathbf{x}),\,1\bigr) + 100\,f_{\mathrm{pen}}(\mathbf{x}) + f^{\mathrm{opt}}
\]
with $f_{\mathrm{F7}}(\mathbf{x}) = \Bigl(\frac{1}{D-1}\sum_{i=1}^{D-1} \bigl(\sqrt{s_i} + \sqrt{s_i}\,\sin^2(50\,s_i^{1/5})\bigr)\Bigr)^2$, $s_i = \sqrt{z_i^2 + z_{i+1}^2}$, and $\mathbf{z} = \Lambda^{10}Q\, T_{\mathrm{asy}}^{0.5}\bigl(R(\mathbf{x}-\mathbf{x}^{\mathrm{opt}})\bigr)$~\autocite{Hansen2009a}.\par\smallskip
\noindent\includegraphics{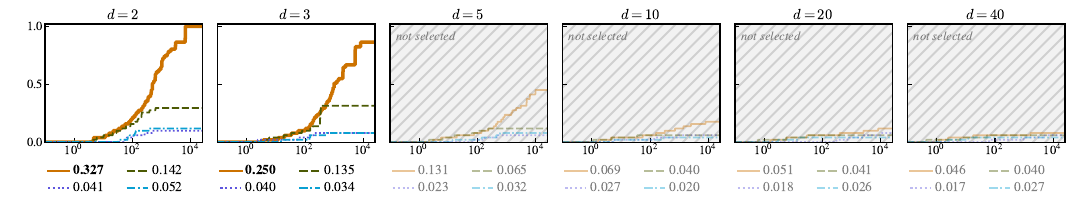}
\end{minipage}\par\bigskip

\noindent\begin{minipage}{\textwidth}
\textbf{f124~Schaffer F7 with severe Cauchy noise.}\label{fn:test:bbob_noisy:bbob_noisy_f124}
\textit{Base landscape:} Schaffer F7 \textperiodcentered{} multimodal \textperiodcentered{} non-separable \textperiodcentered{} severe Cauchy noise \textperiodcentered{} selected: $d = 2, 3$.\par
\[
f(\mathbf{x}) = f_{\mathrm{CN}}\bigl(f_{\mathrm{F7}}(\mathbf{x}),\,1,\,0.2\bigr) + 100\,f_{\mathrm{pen}}(\mathbf{x}) + f^{\mathrm{opt}}
\]
with $f_{\mathrm{F7}}(\mathbf{x}) = \Bigl(\frac{1}{D-1}\sum_{i=1}^{D-1} \bigl(\sqrt{s_i} + \sqrt{s_i}\,\sin^2(50\,s_i^{1/5})\bigr)\Bigr)^2$, $s_i = \sqrt{z_i^2 + z_{i+1}^2}$, and $\mathbf{z} = \Lambda^{10}Q\, T_{\mathrm{asy}}^{0.5}\bigl(R(\mathbf{x}-\mathbf{x}^{\mathrm{opt}})\bigr)$~\autocite{Hansen2009a}.\par\smallskip
\noindent\includegraphics{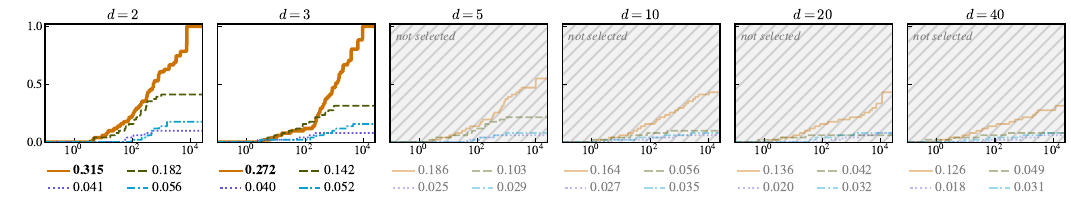}
\end{minipage}\par\bigskip

\subsection{CEC 2005}

\noindent\begin{minipage}{\textwidth}
\textbf{F2~Shifted Schwefel's problem 1.2.}\label{fn:test:cec2005:f2}
\textit{Base landscape:} Schwefel 1.2 \textperiodcentered{} unimodal \textperiodcentered{} selected: $d = 30, 50$.\par
\[
f(\mathbf{x}) = \sum_{i=1}^{D}\Bigl(\sum_{j=1}^{i} z_j\Bigr)^2 + f^{\mathrm{opt}}
\]
with $\mathbf{z} = \mathbf{x} - \mathbf{o}$ on $[-100, 100]^D$~\autocite{Suganthan2005}.\par\smallskip
\noindent\includegraphics{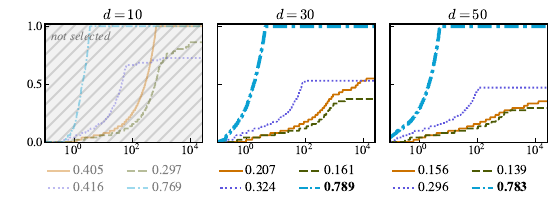}
\end{minipage}\par\bigskip

\noindent\begin{minipage}{\textwidth}
\textbf{F3~Shifted rotated high-conditioned elliptic.}\label{fn:test:cec2005:f3}
\textit{Base landscape:} Ellipsoid \textperiodcentered{} unimodal \textperiodcentered{} rotated \textperiodcentered{} selected: $d = 10$.\par
\[
f(\mathbf{x}) = \sum_{i=1}^{D} 10^{6\frac{i-1}{D-1}} z_i^2 + f^{\mathrm{opt}}
\]
with $\mathbf{z} = M(\mathbf{x} - \mathbf{o})$, $M$ a random rotation, on $[-100, 100]^D$~\autocite{Suganthan2005}.\par\smallskip
\noindent\includegraphics{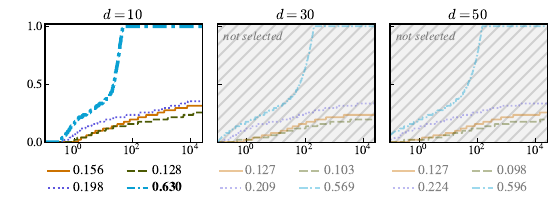}
\end{minipage}\par\bigskip

\noindent\begin{minipage}{\textwidth}
\textbf{F4~Shifted Schwefel's problem 1.2 with noise in fitness.}\label{fn:test:cec2005:f4}
\textit{Base landscape:} Schwefel 1.2 \textperiodcentered{} unimodal \textperiodcentered{} noisy \textperiodcentered{} selected: $d = 30, 50$.\par
\[
f(\mathbf{x}) = \sum_{i=1}^{D}\Bigl(\sum_{j=1}^{i} z_j\Bigr)^2 \bigl(1 + 0.4\lvert\mathcal{N}(0,1)\rvert\bigr) + f^{\mathrm{opt}}
\]
with $\mathbf{z} = \mathbf{x} - \mathbf{o}$ and $\mathcal{N}(0,1)$ a standard normal number drawn anew at every evaluation, on $[-100, 100]^D$~\autocite{Suganthan2005}.\par\smallskip
\noindent\includegraphics{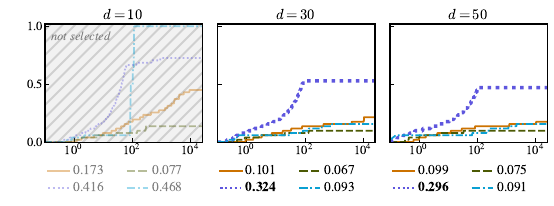}
\end{minipage}\par\bigskip

\subsection{CEC 2017}

\noindent\begin{minipage}{\textwidth}
\textbf{F1~Shifted and rotated bent cigar.}\label{fn:test:cec2017:cec2017_f1}
\textit{Base landscape:} Bent cigar \textperiodcentered{} unimodal \textperiodcentered{} rotated \textperiodcentered{} selected: $d = 10, 30, 50$.\par
\[
f(\mathbf{x}) = z_1^2 + 10^6\sum_{i=2}^{D} z_i^2 + f^{\mathrm{opt}}
\]
with $\mathbf{z} = R(\mathbf{x}-\mathbf{o})$ on $[-100, 100]^D$~\autocite{Awad2016}.\par\smallskip
\noindent\includegraphics{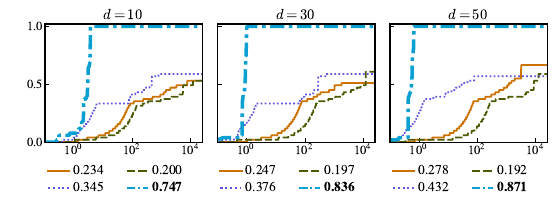}
\end{minipage}\par\bigskip

\noindent\begin{minipage}{\textwidth}
\textbf{F4~Shifted and rotated Rosenbrock.}\label{fn:test:cec2017:cec2017_f4}
\textit{Base landscape:} Rosenbrock \textperiodcentered{} multimodal \textperiodcentered{} rotated \textperiodcentered{} selected: $d = 30, 50$.\par
\[
f(\mathbf{x}) = \sum_{i=1}^{D-1}\Bigl(100\bigl((z_i+1)^2 - (z_{i+1}+1)\bigr)^2 + z_i^2\Bigr) + f^{\mathrm{opt}}
\]
with $\mathbf{z} = R\bigl(0.02048(\mathbf{x}-\mathbf{o})\bigr)$ on $[-100, 100]^D$; the $+1$ moves the Rosenbrock minimum to $\mathbf{z} = \mathbf{0}$, i.e.\ $\mathbf{x} = \mathbf{o}$~\autocite{Awad2016}.\par\smallskip
\noindent\includegraphics{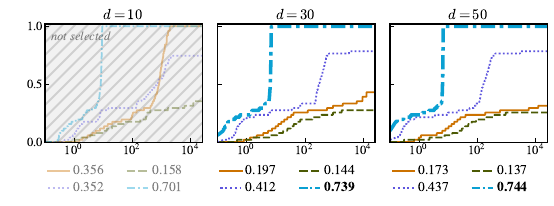}
\end{minipage}\par\bigskip

\noindent\begin{minipage}{\textwidth}
\textbf{F6~Shifted and rotated Schaffer F7.}\label{fn:test:cec2017:cec2017_f6}
\textit{Base landscape:} Schaffer F7 \textperiodcentered{} multimodal \textperiodcentered{} selected: $d = 10$.\par
\[
f(\mathbf{x}) = \Bigl(\frac{1}{D-1}\sum_{i=1}^{D-1}\sqrt{s_i}\, \bigl(1 + \sin^2(50\,s_i^{0.2})\bigr)\Bigr)^2 + f^{\mathrm{opt}}
\]
with $s_i = \sqrt{y_i^2 + y_{i+1}^2}$ and $\mathbf{y} = \mathbf{x}-\mathbf{o}$ on $[-100, 100]^D$~\autocite{Awad2016}. The report evaluates the function at $R\bigl(0.005(\mathbf{x}-\mathbf{o})\bigr)$ and leaves the sine unsquared, and its summary table names the function after the expanded Schaffer F6 function; the reference code, followed here, neither rotates nor scales $\mathbf{x}-\mathbf{o}$, and squares the sine.\par\smallskip
\noindent\includegraphics{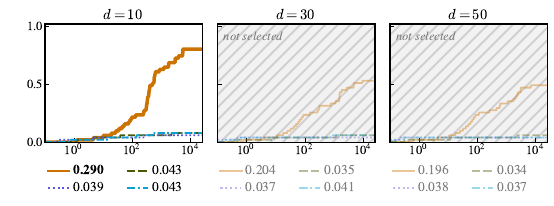}
\end{minipage}\par\bigskip

\noindent\begin{minipage}{\textwidth}
\textbf{F9~Shifted and rotated Levy.}\label{fn:test:cec2017:cec2017_f9}
\textit{Base landscape:} Levy \textperiodcentered{} multimodal \textperiodcentered{} rotated \textperiodcentered{} selected: $d = 10, 30, 50$.\par
\[
f(\mathbf{x}) = \sin^2(\pi w_1) + \sum_{i=1}^{D-1}(w_i - 1)^2\bigl(1 + 10\sin^2(\pi w_i + 1)\bigr) + (w_D - 1)^2\bigl(1 + \sin^2(2\pi w_D)\bigr) + f^{\mathrm{opt}}
\]
with $w_i = 1 + (z_i - 1)/4$ and $\mathbf{z} = R(\mathbf{x}-\mathbf{o})$ on $[-100, 100]^D$~\autocite{Awad2016}. The report scales $\mathbf{x}-\mathbf{o}$ by $0.0512$ before rotating it; the reference code, followed here, does not scale it.\par\smallskip
\noindent\includegraphics{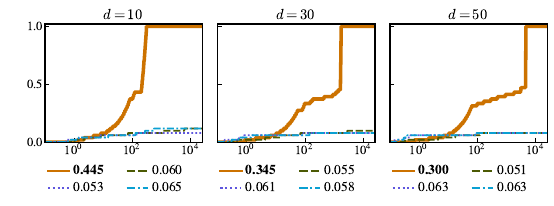}
\end{minipage}\par\bigskip

\printbibliography